\documentclass[conference,9pt]{IEEEtran}
\IEEEoverridecommandlockouts
\usepackage[T1]{fontenc}
\usepackage[letterpaper,top=0.6in,bottom=0.7in,left=0.55in,right=0.55in]{geometry}
\usepackage{cite}
\usepackage{amsmath}
\usepackage{newtxtext,newtxmath}
\usepackage{bm}
\usepackage{graphicx}
\usepackage{float}
\usepackage{enumitem}
\usepackage{textcomp}
\usepackage{multirow,array,tabularx}
\usepackage[table]{xcolor}
\usepackage{tikz}
\usepackage{xcolor}
\usepackage{soul}
\soulregister\ref7

\usepackage{multirow}
\usepackage{tabularx}
\usepackage{nicematrix}
\usepackage{graphicx}
\usepackage{tikz}
\usepackage{balance}
\usepackage{amsmath}
\usetikzlibrary{arrows.meta,calc,positioning}

\usetikzlibrary{arrows.meta,positioning,fit,calc,backgrounds,shapes.geometric}
\usepackage[hidelinks]{hyperref}
\usepackage{xurl}
\graphicspath{{Figures/}}
\renewcommand{\arraystretch}{1.12}
\newcolumntype{Y}{>{\raggedright\arraybackslash}X}
\newcolumntype{P}[1]{>{\raggedright\arraybackslash}p{#1}}

\definecolor{navy}{HTML}{183B56}\definecolor{teal}{HTML}{007F82}\definecolor{amber}{HTML}{B8680A}
\definecolor{pale}{HTML}{EDF5F6}\definecolor{paleamber}{HTML}{FBF1E3}\definecolor{palegrey}{HTML}{F2F2F2}
\definecolor{palenavy}{HTML}{E4EBF2}
\tikzset{
  box/.style={draw=navy,rounded corners=2pt,fill=pale,align=center,font=\footnotesize,minimum height=0.8cm,text width=3.0cm,inner sep=3pt},
  gbox/.style={box,fill=palegrey,draw=black!55},
  abox/.style={box,fill=paleamber,draw=amber},
  nbox/.style={box,fill=palenavy},
  arr/.style={-{Latex[length=2mm]},thick,draw=navy},
  darr/.style={-{Latex[length=2mm]},thick,draw=navy,dashed},
  lab/.style={font=\scriptsize\itshape,text=black!70,align=center},
  panel/.style={font=\small\bfseries,anchor=north west}
}
\newsavebox{\keyboxbin}

\begin{document}
\title{The Evolution of Foundation Models for Power Systems: From Cross-Domain Foundation Models to Grid-Native Intelligence}

\author{Saleh Sadeghi Gougheri and Wei Sun%
\thanks{Saleh Sadeghi Gougheri and Wei Sun are with the
Department of Electrical and Computer Engineering,
University of Central Florida, Orlando, FL 32816, USA
(e-mail: saleh.sadeghi@ucf.edu; sun@ucf.edu).}%
}

\maketitle

\begin{abstract}
Foundation models (FMs) introduce a paradigm shift from
task-specific learning toward reusable representations that
can be adapted across tasks, domains, and operating conditions.
This survey provides a comprehensive review of the evolution
of FMs from cross-domain learning to grid-native intelligence.
The first part establishes the technical foundations of modern
FMs, covering input representations, embeddings, backbone
architectures, pretraining, fine-tuning, and inference-time
adaptation. The second part examines their application and
specialization in power systems, organizing power- and energy-domain studies into five categories:
general language and multimodal FMs, general time-series FMs,
energy-domain FMs, grid foundation models, and FM-enabled
systems. The reviewed models are analyzed in terms of their
architectures, data representations, training strategies,
capabilities, and limitations. Drawing on 183 references, including 68 FM-related studies in power and energy systems, the survey introduces a structured evidence-grading framework to assess the transferability, generalization, and operational validation of representative models. The findings indicate
that forecasting and steady-state network analysis are the most
developed applications, while real-time control,
inverter-dominated dynamics, protection, restoration, planning,
and integrated cyber--physical reasoning remain underexplored.
Cross-task generalization, physical feasibility, and operational
validation also remain significant challenges. Finally, this
survey presents an evaluation framework and a research roadmap
toward multimodal, topology-aware, physics-grounded, and
trustworthy grid-native intelligence.
\end{abstract}

\section{Introduction}\label{sec:intro}
Foundation models (FMs) are reshaping artificial intelligence (AI) by replacing the traditional one-model-per-task paradigm with large-scale pretraining followed by lightweight adaptation. Instead of training a new model from scratch for every application, an FM learns reusable representations from broad datasets and can then be adapted through fine-tuning, parameter-efficient methods, prompting, retrieval, or tool use. This paradigm has already transformed natural language processing, computer vision, multimodal learning, and time-series modeling by enabling transfer across tasks, domains, and data distributions while reducing the amount of task-specific supervision required \cite{zhao2026review}. 

Power systems are a natural domain for this shift because AI and machine-learning (ML) methods in power systems have largely followed a task-specific workflow: collect data for one network or one task, train a predictor, and repeat when the operating environment changes. This workflow scales poorly; models trained for one utility, region, or topology often fail to transfer to another. In addition, rare contingencies, faults, and cyberattacks provide limited labeled data, while maintaining many independent models overlooks the physical, temporal, spatial, and operational structures shared across power-system applications \cite{hamann2024foundation}. At the same time, the grid is becoming more data-rich and more complex because of renewable generation, distributed energy resources (DERs), electrification, advanced metering, phasor measurements, dynamic electricity markets, and increasing cyber--physical interdependence. These conditions make reusable, transferable, and domain-aware FMs particularly attractive for power system applications.

Despite this rapid progress, the literature on FMs for power systems remains fragmented. Some studies apply general-purpose language or multimodal models directly through prompting, retrieval, or external tools, whereas others develop time-series, energy-domain, or grid-native models that incorporate power-system data, network topology, or physical constraints during pretraining. These approaches differ substantially in architecture, input representation, training objective, adaptation strategy, and degree of domain specificity. Despite these differences, they are often discussed under the same broad label of “foundation model.” Moreover, FM research in power systems has expanded across a wide range of applications, including load forecasting, renewable generation, electricity markets, optimal power flow (OPF), inspection, cybersecurity, system dynamics, and agentic operator support. In this regard, a comprehensive review is needed to connect the foundations of modern FMs with their power-system-specific developments, organize the existing models into a consistent taxonomy, compare their architectures, reported results, advantages, and limitations, and identify the grid functions that remain insufficiently explored.

Beyond power-system applications, the development of grid-native FMs represents a broader challenge in extending foundation-model intelligence to complex physical and cyber–physical systems. The requirements for heterogeneous data integration, topology-aware representation learning, physical consistency, cross-system generalization, and trustworthy decision-making are also relevant to transportation networks, industrial automation, and other critical infrastructures. Power systems therefore provide an important domain for examining how cross-domain FMs can evolve toward reliable intelligence for interconnected physical systems.

\subsection{FMs: a general definition}

\begin{figure}[!t]
\centering
\includegraphics[width=1\columnwidth]{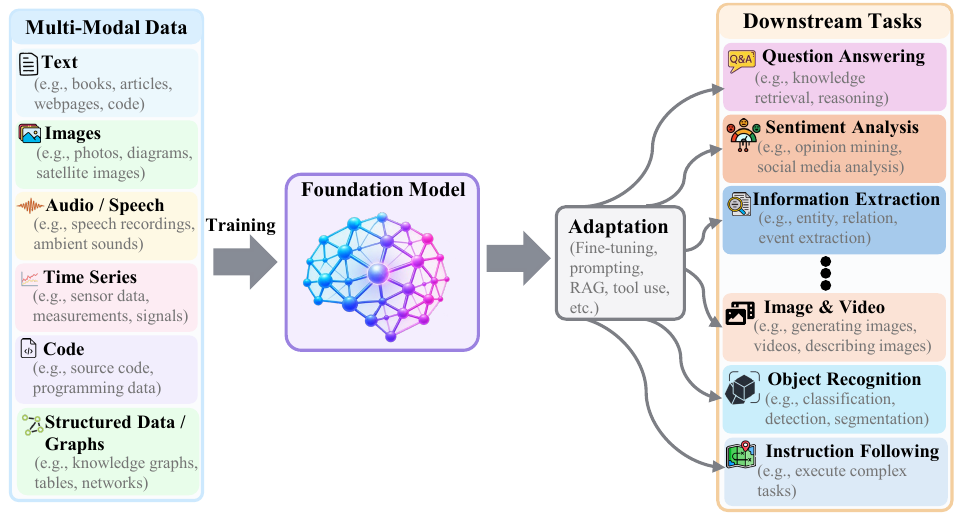}
\caption{General FM workflow from multimodal data pretraining to downstream task adaptation.}
\vspace{-2mm}
\label{fig:fm}
\end{figure}

Following Bommasani et al.~\cite{bommasani2021foundation}, FMs are pretrained on diverse data to learn reusable representations adaptable to many downstream tasks. Their defining feature is not scale alone, but serving as a shared backbone that can be specialized through fine-tuning, parameter-efficient adaptation, prompting, or retrieval (Fig.~\ref{fig:fm}):
\begin{equation}
\begin{aligned}
\text{task-specific:}\quad &\mathcal D_k\rightarrow f_k,\quad k=1,\ldots,K\\
\text{FM:}\quad &\{\mathcal D_n\}_{n=1}^{N}\xrightarrow{\text{pretrain}} f_{\rm FM}\xrightarrow{\text{adapt}}\{\mathcal T_k\}_{k=1}^{K}
\end{aligned}\label{eq:paradigm}
\end{equation}
where $\mathcal D$ denotes datasets and $\mathcal T$ downstream tasks.
\noindent
 In language and vision this paradigm produced Generative Pre-trained Transformer (GPT), Bidirectional Encoder Representations from Transformers (BERT), Text-to-Text Transfer Transformer (T5), Large Language Model Meta AI (LLaMA), Contrastive Language--Image Pre-training (CLIP), and their successors \cite{radford2019gpt2,brown2020language,devlin2019bert,t5_paper,llama_paper,radford2021learning}; in the energy domain it has motivated grid foundation models (GFMs) \cite{hamann2024foundation}, the use of large language models (LLMs) in the electric energy sector \cite{majumder2024llmenergy,huang2024largefm}, and a fast-growing set of pretrained models for time-series forecasting.

\paragraph{Key characteristics} FMs can share five characteristics. (i)~\emph{Scale}: they are trained with large compute on large datasets, and loss falls as model size, data, and compute grow. (ii)~\emph{Generalization and transferability}: they perform tasks they were not explicitly trained for (zero-shot) or adapt with few examples (few-shot). (iii)~\emph{Adaptability}: the same backbone can be specialized by fine-tuning, prompting, or retrieval rather than retraining. (iv)~\emph{Multimodality}: text, images, time series, graphs, and sensor streams can be mapped into shared representations. (v)~\emph{Emergent capabilities}: abilities such as in-context learning (ICL) and multi-step reasoning appear as scale increases. 

\paragraph{Challenges} Deploying FMs in critical infrastructure, such as power systems, introduces several practical and technical challenges. Training and serving these models can require substantial computing and storage resources, while power-system data are often fragmented, noisy, heterogeneous, and difficult to access. Operational data also raise concerns related to governance, privacy, and cybersecurity. In addition, many FMs remain difficult to interpret, and their reliability can degrade under out-of-distribution conditions or rare events such as cascading failures, cyberattacks, and extreme weather. Other challenges include connecting FMs with older power-system technologies and applying the same model across utilities with different network structures, operating procedures, and regulations, and determining accountability when incorrect model outputs lead to economic or societal consequences.

\subsection{Related Reviews, Scope, and Contributions}
\label{subsec:scope_contributions}
To the best of our knowledge, existing reviews of FMs in power and energy systems have primarily examined the field from application-oriented or model-specific perspectives. Yao et al.~\cite{yao2025largemodels} reviewed AI large models for power systems, emphasizing their application across power-system functions, enhancement strategies, and deployment challenges. Although this work provides a broad overview of large-model adoption, its scope is not specifically organized around the FM paradigm of reusable pretrained representations, cross-domain transfer, and progressive specialization toward grid-native architectures. Moreover, it predates many developments in energy-domain and grid-native FMs introduced during 2025–2026, a period that accounts for the majority of publications in this field and has witnessed the emergence of numerous FMs specifically designed for power and energy systems. Other reviews have focused predominantly on the language-model branch of the FM landscape. Zhou et al.~\cite{zhou2026llmreview} examined LLM applications and associated adaptation and capability-enhancement strategies in the electricity sector, while Majumder et al.~\cite{majumder2024llmenergy} and Sarwar et al.~\cite{sarwar2025llmsurvey} investigated the opportunities, applications, and limitations of LLMs in power systems. Collectively, these studies establish an important understanding of how existing large models can support power-system applications. However, a complementary model-centric perspective is needed to examine how FM architectures, input representations, pretraining objectives, and adaptation mechanisms evolve to accommodate numerical measurements, electrical-network topology, and physical constraints. Equally important is assessing whether emerging power-system FMs demonstrate the transferability, generalization, and representation reuse that distinguish FMs from conventional task-specific learning approaches.

Related perspective and specialized studies address complementary directions. Hamann et al.~\cite{hamann2024foundation} introduced the vision of GFMs and outlined a research agenda for pretraining models across power-system data and network topologies. Their work established an important conceptual foundation for grid-native FMs, but was primarily a perspective and appeared before many of the power- and energy-domain models developed in 2025--2026. Zhao et al.~\cite{zhao2026review} reviewed the evolution of deep-learning methods for electrical load forecasting and discussed FMs within that application domain, but did not address the wider set of power-system functions. Hosseinalipour et al.~\cite{hosseinalipour2025fedfm} examined the potential synergy between federated FMs and smart grids, emphasizing distributed, multimodal, and privacy-preserving learning. Zhang and Xie~\cite{zhang2025poweragent} proposed ``PowerAgent,'' a roadmap toward agentic intelligence for power system operation by combining FMs, standardized tool interfaces, and workflows, but their work focused on agentic systems rather than comparative analysis of power-system FMs. Huang et al.~\cite{huang2024largefm} demonstrated the use of GPT-4-class models for representative power system tasks such as OPF, electric vehicle (EV) scheduling, technical-document retrieval, and situation awareness; however, this work evaluated the application of existing general-purpose FMs rather than surveying the rapidly growing family of power-domain and grid-native models.

Consequently, the existing literature does not yet provide a unified view of how the FM paradigm has evolved from cross-domain language, vision, multimodal, and time-series models toward energy-domain and grid-native intelligence. In particular, there remains a need for a review that connects the architectural and training principles of general FMs with the representations required by power systems; distinguishes between applying an existing FM to a grid task and pretraining an FM specifically for power or energy data; systematically compares time-series, energy-domain, topology-aware, physics-aware, multimodal, federated, and agentic models; and identifies which power system functions are supported by dedicated FMs and which remain understudied.

To address these gaps, this review integrates foundational 
cross-domain FM literature with recent studies on FMs for 
power and energy systems. Because many power-domain FMs 
are recent, several sources remain preprints or technical 
reports; quantitative results are therefore reported as 
stated by the original authors and compared directly only 
when their datasets and evaluation protocols are sufficiently 
aligned. Throughout this review, we use:
\begin{itemize}[label=--]
    \item \emph{FM}: a model pretrained on broad data for downstream reuse.

    \item \emph{Power-system FM}: a model pretrained on sufficiently broad power- or energy-domain data to support transfer across tasks, sites, systems, operating conditions, or regions.

    \item \emph{GFM}: a model that additionally represents electrical topology, component relationships, or physical laws during pretraining.

    \item \emph{FM-enabled system (FMES)}: a system in which a pretrained backbone is combined with external predictors, databases, solvers, retrieval systems, or agents.
\end{itemize}

In summary, the main objectives of this review are as follows:
\begin{itemize}
    \item Providing a self-contained technical introduction to the FM concepts most relevant to power system researchers, including Transformer architectures, tokenization and embedding mechanisms, representative cross-domain FMs, pretraining objectives, alignment, parameter-efficient adaptation, hardware and training considerations, prompting, retrieval, and tool use.

    \item Mapping the applications of FMs across the power system value chain and introducing a five-category taxonomy that distinguishes general language and multimodal FMs, general time-series FMs (TSFMs), energy-domain FMs, GFMs, and FMESs.

    \item Providing a comprehensive review of 183 references, including foundational cross-domain FM literature and 68 studies addressing FM development and applications in power and energy systems, with detailed analysis of architectures, representations, training strategies, capabilities, and limitations.

    \item Connecting power-system FMs to general FM mechanisms, including causal decoding, masked modeling, patching, mixture of experts (MoE), graph representation, multimodal fusion, and parameter-efficient adaptation, and comparing the available models across data modality, domain specificity, topology awareness, physical constraints, transferability, and evaluation evidence.

    \item Assessing coverage of FMs across forecasting, electricity markets, steady-state analysis, dynamics, protection, storage, resilience, inspection, cybersecurity, and operator assistance, and identifying areas where dedicated FMs remain limited or absent.

    \item Synthesizing the major technical challenges and research directions required to move from specialized power-domain models toward reliable grid-native intelligence, including cross-topology generalization, physical feasibility, multimodal learning, uncertainty quantification, data governance, evaluation standards, and integration with trusted engineering tools.
\end{itemize}

\begin{figure}[!tp]\centering
\resizebox{0.495\textwidth}{!}{%
\begin{tikzpicture}[
    box/.append style={text width=1.95cm, minimum height=1.5cm, font=\scriptsize},
    abox/.append style={text width=1.95cm, minimum height=1.5cm, font=\scriptsize}
]

\node[box]  (b1) at (0.0,0)    {\textbf{\S II-A Tokenization}\\text, numbers, time series, images, code, graphs};
\node[box]  (b2) at (2.2,0)    {\textbf{\S II-B Embeddings}\\token, projection, positional, modality};
\node[box]  (b3) at (4.4,0)    {\textbf{\S II-C Backbones}\\attention, MoE, normalization, alternatives};
\node[box]  (b4) at (6.6,0)    {\textbf{\S II-D Output Heads}\\token prediction, regression, probabilistic, reconstruction};
\node[box]  (b5) at (8.8,0)    {\textbf{\S III General FMs}\\GPT, Claude, BERT, T5, PaLM, LLaMA, Mixtral, VLMs};
\node[box]  (b6) at (11.0,0)   {\textbf{\S IV-A Training}\\objectives, optimization, alignment};
\node[box]  (b7) at (13.2,0)   {\textbf{\S IV-B Fine-tuning}\\full, PEFT/LoRA, hardware and cost};
\node[box]  (b8) at (15.4,0)   {\textbf{\S IV-C Prompting}\\ICL, RAG, tools, agents};

\foreach \i/\j in {1/2,2/3,3/4,4/5,5/6,6/7,7/8}
    {\draw[arr] (b\i)--(b\j);}

\node[abox] (c1) at (0.0,-3.3)  {\textbf{\S V-A Why FMs}\\limits of task-specific ML, requirements};
\node[abox] (c2) at (2.2,-3.3)  {\textbf{\S V-B Taxonomy}\\five categories of power system FMs};
\node[abox] (c3) at (4.4,-3.3)  {\textbf{\S V-C Evolution}\\cross-domain to grid-native};
\node[abox] (c4) at (6.6,-3.3)  {\textbf{\S VI Power-system FMs}\\architectures, tasks, results};
\node[abox] (c5) at (8.8,-3.3)  {\textbf{\S VII Comparison}\\evidence, resources, evaluation};
\node[abox] (c6) at (11.0,-3.3) {\textbf{\S VIII-A Coverage}\\covered and open areas};
\node[abox] (c7) at (13.2,-3.3) {\textbf{\S VIII-B Future roadmap}\\research directions};
\node[abox] (c8) at (15.4,-3.3) {\textbf{\S IX Conclusion}\\summary};

\foreach \i/\j in {1/2,2/3,3/4,4/5,5/6,6/7,7/8}
    {\draw[arr] (c\i)--(c\j);}

\draw[darr] (b1.south) -- ++(0,-0.65) -| (c4.north);
\draw[darr] (b5.south) -- ++(0,-0.55) -| (c3.north);
\draw[darr] (b8.south) -- ++(0,-0.65) -| (c5.north);

\node[panel,anchor=south west] at (-1.1,1.0) {Part I: How foundation models work};
\node[panel,anchor=south west,fill=white,inner sep=1.5pt] at (-1.1,-2.15) {Part II: Foundation models in power systems};

\end{tikzpicture}}
\caption{Structure of the review, from general FMs to power system applications and evaluation.}\label{fig:roadmap}
\end{figure}
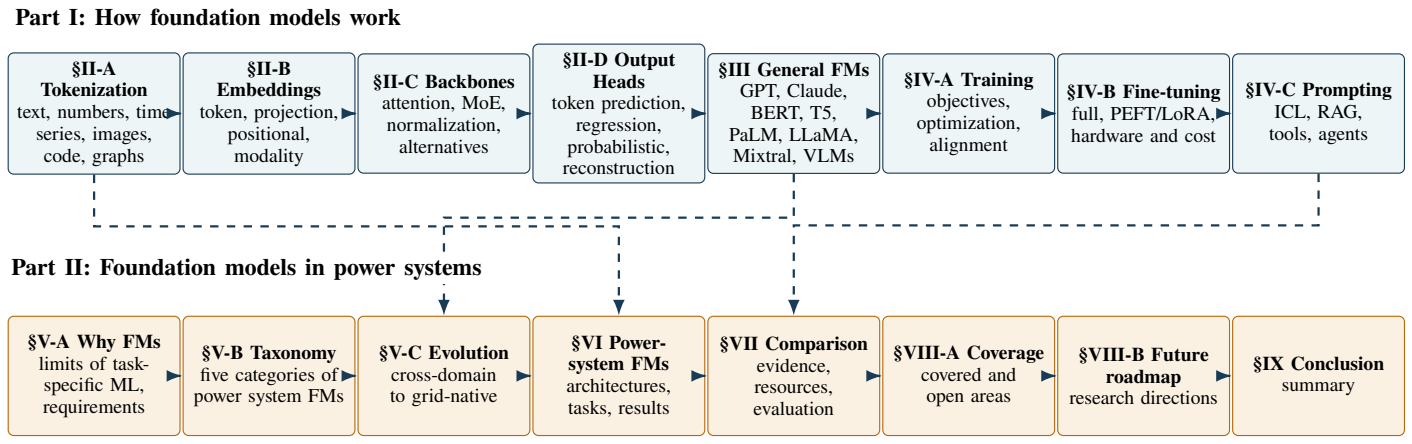
Fig.~\ref{fig:roadmap} outlines the structure of this review. 
Part~I (Sections~\ref{sec:arch}--\ref{sec:techniques}) establishes 
the technical foundations of FMs, covering input representations, 
embeddings, backbone architectures, output heads, representative 
general FMs, and training, adaptation, and inference strategies. 
Part~II (Sections~\ref{sec:PowerFM}--\ref{sec:conclusion}) examines 
the motivation, taxonomy, and evolution of FMs for power systems, 
followed by a detailed review of existing models and their applications, 
a comparative assessment of their architectures, performance, 
transferability, computational efficiency, and reliability, and a 
discussion of research gaps and future directions toward grid-native 
intelligence.

\section{Foundations of Cross-Domain FMs}\label{sec:arch}
\begin{figure}[b]\centering
\includegraphics[width=1\columnwidth,height=0.18\textheight,keepaspectratio]{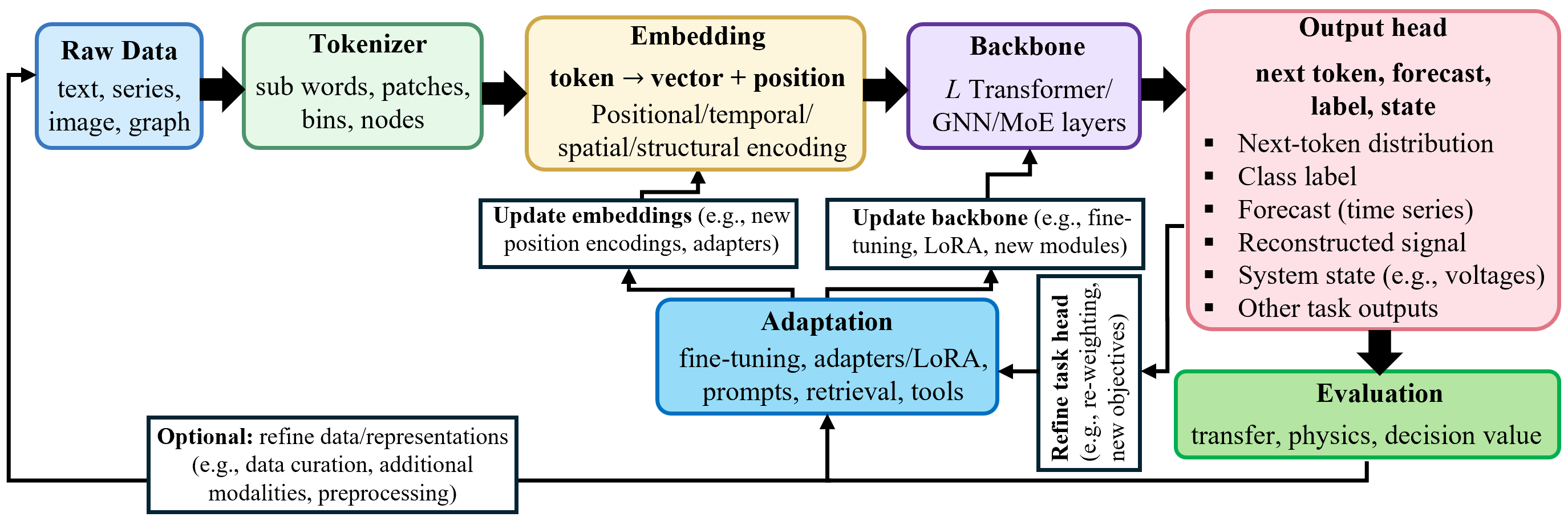}
\caption{Generic FM pipeline with adaptation and evaluation feedback loops.}\label{fig:pipeline}
 \vspace{-3mm}
\end{figure}

This section introduces the main components of modern FMs, from input representation and backbone architectures to training, adaptation, and inference-time use. These concepts provide the foundation for the power-system-specific discussion in Part~II (Sections~\ref{sec:PowerFM}--\ref{sec:conclusion}). Many FMs can be described by the general pipeline in Fig.~\ref{fig:pipeline}. 
An \emph{input representation} first converts raw data---such as text, time series, images, or graphs---into model-compatible units, which may be discrete tokens or continuous patches, nodes, and features (Section~\ref{sec:tokenization}). 
An \emph{embedding} or projection then maps these units into latent vectors, often together with positional, temporal, spatial, or structural information. 
A \emph{backbone}, commonly based on Transformers but also including graph neural networks (GNNs), convolutional networks, state-space models, or neural operators, transforms these vectors into contextual representations. 
A prediction or decoding layer then produces the required output, such as a next-token distribution, class label, forecast, reconstructed signal, or system state. 
When needed, the pretrained model can be adapted through fine-tuning, Parameter-Efficient Fine-Tuning (PEFT), prompting, retrieval, or external tools (Sections~\ref{sec:adapt} and~\ref{sec:prompting}). 

\subsection{Tokenization and Input Representation} \label{sec:tokenization}

Tokenization determines the units presented to an FM and therefore affects vocabulary size, sequence length, information loss, and computational cost. In modern FMs, these units may be discrete symbols or continuous representations derived from text, numerical sequences, images, code, or graphs. Because power-system data are mostly numeric, structured, and spatial rather than textual, tokenization choices matter more for GFMs. This section surveys the principal representations used by the surveyed models, grouped by data type. 

\begin{table*}[!t]
\centering
\scriptsize
\caption{Tokenization and Input-Representation Mechanisms in Surveyed FMs}
\label{tab:tokenizers_fms}

\setlength{\tabcolsep}{2.5pt}
\renewcommand{\arraystretch}{1.05}

\begin{NiceTabular}
{|>{\centering\arraybackslash}p{0.65cm}
 |>{\raggedright\arraybackslash}p{2.65cm}
 |>{\raggedright\arraybackslash}p{8.75cm}
 |>{\raggedright\arraybackslash}p{5.25cm}|}
\hline
\textbf{Data} &
\textbf{Mechanism} &
\textbf{Advantages / limitations} &
\textbf{Representative models} \\
\hline

\Block{5-1}{\rotatebox[origin=c]{90}{\shortstack[c]{Text and\\code}}}
& Word, character, byte
& Simple and universal units; words face out-of-vocabulary issues, while characters and bytes lengthen sequences.
& Early natural language processing and byte-level models \cite{radford2019gpt2}. \\
\cline{2-4}

& BPE and variants
& Frequent subword merging improves compression; rare terms and numbers may fragment.
& GPT-2/3, CLIP, LLaMA, Llama~3 (tiktoken BPE), Mistral, Mixtral
\cite{radford2019gpt2,brown2020language,radford2021learning,
llama_paper,mistral7b,mixtral_paper,grattafiori2024llama3}. \\
\cline{2-4}

& WordPiece
& Likelihood-based subwords; moderate vocabulary but corpus-dependent segmentation.
& BERT, DistilBERT, ELECTRA \cite{devlin2019bert,sanh2019distilbert,clark2020electra}. \\
\cline{2-4}

& SentencePiece-based tokenization
& Supports alternative segmentations and language-independent processing; larger vocabularies increase embedding cost.
& T5, PaLM, Gemini \cite{t5_paper,palm_paper,gemini_report}. \\
\cline{2-4}

& Code-aware / AST
& Subwords handle identifiers; AST paths capture syntax but require parsers.
& Codex, Code Llama, code2vec
\cite{chen2021codex,roziere2023codellama,alon2019code2vec}. \\
\hline

\Block{6-1}{\rotatebox[origin=c]{90}{\shortstack[c]{Numerical and\\time series}}}
& Numerical serialization
& Reuses text LLMs; long sequences and weak numerical representation.
& LLMTime, the zero-shot LLM-based anomaly detector ZS-LAD \cite{gruver2023llmtime,gougheri2026zslad}. \\
\cline{2-4}

& Quantized tokens
& Enables categorical prediction and sampling; introduces quantization error.
& Chronos \cite{ansari2024chronos}. \\
\cline{2-4}

& Continuous patches
& Compresses sequences without scalar quantization; may obscure short transients.
& PatchTST, TimesFM, MOMENT, Moirai, Chronos-2, Moirai-MoE, TTM, Timer-S1
\cite{nie2023patchtst,das2024timesfm,goswami2024moment,
woo2024moirai,ansari2025chronos2,liu2024moiraimoe,
ekambaram2024ttm,liu2026timers1}. \\
\cline{2-4}

& Point-wise / lag features
& Preserves temporal detail or periodic patterns; longer sequences or lag dependence.
& Time-MoE, Lag-Llama \cite{shi2025timemoe,rasul2024lagllama}. \\
\cline{2-4}

& Task / learned discrete tokens
& Enables multitask learning or compact generation; requires task embeddings or learned codebooks.
& UniTS, WindFM \cite{gao2024units,windfm2025}. \\
\cline{2-4}

& Domain-specific temporal patches
& Integrates domain-specific measurements, covariates, or operating conditions; requires suitable patching and alignment.
& Tyan-WP, DeepWind, PowerPM, LiPM, Uni-TSA, LLaTSA, GridFM for NYISO \cite{tyanwp2026,deepwind2026,powerpm2024,li2025lipm,
shen2025unitsa,shen2026llatsa,sayghe2026gridfm}. \\
\hline

\Block{4-1}{\rotatebox[origin=c]{90}{\shortstack[c]{Vision and\\multimodal}}}
& Fixed / hierarchical patches
& Transformer-compatible and multiscale; may lose spatial detail.
& ViT, Swin, CLIP, LLaVA, PowerGPT
\cite{dosovitskiy2021vit,liu2021swin,radford2021learning,
liu2023visual,zhong2026powergpt}. \\
\cline{2-4}

& Vector-quantized tokens
& Discrete image generation; codebook limitations and reconstruction errors.
& VQ-VAE, DALL-E \cite{oord2017vqvae,ramesh2021dalle}. \\
\cline{2-4}

& Latent resampling / projection
& Compresses and aligns visual features; may lose details or introduce alignment errors.
& Flamingo, LLaVA, PowerGPT, Solaris \cite{flamingo_paper,liu2023visual,zhong2026powergpt,
majid2024solaris}. \\
\cline{2-4}

& Interleaved multimodal tokens
& Joint cross-modal processing; tokenization details may be undisclosed.
& Gemini, Llama~4 \cite{gemini_report,llama4}. \\
\hline

\Block{4-1}{\rotatebox[origin=c]{90}{\shortstack[c]{Graphs and\\grid-native}}}
& Node--edge / heterogeneous
& Preserves topology and component types; requires consistent graph schemas.
& GridFM, GridSFM, GENCO, LUMINA, HydraGNN, Mycelium~\cite{mazzonelli2025gridfm,yang2026gridsfm,puech2026genco,
li2026luminafm,lupopasini2026hydragnn,wei2026mycelium}. \\
\cline{2-4}

& Hierarchical graphs
& Captures multilevel dependencies; hierarchy may not reflect electrical topology.
& PowerPM \cite{powerpm2024}. \\
\cline{2-4}

& Graph-constrained temporal
& Adds structural priors; connectivity alone does not enforce physical laws.
& PriceFM \cite{yu2025pricefm}. \\
\cline{2-4}

& Physics-informed numerical representations
& Retains physical variables and supports physics-informed learning; does not guarantee feasibility.
& NYISO GridFM, GridFM, GridSFM, LiPM \cite{sayghe2026gridfm,mazzonelli2025gridfm,
yang2026gridsfm,li2025lipm}. \\
\hline
\end{NiceTabular}
\end{table*}

\subsubsection{Text tokenizers}\label{sec:texttok}
Text tokenizers convert raw text into discrete units, balancing vocabulary size, sequence length, and coverage.

\textbf{Word, character, and byte units:}
Word-level tokenization produces short, interpretable sequences but requires large vocabularies and struggles with unseen words. Character-level tokenization avoids out-of-vocabulary tokens at the cost of longer sequences, while byte-level tokenization represents 8-bit Unicode Transformation Format (UTF-8) text using 256 possible byte values but produces longer sequences than subword methods \cite{radford2019gpt2}.

\textbf{Byte pair encoding (BPE):}
BPE iteratively merges frequent adjacent characters or bytes into reusable subwords, providing bounded vocabularies and open-vocabulary coverage, although rare technical terms and numbers may be fragmented \cite{sennrich2016bpe}. GPT-2/3 use byte-level BPE, CLIP uses lower-cased BPE, and LLaMA uses SentencePiece-based BPE with digit splitting and byte fallback. Llama~3 adopts tiktoken-based BPE with a 128K-token vocabulary for improved multilingual coverage and compression \cite{grattafiori2024llama3}.

\textbf{WordPiece:}
WordPiece uses a likelihood-oriented criterion rather than frequency-based merging, representing rare words with known fragments. BERT uses a 30,000-token WordPiece vocabulary \cite{devlin2019bert}.

\textbf{Unigram and SentencePiece:}
Unigram tokenization starts with candidate subwords and prunes them according to likelihood, supporting alternative segmentations. SentencePiece implements Unigram or BPE directly on raw text, including whitespace, without language-specific pre-tokenization \cite{kudo2018sentencepiece}. It is used by T5, PaLM, and Gemini, while Mistral~7B and Mixtral~8$\times$7B report 32K-token vocabularies.

\textbf{Code tokenization:}
Code models reuse text tokenizers. Codex extends GPT-3's tokenizer with whitespace tokens to improve compression \cite{chen2021codex}, while Code Llama reuses LLaMA's BPE \cite{roziere2023codellama}. Unlike sequential subwords, abstract syntax tree (AST)-based representations such as code2vec capture structure via syntax-tree paths but require language-specific parsing \cite{alon2019code2vec}.

\subsubsection{Numbers and time series}\label{sec:numtok}
Numerical and time-series tokenization converts continuous measurements into discrete tokens or vectors, balancing precision, sequence length, and temporal information.

\textbf{Numerical serialization:}
Numerical values are converted into digit strings and processed by standard language tokenizers, as in LLMTime \cite{gruver2023llmtime} and ZS-LAD, which serializes electrical measurements as fixed-point integers for a frozen LLM \cite{gougheri2026zslad}. This reuses pretrained LLMs but lengthens sequences and poorly preserves numerical relationships.

\textbf{Scaled and quantized tokens:}
Chronos scales numerical series and maps values into discrete bins, treating forecasting as next-token classification and generating probabilistic predictions through sampling and dequantization \cite{ansari2024chronos}. This enables standard language-model objectives but introduces quantization error and resolution limitations.

\textbf{Continuous patches:}
Consecutive samples are grouped into fixed-length windows and projected into latent vectors. Patching reduces sequence length while retaining continuous values. PatchTST uses channel-independent patches \cite{nie2023patchtst}; TimesFM predicts future patches autoregressively \cite{das2024timesfm}; MOMENT reconstructs masked patches \cite{goswami2024moment}; Moirai supports multiple patch sizes \cite{woo2024moirai}; Moirai-MoE adds token-level sparse experts \cite{liu2024moiraimoe}; TTM uses adaptive patching \cite{ekambaram2024ttm}; and Chronos-2 and Timer-S1 employ patch-based representations \cite{ansari2025chronos2,liu2026timers1}. Larger patches improve efficiency but may obscure short-duration transients.

\textbf{Point-wise tokens:}
Time-MoE embeds time steps rather than patches, preserving temporal resolution at the cost of longer sequences \cite{shi2025timemoe}.

\textbf{Lag features and task tokens:}
Lag-Llama constructs tokens from lagged observations and covariates to capture periodic dependencies, although performance depends on lag selection \cite{rasul2024lagllama}. UniTS combines temporal patches with learned task tokens to support forecasting, classification, imputation, and anomaly detection with a shared backbone \cite{gao2024units}.

\textbf{Learned discrete tokens:}
WindFM employs binary spherical quantization to encode wind and weather series into hierarchical discrete tokens, followed by autoregressive Transformer pretraining \cite{windfm2025}. This combines signal compression with language-model-style generation, although reconstruction quality depends on the learned codebook.

\textbf{Multi-source and masked patches:}
Energy-domain FMs extend temporal representations with domain-specific information. Tyan-WP and DeepWind combine power and meteorological patches with site metadata \cite{tyanwp2026,deepwind2026}; PowerPM masks hierarchical electricity measurements \cite{powerpm2024}; LiPM masks irregular battery signals \cite{li2025lipm}; and Uni-TSA and LLaTSA represent transient trajectories through temporal patches, with LLaTSA adding textual operating-condition descriptions \cite{shen2025unitsa,shen2026llatsa}.
\subsubsection{Images, video, and multimodal inputs}\label{sec:imgtok}
Visual and multimodal tokenization converts images, video, and other modalities into discrete or continuous representations suitable for shared FM backbones.

\textbf{Fixed and hierarchical visual patches:}
Vision Transformer (ViT) divides images into fixed patches and projects them into embeddings, reducing spatial resolution \cite{dosovitskiy2021vit}. Swin Transformer uses hierarchical patches and shifted-window attention \cite{liu2021swin}, while ConvNeXt adopts convolutional patchification \cite{liu2022convnext}. CLIP provides image encoders reused by Large Language and Vision Assistant (LLaVA), while PowerGPT projects visual features into an LLM for power-equipment inspection \cite{radford2021learning,liu2023visual,zhong2026powergpt}.

\begin{figure}[b]\centering
\includegraphics[width=1\columnwidth,height=0.18\textheight,keepaspectratio]{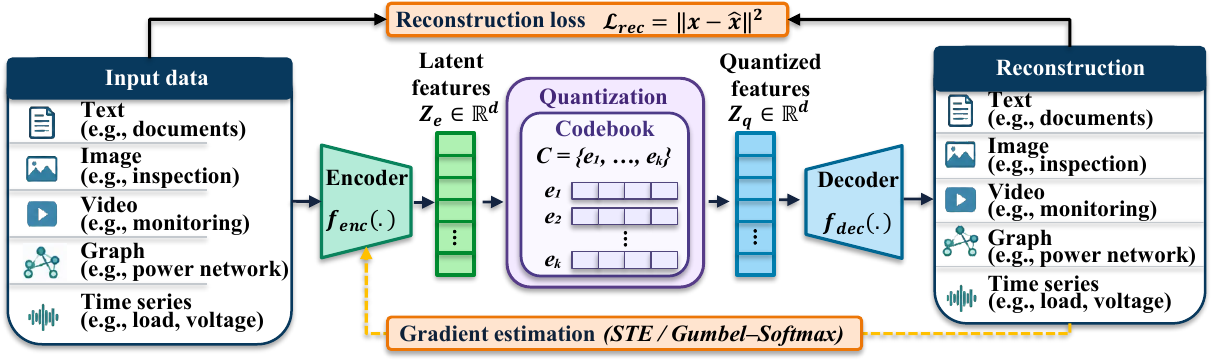}
\vspace{-5mm}
\caption{Discrete tokenization by vector quantization \cite{oord2017vqvae}.}\label{fig:vq}
\end{figure}

\textbf{Vector-quantized visual tokens:}
As illustrated in Fig. \ref{fig:vq}, vector quantization maps continuous features to discrete codebook entries by (\ref{eq:VQVT}).
\begin{equation}
z_i=\arg\min_k \|h_i-c_k\|_2
\label{eq:VQVT}
\end{equation}
The vector-quantized variational autoencoder (VQ-VAE) introduced this representation \cite{oord2017vqvae}, and DALL-E uses discrete image tokens for autoregressive image generation \cite{ramesh2021dalle}. This approach is adopted by WindFM for wind-series representation.

\textbf{Latent resampling, projection, and prompt tokens:}
Flamingo compresses visual features into 64 latent tokens using a Perceiver Resampler and conditions a frozen language model (LM) through gated cross-attention \cite{flamingo_paper}. LLaVA projects CLIP features into the LLM embedding space \cite{liu2023visual}, while the Segment Anything Model (SAM) encodes points, boxes, and masks as prompts for segmentation \cite{kirillov2023sam}. Solaris uses patches and Perceiver-style tokens for multi-wavelength solar images \cite{majid2024solaris}.

\subsubsection{Graphs and grid-native representations}\label{sec:graphtok}
Graph-based FMs typically do not serialize a network into a token sequence; they keep nodes and edges as units and embed their attributes separately while preserving adjacency, as in the graph convolutional networks that underlie many of them \cite{kipf2017gcn}. In a power grid, a bus carries voltage and injection features and a branch carries impedance and rating features. Heterogeneous graph tokens give each component class (buses, branches, generators, loads) its own embedding so that component semantics and electrical structure are retained; GridSFM and GENCO use such type-specific embeddings and Mycelium extends them to distribution feeders \cite{yang2026gridsfm,puech2026genco,wei2026mycelium}. GridFM encodes bus features ($P$, $Q$, $V$, $\theta$) on a bus graph and reconstructs masked values \cite{mazzonelli2025gridfm}. Hierarchical representations such as PowerPM's city--district--user tree organize entities by administrative level rather than electrical topology \cite{powerpm2024}, and graph-constrained temporal representations such as PriceFM keep regional time-series embeddings but restrict attention to connected regions with a transmission-derived mask \cite{yu2025pricefm}. Graph batching, long-range dependencies, and transferable structural encodings remain open issues.

\subsubsection{Summary and implications for power systems}\label{sec:tokensummary}
Table~\ref{tab:tokenizers_fms} compares the input representations
reviewed above. Text tokenization is relatively standardized,
whereas TSFMs employ serialization, quantization,
patching, and point-wise representations. Quantization enables
language-model objectives but introduces numerical error, while
patching preserves continuous values at the risk of missing
short transients. For power systems, supervisory control and data acquisition (SCADA), advanced metering infrastructure (AMI), weather, and
market data benefit from temporal patches and covariates;
high-frequency waveforms require compact representations;
inspection images use visual patches; and electrical networks
require topology-aware node and edge features. These choices
are revisited for power-system FMs in Section~\ref{sec:evolution}.

\vspace{-1mm}
\subsection{Embeddings and Positional Encoding}\label{sec:embeddings}
Embeddings map discrete tokens or continuous input 
representations into latent vectors compatible with 
the dimensionality of the model backbone. This section reviews embeddings and positional encodings and distinguishes input embeddings from contextual vectors.

\subsubsection{Token and projection embeddings}\label{sec:tokemb}

Token and projection embeddings convert input units into numerical vectors that match the model's hidden dimension. \emph{Token embeddings} assign a learned vector to each discrete token using an embedding matrix $E\in\mathbb{R}^{N_{\rm voc}\times d}$:
\begin{equation}
\mathbf e_i=E_{z_i}
\end{equation}
where $N_{\rm voc}$ is the vocabulary size and $d$ is the embedding dimension. Originating from word representations such as Word2Vec, this approach is used by GPT, BERT, T5, LLaMA, and Pathways Language Model (PaLM). These vectors do not independently encode context or position. \emph{Projection embeddings} map continuous inputs (e.g., image or time-series patches) to vectors:
\begin{equation}
\mathbf e_i=W_{\rm in}\mathbf x_i+\mathbf b_{\rm in}
\label{eq:patch}
\end{equation}
where $\mathbf x_i$ is the input feature vector. ViT applies this to image patches \cite{dosovitskiy2021vit}, while TimesFM, MOMENT, and Moirai use projections of temporal patches \cite{das2024timesfm,goswami2024moment,woo2024moirai}. Unlike discrete token embeddings, projections retain continuous input values without quantization, although their effectiveness depends on input normalization and patch design. Chronos quantizes values into bins and embeds them as tokens \cite{ansari2024chronos}.

\subsubsection{Positional encoding}\label{sec:positional}

Positional encoding provides information about the order or location of input tokens. Since self-attention does not inherently recognize token order, positional information must be added to distinguish different sequences and spatial relationships. Four main approaches are used in the surveyed FMs.

\begin{itemize}
\item \emph{Absolute positional encodings:} assign each token a vector based on its position in the sequence. The original Transformer uses fixed sinusoidal functions \cite{vaswani2017attention}, while BERT learns a separate positional vector for each position \cite{devlin2019bert}.

\item \emph{Relative positional encodings:} represent the distance between tokens rather than their absolute positions. T5 adds learned distance-dependent biases to attention scores \cite{t5_paper}; DeBERTa separates content and position information \cite{he2021deberta}; and ALiBi applies a fixed penalty based on token distance to support longer sequences \cite{alibi}.

\item \emph{Rotary position embeddings (RoPE):} encode positions by rotating query and key vectors, allowing attention to capture relative positions \cite{rope}. PaLM, LLaMA, and Mistral use RoPE \cite{palm_paper,llama_paper,mistral7b}.

\item \emph{Structural encodings:} encode nontext structure such as time-series timestamps, intervals, and variable IDs or graph distances and links. GridSFM encodes electrical-network relationships \cite{yang2026gridsfm}.
\end{itemize}

In power systems, temporal, geographic, and electrical positions represent different relationships. For example, electrically adjacent buses may be geographically distant.

\subsubsection{Segment, type, modality, and structural embeddings}\label{sec:segemb}

Beyond token content and position, additional embeddings identify the type, source, or structure of input information. For example, BERT combines token, positional, and segment embeddings as
\begin{equation}
H_i^{(0)}=E_{z_i}+P_i+S_i
\label{eq:embed}
\end{equation}
where $E_{z_i}$ represents the token, $P_i$ its position, and $S_i$ its input segment \cite{devlin2019bert}. For multimodal inputs, learned projections map different data types into compatible representations. CLIP projects text and image features into a shared space,
\begin{equation}
\mathbf u=W_{\rm text}\mathbf h_{\rm text}, \qquad
\mathbf v=W_{\rm image}\mathbf h_{\rm image}
\end{equation}
where matched text--image pairs are trained to have similar representations \cite{radford2021learning}. LLaVA maps visual features into an LLM's embedding \cite{liu2023visual}, while Flamingo incorporates them through gated cross-attention \cite{flamingo_paper}.

For graph-based FMs, node and edge features are embedded while network connectivity is preserved through message passing or attention \cite{kipf2017gcn}. In power systems, this allows buses and branches to be represented using electrical properties such as voltage, power injection, and impedance rather than arbitrary node indices.

\subsubsection{Special, task, and prompt embeddings}\label{sec:specialemb}

Special, task, and prompt embeddings are learned vectors that guide a model's behavior rather than represent input data. BERT uses \texttt{[CLS]} (classification token) to summarize a sequence and \texttt{[SEP]} (separator token) to separate text segments, while UniTS uses task tokens to identify operations such as forecasting or classification. Similarly, the Perceiver Resampler uses learned queries to extract visual information, and SAM uses prompt embeddings to guide image segmentation. Soft-prompt and prefix tuning introduce trainable vectors to adapt pretrained models without updating the backbone (Section~\ref{sec:adapt}).

\subsection{Backbone Architectures and Core Techniques}
\label{sec:backbones}

After tokenization and embedding, the input vectors are processed by the
\emph{backbone}, the main neural network that learns relationships among
inputs and produces context-dependent representations. Transformers are
the dominant backbones in language, multimodal, and many time-series
FMs, while graph, convolutional, state-space, and neural-operator
architectures offer alternative ways to model different data structures.
This section introduces their main mechanisms and the architectural
choices relevant to power-system FMs.

\subsubsection{Transformer layers and attention}

\begin{figure}[!t]
\centering
\includegraphics[width=0.8\columnwidth]{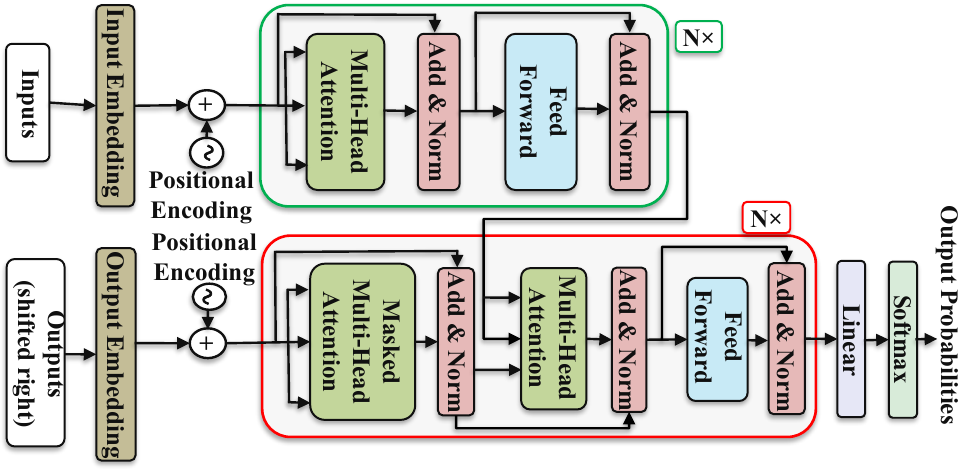}
\caption{Original Transformer encoder--decoder architecture
\cite{vaswani2017attention}.}
\vspace{-2mm}
\label{fig:transformer_orig}
\end{figure}

The Transformer uses \emph{attention} to determine how information
from different input units contributes to their representations,
replacing the recurrent processing used in earlier sequence models and was originally introduced as an encoder--decoder architecture in \cite{vaswani2017attention}. This architecture
combines attention with position-wise feed-forward neural networks
(FFNs), residual connections, and normalization, as illustrated in
Fig.~\ref{fig:transformer_orig}.

\textbf{Attention mechanism:}
Attention allows each input unit to gather information from other
relevant units. For input representations
$H\in\mathbb{R}^{n\times d}$, three projections yield
\emph{queries} ($Q$), \emph{keys} ($K$), and \emph{values} ($V$):
\begin{equation}
Q=HW_Q,\qquad K=HW_K,\qquad V=HW_V
\end{equation}
Queries represent the information being sought, keys determine
which units are relevant, and values provide the information to
combine. Their interactions are calculated using scaled dot-product
attention by (\ref{eq:attention}).
\begin{equation}
\mathrm{Attn}(Q,K,V)=
\mathrm{softmax}\!\left(
\frac{QK^\top}{\sqrt{d_k}}+M
\right)V
\label{eq:attention}
\end{equation}
where $d_k$ is the key dimension and $M$ is an optional mask that
controls which positions can interact. The resulting attention
weights determine how information from different positions is
combined.

\textbf{Attention types:}
Depending on how queries, keys, values, and masks are constructed,
Transformers use different attention mechanisms:

\begin{itemize}

\item \emph{Bidirectional self-attention:}
Each token attends to all positions,
using both preceding and following context.
This is commonly used in encoder-only models such as BERT for
representation learning, classification, and masked reconstruction
\cite{devlin2019bert}.

\item \emph{Causal self-attention:}
A triangular mask prevents each position from accessing future
positions. This enables autoregressive prediction, where an output
uses only earlier information.
Decoder-only models such as GPT and LLaMA use this mechanism
\cite{brown2020language,llama_paper}, as do
TSFMs that predict future measurements or patches.

\item \emph{Cross-attention:}
Queries are obtained from one representation, while keys and
values come from another. In encoder--decoder models such as T5,
this allows the decoder to generate outputs using information
from the encoded input \cite{t5_paper}. The same principle can
connect different modalities, such as visual and textual features.

\end{itemize}

\begin{figure}[t]\centering
\includegraphics[width=0.7\columnwidth,height=0.18\textheight,keepaspectratio]{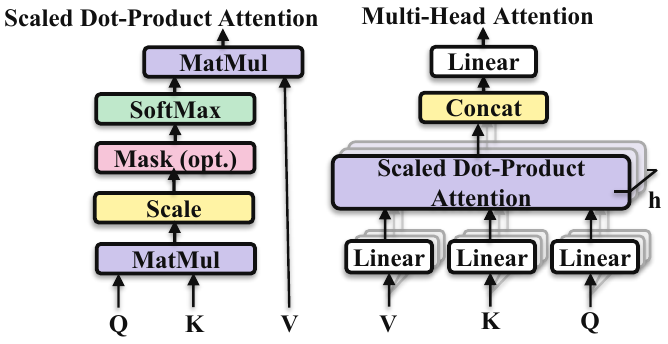}
\vspace{-2mm}
\caption{Scaled dot-product attention and MHA
with $h$ parallel heads \cite{vaswani2017attention}.}
\vspace{-2mm}
\label{fig:mha}
\end{figure}

These mechanisms determine \emph{which information is available}
to each position. Multi-head attention (MHA) instead determines
\emph{how multiple relationships are learned simultaneously}.
It applies several attention operations with different learned
projections:
\begin{equation}
\mathrm{MHA}(H)=\mathrm{Concat}(\mathrm{head}_1,\ldots,\mathrm{head}_h)W_O
\end{equation}
where $h$ is the number of heads and $W_O$ combines their outputs.
Different heads can capture complementary dependencies, such
as short- and long-range temporal relationships. However, full
attention computes interactions between all token pairs, giving
$O(n^2)$ attention complexity. Fig.~\ref{fig:mha} illustrates
scaled dot-product and MHA.

\textbf{Transformer configurations and layers:}
The combination of attention mechanisms produces three
main architectures. Encoder-only models use bidirectional
attention to learn representations; decoder-only models use
causal attention for autoregressive generation; and
encoder--decoder models combine bidirectional encoding with
causal decoding and cross-attention. Thus, their main
difference is how information flows through the network,
rather than the underlying attention operation.

Beyond attention, each Transformer layer applies an FFN
independently to the representation at each position.
Residual connections preserve information across layers,
while normalization supports stable training. Modern models
commonly use the pre-normalized form in (\ref{eq:FFN}) which improves optimization in deep networks
\cite{xiong2020prenorm}. 
\begin{equation}
\begin{aligned}
U &= H+\mathrm{MHA}(\mathrm{Norm}(H))\\
H' &= U+\mathrm{FFN}(\mathrm{Norm}(U))
\label{eq:FFN}
\end{aligned}
\end{equation}
Later architectures
replace the original rectified linear unit activation with Gaussian error linear unit (GELU) or gated FFNs
such as Swish gated linear unit (SwiGLU) \cite{hendrycks2016gelu,swiglu}, and often
use root mean square layer normalization (RMSNorm) as a simpler alternative to LayerNorm
\cite{ba2016layernorm,rmsnorm}. For power-system applications, these architectural choices
support different tasks. Bidirectional attention can learn
representations for missing-data recovery and anomaly
detection, causal attention supports forecasting, and
cross-attention can combine measurements with external
information. Nevertheless, standard attention does not
inherently enforce electrical connectivity or physical
constraints, motivating the structural mechanisms
discussed later.

\subsubsection{Efficient attention and sparse experts}

Although attention captures dependencies across a sequence,
its computational and memory requirements can become
substantial for long inputs. Several techniques improve
efficiency by changing the accessible context, reducing
stored attention states, or optimizing the attention
calculation itself.

\begin{figure}[!t]
\centering
\includegraphics[width=0.8\columnwidth]{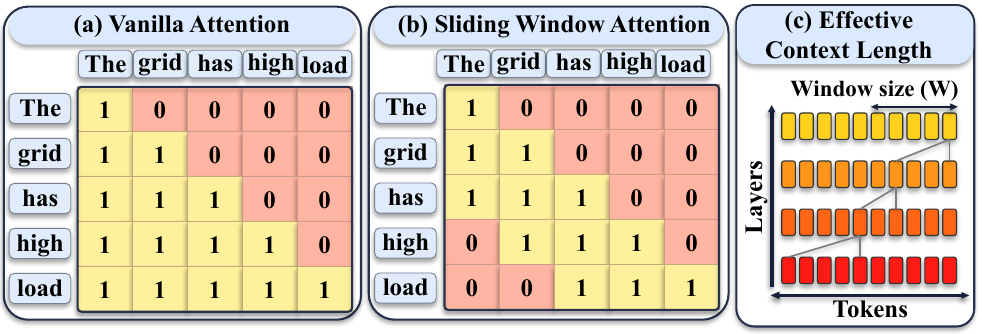}
\vspace{-2mm}
\caption{Causal full attention and sliding-window attention \cite{mistral7b}.}
\vspace{-2mm}
\label{fig:swa}
\end{figure}

\textbf{Restricted and structured attention:}
Full attention allows interactions between all positions,
whereas restricted attention considers only selected pairs.
Sliding-window attention limits each position to a local
window, reducing computation while allowing information
to propagate farther through stacked layers
\cite{mistral7b}. Sparse or graph-based masks similarly
restrict interactions according to predefined relationships,
such as connections between regions or network components.
These methods limit interactions but may need more layers to capture distant dependencies.
Fig.~\ref{fig:swa} compares causal and sliding-window attention.

\textbf{Key--value sharing and compression:}
During autoregressive inference, previously computed keys
and values are stored in a \emph{key--value (KV) cache}
to avoid recomputation. Standard MHA uses separate key
and value projections for each attention head.
Multi-query attention (MQA) shares one key/value head
among all query heads \cite{multi_query_attention},
while grouped-query attention (GQA) shares them within
groups \cite{gqa2023}. Both reduce KV-cache memory,
with different trade-offs between efficiency and
representation capacity. Multi-head latent attention (MLA) further compresses
the key/value information into low-dimensional latent
representations, reducing memory requirements as
demonstrated in DeepSeek-V2 and DeepSeek-V3
\cite{deepseekv2}. These techniques are
useful for long-context generation,
which needs more attention memory.

\textbf{Memory-efficient attention computation:}
Unlike restricted attention, FlashAttention preserves
the exact attention operation but changes its
implementation. It uses memory-aware tiling to reduce
data movement and avoids storing the full attention
matrix in high-bandwidth memory
\cite{dao2022flashattention}. Therefore, it improves
practical memory efficiency without changing which
tokens can attend to one another or eliminating the
quadratic arithmetic cost of full attention. These approaches address different limitations:
restricted attention changes \emph{which positions
interact}, MQA/GQA and MLA reduce \emph{what must
be stored}, and FlashAttention improves \emph{how
attention is computed}. Table~\ref{tab:attention}
compares them.

\begin{table}[b]
\centering
\scriptsize
\setlength{\tabcolsep}{2pt}
\vspace{-2mm}
\caption{Attention Mechanisms and Efficiency Techniques}
\vspace{-2mm}
\label{tab:attention}
\begin{tabularx}{\columnwidth}{
|P{1.65cm}|Y|P{1.55cm}|P{1.5cm}|}
\hline
\textbf{Mechanism} &
\textbf{What changes} &
\textbf{Examples} &
\textbf{Trade-off}\\
\hline
Full attention &
All permitted positions interact; $O(n^2)$ cost &
Transformer, BERT &
Quadratic scaling\\
\hline
Causal attention &
Future positions masked &
GPT, TimesFM &
No future context\\
\hline
Cross-attention &
Queries attend to another representation &
T5, Flamingo &
Extra computation\\
\hline
MQA / GQA &
Shared key/value heads &
PaLM, LLaMA, Mistral &
Lower KV memory\\
\hline
MLA &
Compressed latent KV representations &
DeepSeek-V2/V3 &
Compression overhead\\
\hline
Sliding window &
Local token interactions &
Mistral 7B &
Limited direct context\\
\hline
Sparse / graph mask &
Structurally selected interactions &
PriceFM &
Mask-dependent context\\
\hline
FlashAttention &
Memory-efficient exact attention &
Modern FMs &
Kernel-dependent\\
\hline
\end{tabularx}
\end{table}

\textbf{Sparse MoE:}
While these mechanisms improve attention
efficiency, MoE increases model capacity by modifying
the FFN rather than the attention operation.
Instead of processing every token through one dense
FFN, a learned router selects a few specialized experts
\cite{fedus2022switch}:
\begin{equation}
\mathrm{MoE}(u)=
\sum_{e\in\mathrm{TopK}(r(u),k)}
g_e(u)\,\mathrm{FFN}_e(u)
\label{eq:moe}
\end{equation}
where $r(u)$ produces routing scores, $k$ is the
number of selected experts, and $g_e(u)$ determines
their contributions. Thus, model capacity can increase
without activating every expert for each token.

\begin{figure}[!t]
\centering
\includegraphics[width=0.5\columnwidth]{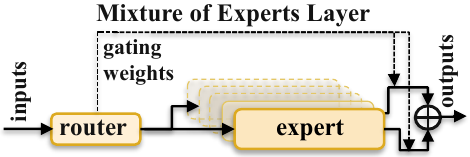}
\caption{Sparse MoE routing, where each
input activates two experts
\cite{mixtral_paper}.}
\vspace{-2mm}
\label{fig:moe}
\end{figure}

Mixtral~8$\times$7B, for example, routes each token
to two of eight experts \cite{mixtral_paper}.
Related sparse-expert architectures are used in
Time-MoE and Moirai-MoE for time-series modeling
\cite{shi2025timemoe,liu2024moiraimoe}, and in
DeepWind and PriceFM for energy-domain forecasting
\cite{deepwind2026,yu2025pricefm}. However, MoE
requires additional memory for expert parameters,
introduces routing and communication costs, and may
need load-balancing mechanisms to prevent expert
underutilization \cite{fedus2022switch}.
Fig.~\ref{fig:moe} shows the routing.

These mechanisms are relevant to power-system FMs
because electrical measurements often form long,
multivariate sequences with changing operating
conditions. Efficient attention reduces computational
requirements, while sparse experts allow greater
model capacity. However, neither mechanism alone
ensures that learned dependencies correspond to
electrical relationships or physical operating regimes.

\subsubsection{Backbones beyond Transformers}

Not all FMs rely on attention-based Transformers.
Alternative backbones introduce different assumptions
about the structure and relationships of input data.

Convolutional neural networks (CNNs) learn local and
multiscale spatial features, making them suitable for
image-based representations
\cite{liu2022convnext}.
GNNs instead exchange
information along explicit graph edges, naturally
representing interconnected components and
variable-size networks \cite{kipf2017gcn}.
Neural operators learn mappings between functions
and can generalize across spatial discretizations,
providing another approach to modeling physical
systems \cite{li2021fno}. For long sequential data, state-space models such as
Mamba provide approximately linear sequence-length
scaling, while Mamba-2 connects
state-space computations with structured attention
through state-space duality \cite{gu2023mamba}.
Generative approaches, including diffusion models,
flow matching, and Diffusion Transformers, learn
distributions over possible samples or trajectories
\cite{ho2020ddpm,lipman2023flowmatching,peebles2023dit}.
GraphCast and Aurora learn to simulate large-scale
physical systems \cite{lam2023graphcast,bodnar2025aurora}.

For power-system FMs, these backbones offer
complementary capabilities: GNNs represent electrical
networks, state-space models efficiently process long
measurement sequences, neural operators approximate
physical mappings, and generative models represent
uncertain future trajectories. The appropriate
architecture therefore depends on the data structure,
target task, and required physical consistency.

\subsection{Output Heads and Prediction Interfaces}
\label{sec:outputheads}

After the backbone processes the input embeddings, an \emph{output head} converts contextual representations into predictions for a task. While the backbone learns relationships among inputs, the output head determines whether the model generates tokens, predicts numerical values, reconstructs missing information, or produces other task-specific outputs. The main head types follow.

\textbf{Token-prediction heads:}
These heads predict the next token by projecting the hidden state onto the vocabulary and applying softmax:
\begin{equation}
p(z_{t+1}\mid z_{\leq t})=
\mathrm{softmax}(W_{\rm out}h_t+b_{\rm out})
\end{equation}
where $h_t$ is the contextual representation and $W_{\rm out}$ maps it to vocabulary scores. GPT and LLaMA use this approach for text generation \cite{brown2020language,llama_paper}, while Chronos uses quantized time series for probabilistic forecasting \cite{ansari2024chronos}.

\textbf{Classification and regression heads:}
Classification heads map a selected or pooled representation into class scores, while regression heads directly predict continuous numerical values. For example, BERT uses classification heads for text understanding \cite{devlin2019bert}, whereas time-series and power-system FMs can use regression heads to predict load, generation, voltage, or system states. These heads allow a pretrained backbone to support different tasks through lightweight output layers.

\textbf{Probabilistic forecasting heads:}
Unlike deterministic regression, probabilistic heads represent uncertainty by predicting distribution parameters, quantiles, or multiple possible future trajectories. Lag-Llama, for example, predicts the parameters of a Student-$t$ distribution \cite{rasul2024lagllama}, while Moirai uses a mixture-distribution head \cite{woo2024moirai}. Such outputs are useful for power system forecasting, where uncertainty in load, renewable generation, and electricity prices affects operational decisions.

\textbf{Reconstruction and generative heads:}
Reconstruction heads recover missing or corrupted inputs using the contextual representations learned by the backbone. MOMENT reconstructs masked time-series patches \cite{goswami2024moment}, while PowerPM applies masked modeling to electricity measurements \cite{powerpm2024}. Generative models instead use outputs such as predicted noise or velocity to progressively construct samples, as in diffusion and flow-matching methods \cite{ho2020ddpm,lipman2023flowmatching}. These approaches support missing data recovery and the generation of plausible future scenarios.

\textbf{Graph and multi-task heads:}
Graph-based heads generate predictions for individual nodes, edges, or entire networks using representations that retain structural relationships. In power systems, these outputs may correspond to bus voltages, branch flows, or network-level conditions, as demonstrated by grid-native models such as GridFM and GridSFM \cite{mazzonelli2025gridfm,yang2026gridsfm}. Multi-task FMs can attach several heads to a shared backbone to perform forecasting, classification, reconstruction, or other tasks without training separate feature extractors.

The modular FM architecture enables a shared pretrained backbone to serve multiple tasks, although the accuracy, uncertainty, and physical feasibility of its outputs depend on the training objectives and domain-specific constraints.

\section{Representative General FMs and Their Structure}
\label{sec:models}

This section examines how representative general FMs combine the components
introduced in Section~\ref{sec:arch}. These models matter for the remainder of
this paper because most power-system FMs reuse or adapt their designs, including
causal decoding, masked modeling, encoder--decoder learning, sparse experts, and
vision--language integration. Understanding them clarifies what power-system
models inherit from general FMs and what they must add, particularly electrical
topology and physical constraints.

\subsection{GPT: Causal Decoder FMs}

\begin{figure}[!t]
\centering
\includegraphics[width=0.8\columnwidth]{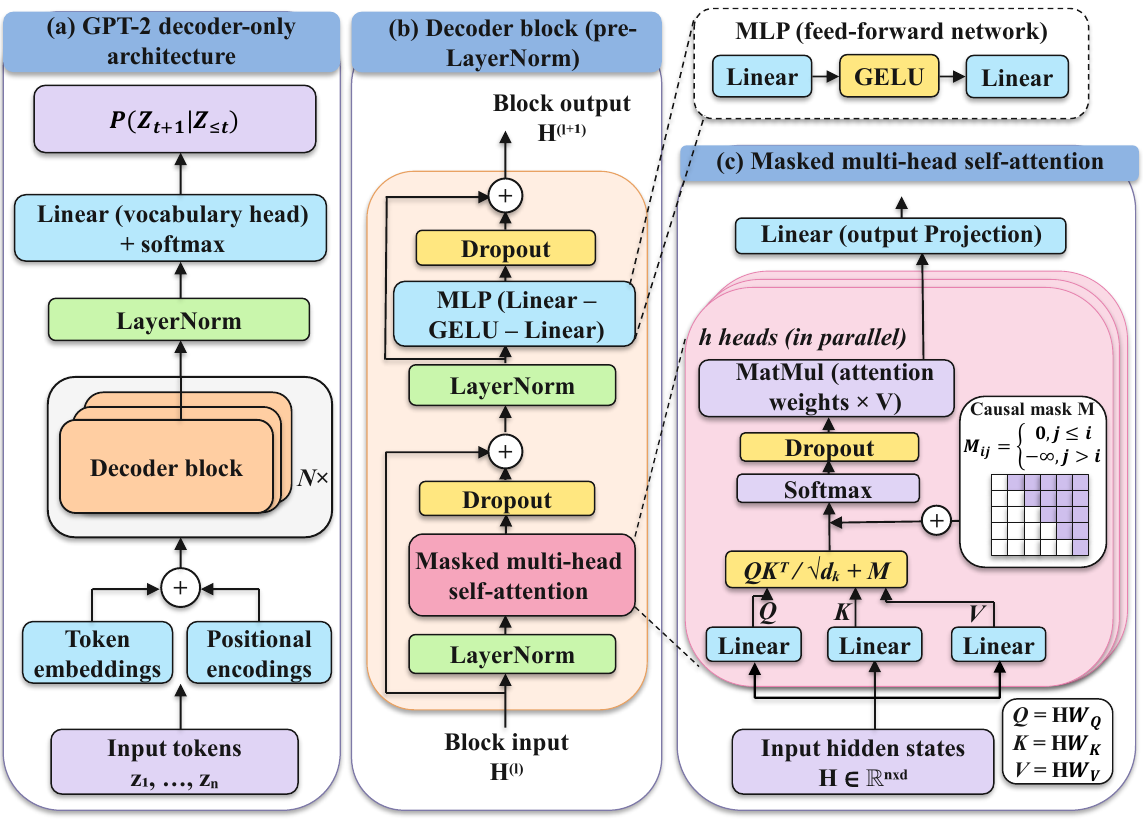}
\caption{GPT-2 decoder-only Transformer architecture, including decoder block and masked multi-head self-attention \cite{fluid_gpt}.}
\vspace{-2mm}
\label{fig:gpt2}
\end{figure}

The GPT family uses a decoder-only Transformer with causal self-attention for autoregressive next-token prediction \cite{radford2019gpt2}, as illustrated in Fig.~\ref{fig:gpt2}. GPT-1 established \emph{generative pretraining followed by supervised fine-tuning (SFT)}, where a model first learns general representations from large unlabeled text corpora and then updates its weights using labeled examples for specific downstream tasks \cite{radford2018gpt1}. GPT-2 expanded this architecture to 1.5B parameters and introduced byte-level BPE, which represents text using frequently occurring byte sequences. It also demonstrated zero-shot task transfer, where natural-language prompts guide predictions without task-specific fine-tuning \cite{radford2019gpt2}. GPT-3 further scaled the model to 175B parameters and demonstrated \emph{ICL}, where instructions and examples supplied in the prompt guide the model without updating its weights. This supports zero-shot, one-shot, and few-shot learning, with zero, one, or several examples \cite{brown2020language}.

Beginning with GPT-4, detailed architectural specifications, including layer configurations, parameter counts, and training procedures, have not been publicly disclosed. Later generations introduced advances in multimodal learning, allowing models to process information beyond text, longer context windows for handling larger inputs, and improved reasoning and coding capabilities. They also expanded \emph{tool use}, where models interact with external functions or software, and \emph{agentic workflows}, where models coordinate multiple actions to complete complex tasks. The latest GPT-6.2 Sol and 6.3 Astra models extend these capabilities toward complex reasoning, professional coding, and computer use. The evolution of GPT reflects a shift from generative pretraining and SFT toward ICL, multimodal processing, and tool use.

\begin{figure}[!t]
\centering
\includegraphics[width=0.9\columnwidth]{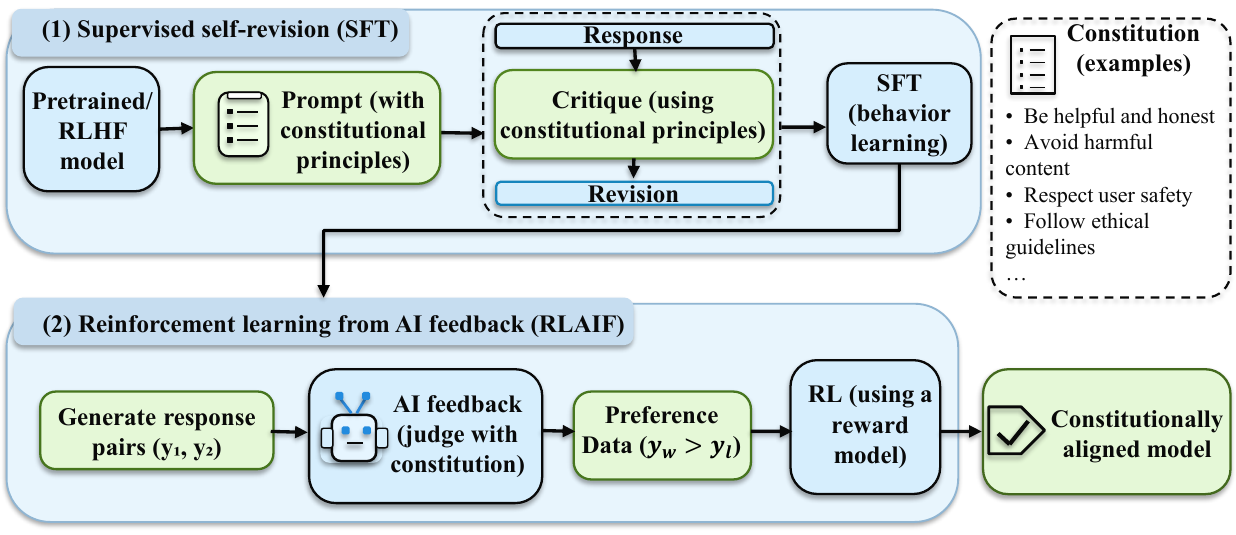}
\vspace{-2mm}
\caption{CAI training through supervised self-revision and RLAIF \cite{bai2022constitutional}.}
\vspace{-2mm}
\label{fig:constitutional_ai}
\end{figure}

\subsection{Claude: Long-Context, Multimodal, and Agentic FMs}
Claude is Anthropic's family of autoregressive Transformer-based FMs, distinguished by its emphasis on alignment, long-context processing, and agentic capabilities. Claude's detailed layer configurations and parameter counts have not been publicly disclosed. Claude~3 supports text and image inputs with context windows of up to 200k tokens \cite{anthropic_claude}. Claude~3.7 Sonnet introduced \emph{hybrid reasoning}, allowing the model to provide direct responses or use extended thinking for more complex problems. Later Claude~4.x and Claude~5.x models advanced reasoning, coding, tool use, and \emph{agentic workflows}, where the model performs multiple steps, interacts with external tools, and uses their results to complete tasks \cite{anthropic_claude}.

A major technique developed by Anthropic is \emph{Constitutional AI (CAI)}, an alignment approach that guides model behavior using predefined natural-language principles, called a \emph{constitution}, rather than relying exclusively on human feedback. As illustrated in Fig.~\ref{fig:constitutional_ai}, CAI involves two stages  \cite{bai2022constitutional}. First, the model generates responses, critiques them against constitutional principles, and revises them. These revised responses are then used for SFT. Second, another AI model compares candidate responses according to the same principles, generating preference data for \emph{reinforcement learning from AI feedback (RLAIF)}. In RLAIF, AI-generated preferences provide the reward signal for improving model behavior, reducing dependence on human preference annotations compared with \textit{reinforcement learning from human feedback (RLHF)}. Claude extends pretrained Transformers through constitutional alignment, extended reasoning, multimodal processing, and tool-assisted workflows.

\vspace{-2mm}

\subsection{BERT: Bidirectional Encoder FMs}

\begin{figure}[!t]
\centering
\includegraphics[width=1\columnwidth]{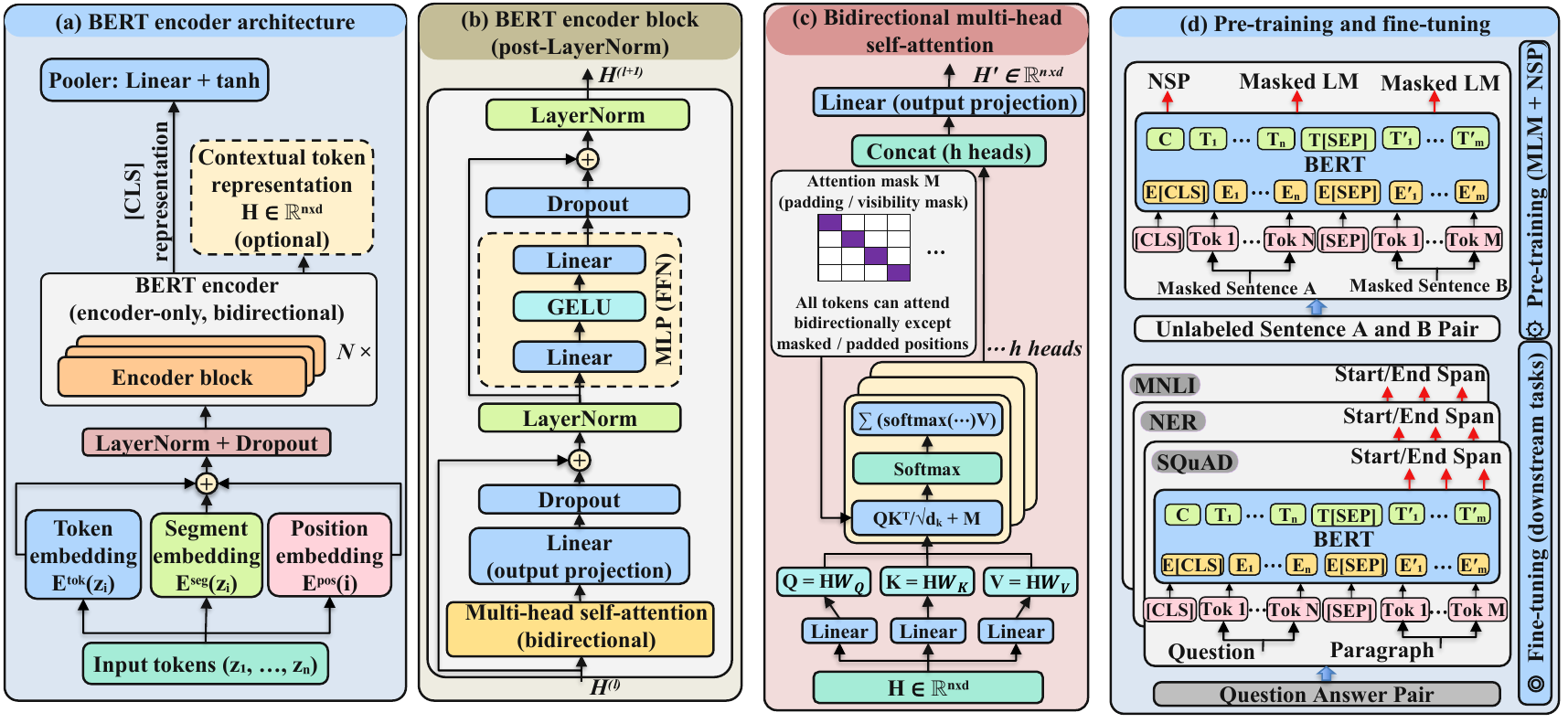}
\vspace{-7mm}
\caption{BERT encoder architecture with bidirectional self-attention and feed-forward layers \cite{devlin2019bert}.}
\vspace{-2mm}
\label{fig:bert_arch}
\end{figure}

BERT introduced an encoder-only FM that uses bidirectional self-attention to learn representations from both preceding and following context \cite{devlin2019bert}. 
Unlike GPT's autoregressive generation, BERT learns contextual representations for language understanding and reconstruction tasks. As illustrated in Fig.~\ref{fig:bert_arch}(a)--(c), BERT uses WordPiece tokenization, combines token, segment, and positional embeddings, and processes them through stacked Transformer encoder blocks with bidirectional self-attention. BERT introduced two pretraining objectives: \emph{Masked Language Modeling (MLM)}, which reconstructs randomly masked tokens using surrounding context, and \emph{Next Sentence Prediction (NSP)}, which determines whether one sentence follows another. After pretraining, task-specific output heads are added, and the model is fine-tuned for classification, token labeling, or question answering. These pretraining and fine-tuning stages are illustrated in Fig.~\ref{fig:bert_arch}(d) \cite{devlin2019bert}.

Later BERT variants introduced improvements in pretraining efficiency, model size, and representation learning. RoBERTa optimized BERT pretraining through larger datasets, longer training, dynamic masking (changing masked positions across training passes), and removal of NSP \cite{liu2019roberta}. ALBERT reduced model parameters through \emph{factorized embeddings}, which separate vocabulary embedding size from hidden dimension, and \emph{cross-layer parameter sharing}, where multiple encoder layers reuse the same weights. It also replaced NSP with \emph{Sentence Order Prediction (SOP)}, which distinguishes correctly ordered sentence pairs from reversed pairs \cite{lan2020albert}. 

DistilBERT introduced \emph{knowledge distillation}, where a smaller student model learns to reproduce the predictions and representations of a larger BERT teacher, reducing model size and inference cost \cite{sanh2019distilbert}. ELECTRA proposed \emph{Replaced Token Detection (RTD)}, where a generator replaces selected tokens with plausible alternatives and a discriminator predicts whether each token is original or replaced. This allows the model to learn from more token positions than standard MLM \cite{clark2020electra}. DeBERTa further improved representation learning through \emph{disentangled attention}, which separately models token content and relative positional relationships. Its attention scores combine content--content, content--position, and position--content interactions \cite{he2021deberta}. DeBERTa also introduced an Enhanced Mask Decoder (EMD) that incorporates absolute positional information during decoding and Scale-Invariant Fine-Tuning (SiFT) to improve robustness through normalized embedding perturbations. Table~\ref{tab:sizes} summarizes the main differences among these models. Overall, BERT family models established bidirectional pretraining for reusable contextual representations, improving training efficiency, parameter sharing, model compression, and positional modeling. These principles are particularly relevant to time series and power-system FMs that use masked reconstruction, representation learning, and anomaly detection rather than autoregressive generation.

\subsection{T5: Encoder--Decoder FMs}

\begin{figure}[!t]
\centering
\includegraphics[width=\columnwidth]{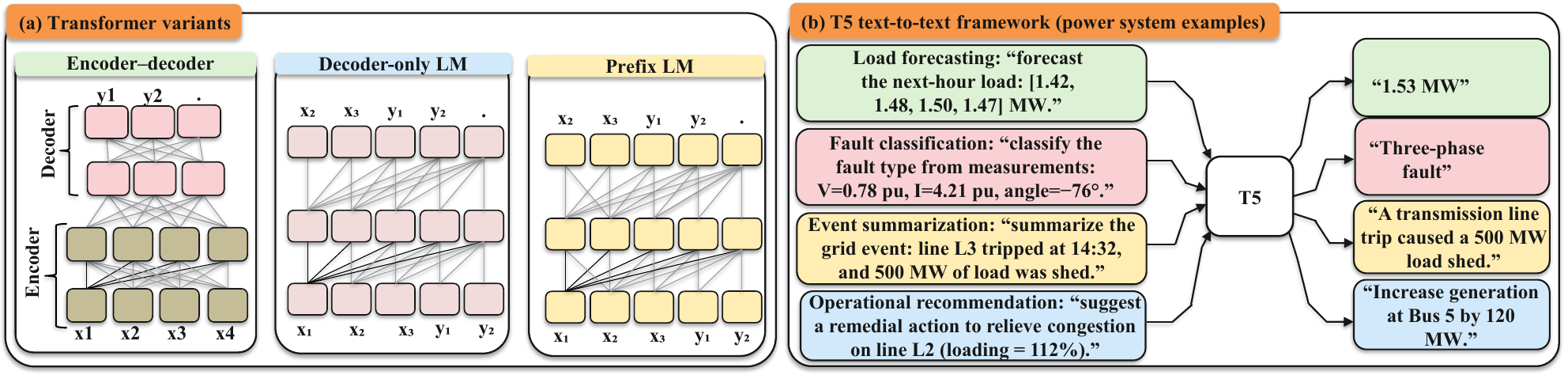}
\vspace{-6mm}
\caption{T5 architecture and task formulation: (a) Transformer configurations compared in T5 and (b) tasks expressed using a text-to-text interface \cite{t5gemma2025}.}
\vspace{-2mm}
\label{fig:t5_variants}
\end{figure}

T5 uses an encoder--decoder architecture with bidirectional self-attention in the encoder and causal self-attention with cross-attention in the decoder \cite{t5_paper}. As shown in Fig.~\ref{fig:t5_variants}(a), this differs from decoder-only language models, which predict tokens autoregressively, and prefix language models, which attend bidirectionally to an input prefix but generate subsequent tokens causally. T5 also introduced architectural refinements, including pre-normalization and \emph{relative-position bias}, which adds a learned value to attention scores based on token distance by (\ref{eq:t5_relative}).
\begin{equation}
S_{ij}=\frac{Q_iK_j^\top}{\sqrt{d_k}}+b_{r(i,j)} \label{eq:t5_relative}
\end{equation}
where $b_{r(i,j)}$ is the learned bias for the relative-distance bucket between positions $i$ and $j$.

A major contribution of T5 is its unified \emph{text-to-text framework}, where all tasks are formulated as conditional text generation rather than using separate task-specific output heads. A task prefix identifies the desired operation, allowing the same architecture to perform forecasting, classification, summarization, or other tasks as illustrated in Fig.~\ref{fig:t5_variants}(b). T5 also introduced \emph{span-corruption pretraining}, where approximately $15\%$ of input tokens are removed in contiguous spans and replaced with special sentinel tokens. The decoder reconstructs only the missing spans, extending BERT's masked reconstruction principle to conditional sequence generation \cite{t5_paper}.

\subsection{PaLM: Scaling an Efficient Dense Decoder}

PaLM is a dense decoder-only Transformer that improves the efficiency and scalability of autoregressive language modeling through several architectural techniques \cite{palm_paper}. PaLM uses a 256k-token SentencePiece vocabulary, shared input--output embeddings, and RoPE for positional encoding. PaLM also adopts \emph{MQA}, where multiple query heads share a single set of keys and values, reducing memory requirements and improving autoregressive decoding efficiency.

Another improvement is \emph{SwiGLU}, a gated feed-forward activation that combines a Swish-transformed branch with a learned gate to control information flow. Unlike conventional sequential Transformer blocks, PaLM computes attention and feed-forward transformations in parallel from the same normalized input with (\ref{eq:PaLM_attention}); this \emph{parallel Transformer block} improves efficiency by evaluating both branches in parallel.
\begin{equation}
y=x+\mathrm{Attn}(\mathrm{LN}(x))
+\mathrm{MLP}(\mathrm{LN}(x))
\label{eq:PaLM_attention}
\end{equation}
$\mathrm{LN}$ is layer normalization and $\mathrm{MLP}$ is a multilayer perceptron.

\begin{figure}[!t]
\centering
\includegraphics[width=1\columnwidth]{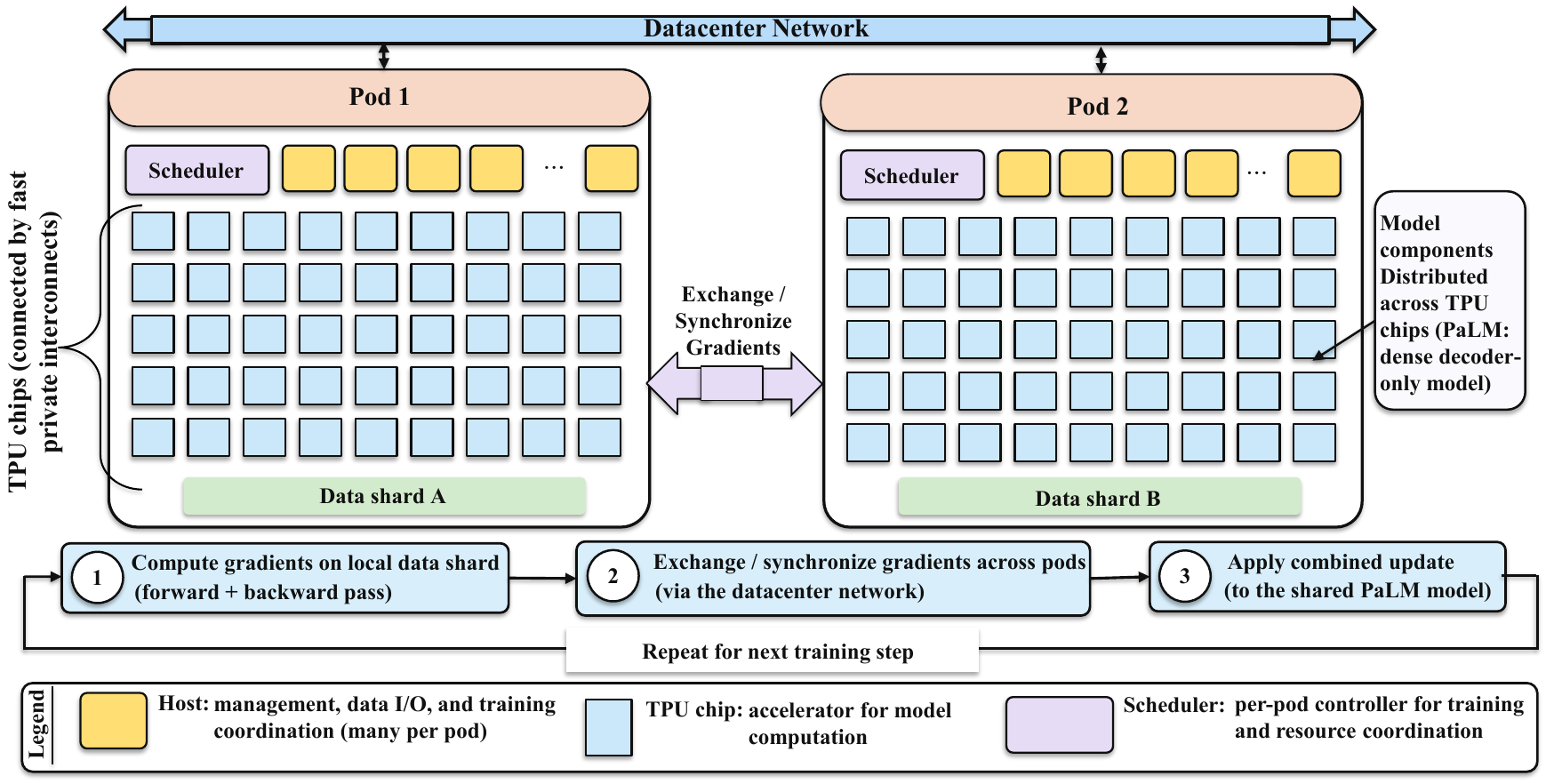}
\vspace{-6mm}
\caption{PaLM's distributed training with Pathways, illustrating gradient synchronization across two TPU Pods \cite{palm_paper}.}
\vspace{-2mm}
\label{fig:palm_pathways}
\end{figure}

PaLM was developed in 8B, 62B, and 540B parameter configurations and pretrained on 780B multilingual text and code tokens. Its largest model was trained using \emph{Pathways}, a distributed training system that coordinates computation across 6,144 tensor processing unit (TPU) v4 chips. As illustrated in Fig.~\ref{fig:palm_pathways}, two TPU Pods process separate data batches, exchange gradients, and synchronize model updates to enable large-scale training \cite{palm_paper}. In summary, PaLM demonstrates how RoPE, MQA, SwiGLU, parallel Transformer blocks, and distributed training can improve the efficiency and scalability of dense autoregressive FMs without changing their fundamental next-token prediction objective.

\subsection{LLaMA: From Efficient Dense Decoders to Multimodal MoE}

The LLaMA family uses causal decoder-only Transformers for autoregressive next-token prediction, emphasizing computational efficiency and scalable pretraining. The original LLaMA introduced RMSNorm for efficient normalization, SwiGLU for gated feature transformation, and RoPE for positional encoding \cite{llama_paper}. These architectural choices improve training stability, representation learning, and positional modeling.

Later generations adopted \emph{GQA}, where multiple query heads share a smaller number of key/value heads to reduce KV-cache memory and accelerate autoregressive decoding. They also introduced larger vocabularies, longer context windows, and improved post-training through SFT and \emph{Direct Preference Optimization (DPO)}, which uses preferred and rejected responses to align model behavior without training a separate reward model \cite{grattafiori2024llama3}. The latest Llama-branded generation, \emph{Llama~4}, introduces a major architectural shift toward \emph{MoE} and native multimodal learning \cite{llama4}. Llama 4 combines a shared expert with one routed expert per token:
\begin{equation}
y=E_{\mathrm{shared}}(x)+E_{r(x)}(x)
\end{equation}

\begin{figure}[!t]
\centering
\includegraphics[width=0.5\columnwidth]{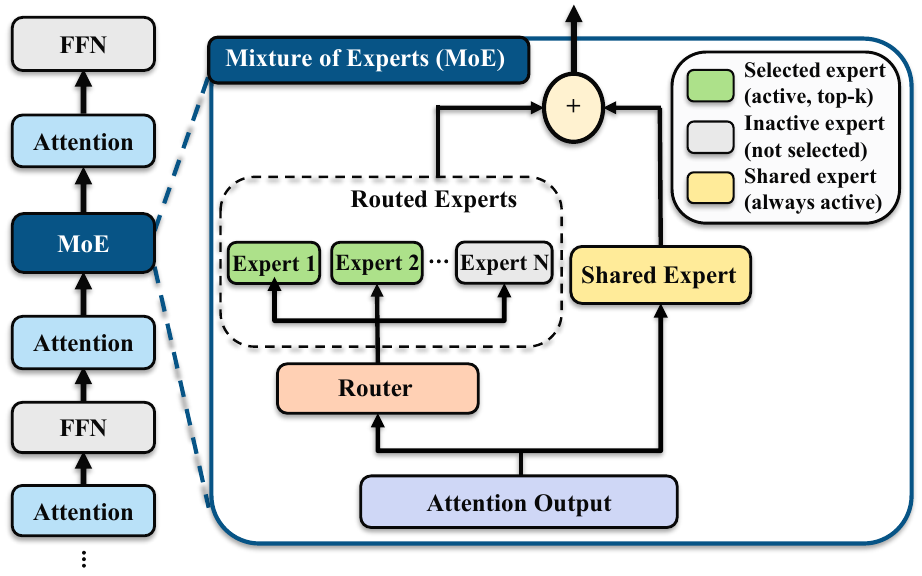}
\vspace{-3mm}
\caption{Llama~4 MoE architecture, where each token is processed by a shared expert and one selected routed expert \cite{llama4}.}
\vspace{-2mm}
\label{fig:llama4_moe}
\end{figure}

Fig.~\ref{fig:llama4_moe} illustrates this shared-expert routing mechanism. Llama~4 also introduces \emph{early fusion}, which integrates text and vision tokens within the same backbone, and \emph{iRoPE}, which interleaves attention layers using RoPE with layers without positional embeddings to improve long-context generalization. On the whole, the LLaMA family illustrates the evolution from efficient dense decoder architectures to sparse multimodal FMs, combining improved normalization, gated activations, memory-efficient attention, expert routing, and long-context modeling.

\vspace{-2mm}

\subsection{Mistral and Mixtral: Attention and Sparse-Expert Efficiency}

Mistral and Mixtral are causal decoder-only Transformer families designed for efficient inference. Mistral~7B uses \emph{GQA}, which shares key/value heads across query groups to reduce memory usage, \emph{sliding-window attention}, which limits attention to recent tokens, and a \emph{rolling KV cache} that stores only recent keys and values during generation \cite{mistral7b}. Mixtral replaces dense FFNs with MoE layers: Mixtral 8$\times$7B activates two of eight experts per token (47B total, 13B active parameters) \cite{mixtral_paper}. The latest Mistral Small~4 extends this approach to multimodal processing, reasoning, and tool use. It contains 119B parameters with approximately 6.5B active per token, selects four of 128 experts, supports a 256k-token context, and offers configurable reasoning effort to balance computational cost and task complexity. Efficient attention, bounded KV caching, and sparse expert routing allow these models to scale while reducing inference costs.

\vspace{-2mm}

\subsection{Vision and Multimodal FMs}
\label{sec:multimodal}

\paragraph{ViT and CLIP}
The ViT extends the Transformer encoder to images by dividing them into patches and projecting each patch into an embedding vector \cite{dosovitskiy2021vit}. CLIP introduces \emph{contrastive learning}, using separate image and text encoders to map both modalities into a shared embedding space. Trained on approximately 400 million image--text pairs, it learns to assign higher similarity to matching pairs, enabling zero-shot image classification and cross-modal retrieval \cite{radford2021learning}.

\begin{figure}[!t]
\centering
\includegraphics[width=0.8\columnwidth]{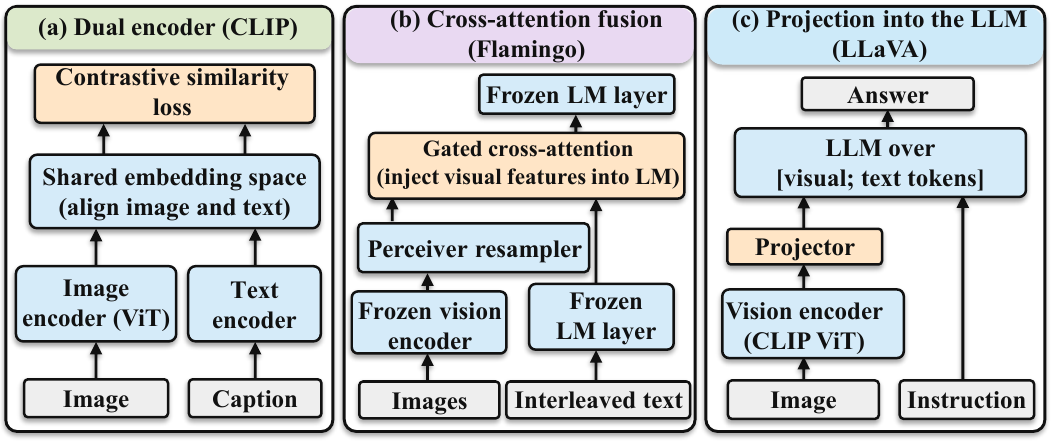}
\vspace{-3mm}
\caption{Multimodal integration strategies: (a) CLIP aligns image and text representations through contrastive learning \cite{radford2021learning}, (b) Flamingo incorporates visual features through gated cross-attention \cite{flamingo_paper}, and (c) LLaVA projects visual features into the LLM embedding space for visual instruction tuning \cite{liu2023visual}.}
\vspace{-2mm}
\label{fig:fusion}
\end{figure}

\paragraph{Flamingo and LLaVA}
Flamingo combines a frozen vision encoder, a \emph{Perceiver Resampler} that compresses visual features into 64 latent tokens, and \emph{gated cross-attention} layers that allow a pretrained language model to selectively use visual information \cite{flamingo_paper}. LLaVA adopts a simpler approach, using a learned \emph{visual projector} to map CLIP image features directly into the LLM embedding space. It first trains the projector to align visual and language representations, then applies \emph{visual instruction tuning} to improve image-based instruction following \cite{liu2023visual}. Fig.~\ref{fig:fusion} compares these three integration strategies, illustrating how visual information can be aligned with or incorporated into language models without training the entire backbone from scratch.

\paragraph{GPT and Gemini}
GPT-4V demonstrated multimodal understanding through image-based question answering and diagram interpretation, while later GPT generations expanded reasoning, tool use, and agentic capabilities. Gemini instead emphasizes \emph{native multimodality}, jointly training on text, images, audio, and video rather than attaching visual components only after language pretraining. Gemini~1.0 uses a decoder-only Transformer with MQA \cite{gemini_report}. 

The progression from visual representation learning to cross-modal alignment and multimodal reasoning provides architectural foundations for power-system FMs that combine measurements, network diagrams, equipment images, and operational text. Table~\ref{tab:sizes} summarizes the architectural configurations and key innovations of all representative general FMs discussed in this section, highlighting the techniques later adopted or extended by power-system FMs. Section~\ref{sec:techniques} examines how these models are trained
and adapted for downstream applications.

\begin{table*}[!tp]
\centering
\scriptsize
\setlength{\tabcolsep}{3pt}
\renewcommand{\arraystretch}{1.10}
\caption{Architectural Configurations and Main Innovations of Representative General FMs (n/d = not publicly disclosed).}
\vspace{-2mm}
\label{tab:sizes}
\begin{tabularx}{\textwidth}
{|P{3.2cm}|Y|P{0.9cm}|P{1.4cm}|P{1.2cm}|P{1.07cm}|P{7.2cm}|}
\hline
\textbf{Model} & \textbf{Parameters ($P$)} &
\textbf{Layers ($L$)} & \textbf{Width ($d$)} &
\textbf{Heads ($h$)} & \textbf{Context ($n_{\max}$)} &
\textbf{Main architectural and training innovations}\\
\hline

GPT-1 \cite{radford2018gpt1}
& 117M & 12 & 768 & 12 & 512
& Generative pretraining followed by SFT\\
\hline

GPT-2 \cite{radford2019gpt2}
& 1.5B & 48 & 1,600 & 25 & 1,024
& Byte-level BPE; pre-normalization; zero-shot task transfer\\
\hline

GPT-3 \cite{brown2020language}
& 175B & 96 & 12,288 & 96 & 2,048
& ICL; zero-, one-, and few-shot prompting\\
\hline

GPT-4 and later \cite{openai_gpt63}
& n/d & n/d & n/d & n/d & n/d
& Multimodal reasoning, longer contexts, tool use, and agentic workflows\\
\hline

Claude 3--5 \cite{anthropic_claude}
& n/d & n/d & n/d & n/d & up to 1M
& CAI, RLAIF, hybrid reasoning, and tool use\\
\hline

BERT$_{\rm BASE}$ \cite{devlin2019bert}
& 110M & 12 & 768 & 12 & 512
& Bidirectional encoder; MLM and NSP\\
\hline

BERT$_{\rm LARGE}$ \cite{devlin2019bert}
& 340M & 24 & 1,024 & 16 & 512
& Deeper and wider bidirectional encoder\\
\hline

RoBERTa$_{\rm BASE/LARGE}$ \cite{liu2019roberta}
& 125M / 355M & 12 / 24 & 768 / 1,024 & 12 / 16 & 512
& Dynamic masking; optimized pretraining; removal of NSP\\
\hline

ALBERT$_{\rm BASE}$ \cite{lan2020albert}
& 12M & 12 & 768 & 12 & 512
& Factorized embeddings; cross-layer sharing; SOP\\
\hline

DistilBERT \cite{sanh2019distilbert}
& 66M & 6 & 768 & 12 & 512
& Knowledge distillation for model compression\\
\hline

ELECTRA$_{\rm BASE}$ \cite{clark2020electra}
& $\sim$110M & 12 & 768 & 12 & 512
& Replaced Token Detection using generator and discriminator\\
\hline

DeBERTa$_{\rm BASE}$ \cite{he2021deberta}
& $\sim$140M & 12 & 768 & 12 & 512
& Disentangled attention; enhanced mask decoding\\
\hline

T5-11B \cite{t5_paper}
& 11B & 24+24 & 1,024 & 128 & 512
& Text-to-text learning; relative-position bias; span corruption\\
\hline

T5Gemma \cite{t5gemma2025}
& 2B--9B components & n/d & n/d & n/d & n/d
& Conversion of pretrained Gemma models into encoder--decoder architectures\\
\hline

PaLM \cite{palm_paper}
& 8.6B / 62.5B / 540B & 32 / 64 / 118
& 4,096 / 8,192 / 18,432 & 16 / 32 / 48 & 2,048
& RoPE, MQA, SwiGLU, parallel blocks, Pathways training\\
\hline

LLaMA 7B / 13B \cite{llama_paper}
& 6.7B / 13B & 32 / 40 & 4,096 / 5,120
& 32 / 40 & 2,048
& RMSNorm, SwiGLU, RoPE; compute-efficient pretraining\\
\hline

LLaMA 33B / 65B \cite{llama_paper}
& 32.5B / 65.2B & 60 / 80 & 6,656 / 8,192
& 52 / 64 & 2,048
& Scaled dense decoder; extensive token pretraining\\
\hline

Llama 3.1 405B \cite{grattafiori2024llama3}
& 405B & 126 & 16,384 & 128 & 128k
& GQA; extended RoPE; SFT and DPO\\
\hline

Llama 4 Scout / Maverick \cite{llama4}
& 109B / 400B (17B active each) & n/d & n/d & n/d & 10M / 1M
& Sparse MoE, shared/routed experts, early multimodal fusion, iRoPE\\
\hline

Mistral 7B \cite{mistral7b}
& $\sim$7B & 32 & 4,096 & 32 (8 KV) & 8,192
& GQA, sliding-window attention, rolling KV cache\\
\hline

Mixtral 8$\times$7B \cite{mixtral_paper}
& 47B (13B active) & 32 & 4,096 & 32 (8 KV) & 32,768
& Sparse MoE; eight experts with top-2 routing\\
\hline

Mistral Small 4 \cite{mixtral_paper}
& 119B (6.5B active) & n/d & n/d & n/d & 256k
& Multimodal MoE; 128 experts, four active; configurable reasoning\\
\hline

Gemini 1.0 \cite{gemini_report}
& n/d & n/d & n/d & n/d & 32k
& Native multimodal pretraining; decoder-only Transformer; MQA\\
\hline

\end{tabularx}
\end{table*}

\section{FM Training, Adaptation, and Inference Strategies}
\label{sec:techniques}

Beyond their architectures, the capabilities of FMs depend on how they are trained, adapted, and used. This section reviews the main pretraining objectives and optimization techniques, fine-tuning and parameter-efficient adaptation methods, and inference-time strategies. These techniques are relevant to power-system FMs, where specialized data, limited computational resources, and reliable task execution impose requirements.

\subsection{Pretraining and Training Strategies}
\label{sec:training}

Pretraining enables FMs to learn generalizable representations from large datasets, while subsequent training improves their performance and behavior. These processes optimize model parameters by minimizing a loss function through iterative updates:
\begin{equation}
\begin{aligned}
\mathcal L(\theta) &= \frac{1}{N}\sum_{j=1}^{N}
\ell\!\left(f_\theta(x_j),y_j\right),\\
\theta^\star &= \arg\min_\theta \mathcal L(\theta), \qquad
\theta \leftarrow \theta-\eta\nabla_\theta\mathcal L(\theta)
\end{aligned}
\label{eq:optimization}
\end{equation}
where $\theta$ denotes the model parameters, $N$ is the number of training samples, $\ell$ is the loss function, and $\eta$ is the learning rate. Different training strategies differ in how learning targets are obtained; understanding these strategies is essential for power-system FMs, where labeled data are limited, operating conditions change, and training must account for varied measurements and physical relationships.

\subsubsection{Self-Supervised Pretraining}
\label{sec:objectives}

\begin{figure}[!t]
\centering
\includegraphics[width=\columnwidth]{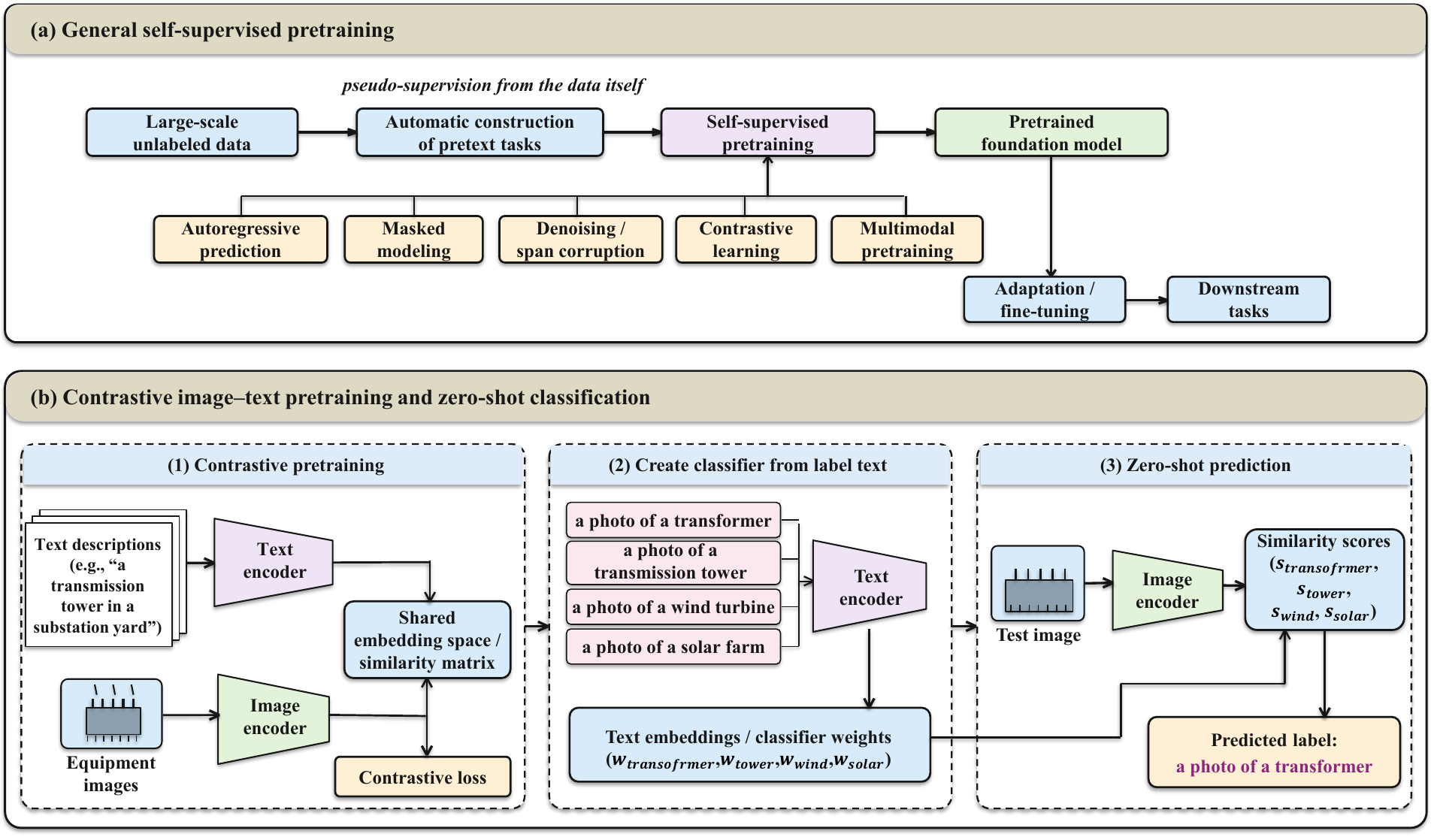}
\caption{Self-supervised learning: (a) pretraining objectives and
adaptation and (b) contrastive learning.}
\vspace{-2mm}
\label{fig:ssl}
\end{figure}

Self-supervised pretraining constructs learning targets from unlabeled
data. As illustrated in Fig.~\ref{fig:ssl}(a), the main objectives
include autoregressive prediction, masked modeling, denoising,
contrastive learning, and multimodal generation.

\textbf{Autoregressive modeling.}
Autoregressive models predict each token from preceding tokens by
minimizing
\begin{equation}
\mathcal L_{\rm AR}
=
-\sum_{t=1}^{n}\log p_\theta(z_t|z_{<t})
\label{eq:ar}
\end{equation}
Training uses teacher forcing, while inference generates outputs
sequentially. GPT predicts text tokens, whereas TimesFM and
Lag-Llama forecast temporal patches or distribution parameters
\cite{das2024timesfm,rasul2024lagllama}. However, accurate
prediction does not guarantee physical feasibility.

\textbf{Masked modeling.}
Masked modeling reconstructs selected input units using surrounding
context,
\begin{equation}
\mathcal L_{\rm mask}
=
-\sum_{i\in\mathcal M}
\log p_\theta(z_i|z_{\setminus\mathcal M})
\label{eq:mask}
\end{equation}
where $\mathcal M$ denotes masked positions. For continuous inputs,
reconstruction losses such as
$\sum_{i\in\mathcal M}\|\hat{x}_i-x_i\|^2$ are used.
BERT reconstructs masked tokens, while MOMENT reconstructs temporal
patches \cite{devlin2019bert,goswami2024moment}. Masking values,
windows, or channels captures different dependencies.

\textbf{Denoising and span corruption.}
T5 uses sentinel tokens to reconstruct only missing spans and learn long dependencies
\cite{t5_paper}.

\textbf{Contrastive learning.}
Contrastive learning aligns related representations while separating
unmatched pairs. For normalized embeddings $u_i$ and $v_i$,
\begin{equation}
\mathcal L_{\rm con}
=
-\frac{1}{B}\sum_{i=1}^{B}
\log
\frac{\exp(u_i^\top v_i/\tau)}
{\sum_{j=1}^{B}\exp(u_i^\top v_j/\tau)}
\label{eq:contrastive}
\end{equation}
where $B$ is the batch size and $\tau$ is the temperature.
CLIP applies this loss symmetrically to image--text pairs (Fig.~\ref{fig:ssl}(b)) \cite{radford2021learning}.

\textbf{Multimodal and generative objectives.}
Multimodal pretraining learns across heterogeneous inputs, as in
Flamingo's visual-conditioned language generation
\cite{flamingo_paper}. Diffusion and flow-matching objectives
instead model distributions over complete samples or trajectories,
supporting multiple plausible outcomes.

For power-system FMs, these objectives support forecasting,
missing-data reconstruction, multimodal alignment, and
probabilistic scenarios.

\subsubsection{Supervised Post-Training and Preference Alignment}

Self-supervised pretraining learns general representations but does not necessarily enable instruction following. \emph{SFT} updates model weights using labeled examples, while \emph{instruction tuning} extends SFT to diverse instruction--input--output triplets $\{(I_i,X_i,Y_i)\}$. FLAN showed that multitask training improves zero-shot generalization to unseen instructions \cite{wei2022finetuned}.

\begin{figure}[!t]
\centering
\includegraphics[width=1\columnwidth]{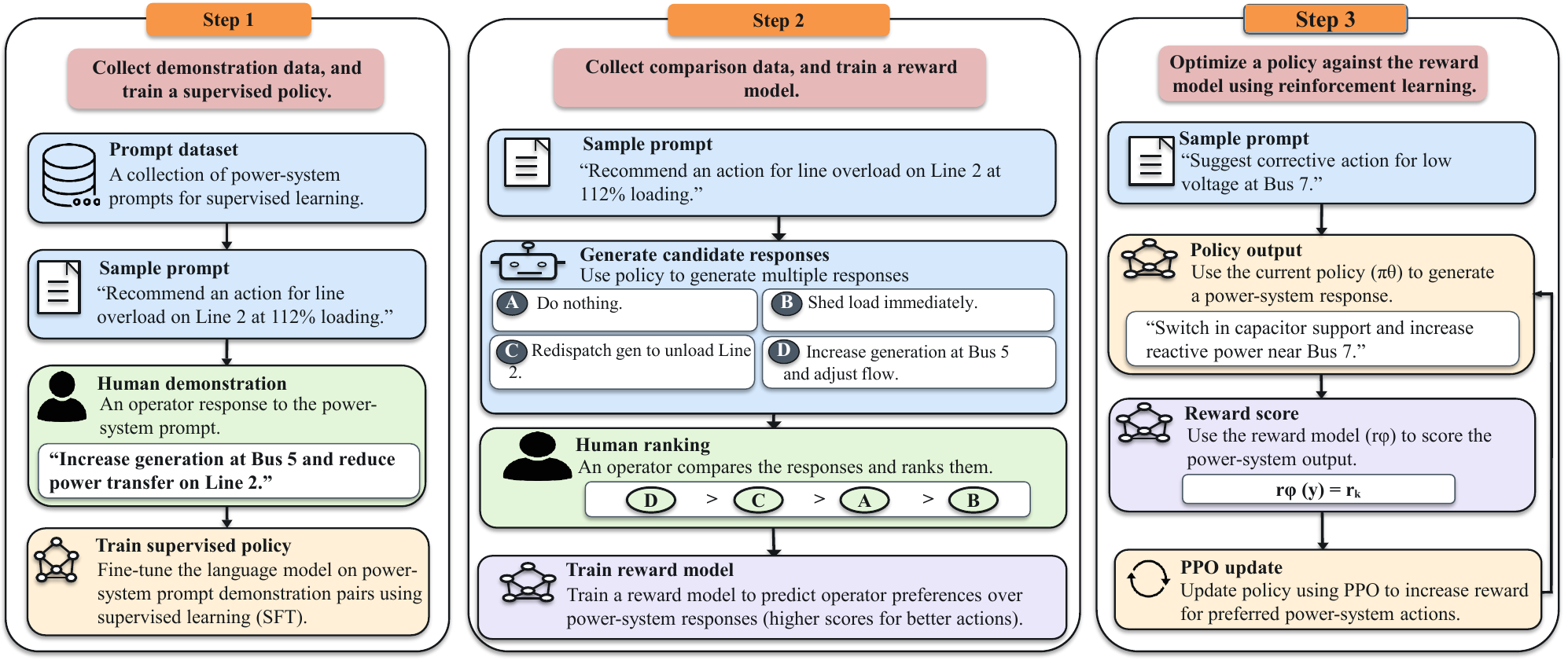}
\caption{RLHF pipeline: Step 1: SFT, Step 2: reward-model training, and Step 3: PPO-based policy optimization \cite{ouyang2022training}.}
\vspace{-2mm}
\label{fig:rlhf}
\end{figure}

\textbf{RLHF.}
Beyond supervised training, RLHF aligns model responses with human preferences. In InstructGPT, a reward model $r_\psi$ first learns from preferred ($y^+$) and rejected ($y^-$) responses by minimizing \cite{ouyang2022training}
\begin{equation}
\mathcal L_{\rm RM}
=
-\log\sigma\left[
r_\psi(x,y^+)-r_\psi(x,y^-)
\right]
\label{eq:rm}
\end{equation}
The model is then optimized using Proximal Policy Optimization (PPO) to maximize reward while limiting deviation from a reference policy:
\begin{equation}
\max_\theta\;
\mathbb E_{x,y\sim\pi_\theta}
[r_\psi(x,y)]
-
\beta\,\mathrm{KL}
\left(
\pi_\theta(\cdot|x)
\|
\pi_{\rm ref}(\cdot|x)
\right)
\label{eq:rlhf}
\end{equation}
where $\beta$ controls the regularization strength and $\mathrm{KL}$ denotes Kullback--Leibler divergence. Fig.~\ref{fig:rlhf} illustrates this pipeline. Although RLHF improves preference alignment, it requires human annotations and depends on reward-model accuracy.

\textbf{RLAIF and CAI.}
Unlike RLHF, RLAIF uses AI-generated preferences for policy alignment, as illustrated by CAI in Fig.~\ref{fig:constitutional_ai} \cite{bai2022constitutional}. This reduces annotation costs but inherits evaluator biases.

\textbf{DPO.}
DPO removes the explicit reward model and reinforcement learning loop by optimizing preference
pairs \cite{rafailov2023direct},
\begin{equation}
\mathcal L_{\rm DPO}
=
-\log\sigma
\left(
\beta
\left[
\log\frac{\pi_\theta(y^+|x)}{\pi_{\rm ref}(y^+|x)}
-
\log\frac{\pi_\theta(y^-|x)}{\pi_{\rm ref}(y^-|x)}
\right]
\right)
\label{eq:dpo}
\end{equation}
DPO is simpler than PPO-based RLHF but still depends on reliable preference
data. Importantly, preference alignment does not guarantee physical or
operational feasibility; engineering FMs still require independent validation
of constraints, units, calculations, and tool outputs.

\subsubsection{Domain-Adaptive and Continual Pretraining}

\begin{figure}[!t]
\centering
\includegraphics[width=0.9\columnwidth]{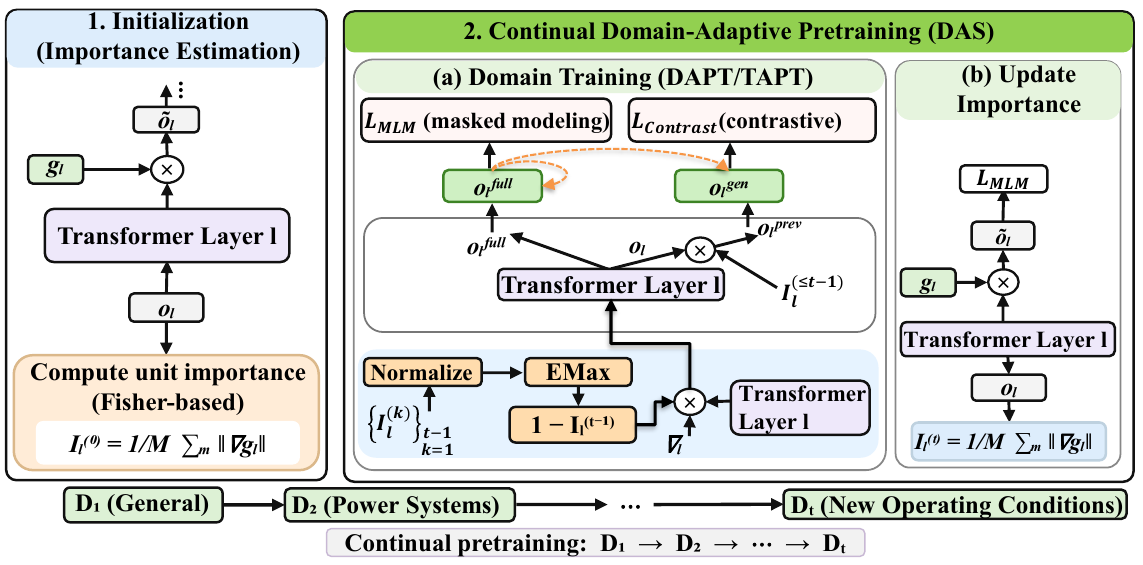}
\caption{DAS for continual pretraining, preserving previously learned knowledge while adapting to new data \cite{ke2023continual}.}
\vspace{-2mm}
\label{fig:das}
\end{figure}

General FMs may not adequately capture specialized knowledge or data distributions. \emph{Domain-Adaptive Pretraining (DAPT)} continues self-supervised learning on domain-specific data, while \emph{Task-Adaptive Pretraining (TAPT)} uses unlabeled data related to a target task \cite{gururangan2020dont}. Continual pretraining extends learning across successive datasets while addressing catastrophic forgetting, where newly learned knowledge degrades earlier capabilities. Dynamic Architecture Search (DAS) mitigates this by identifying important previously learned units and limiting updates that could overwrite them, as illustrated in Fig.~\ref{fig:das} \cite{ke2023continual}. For power-system FMs, effective adaptation also requires representative operating conditions, consistent units and sampling rates, topology information, and careful prevention of data leakage.

\subsubsection{Large-Scale and Memory-Efficient Training}

Training large FMs often exceeds the memory and computational capacity of individual accelerators. To address this, several complementary parallelization and memory-optimization techniques are used.

\begin{figure}[!t]
\centering
\includegraphics[width=1\columnwidth]{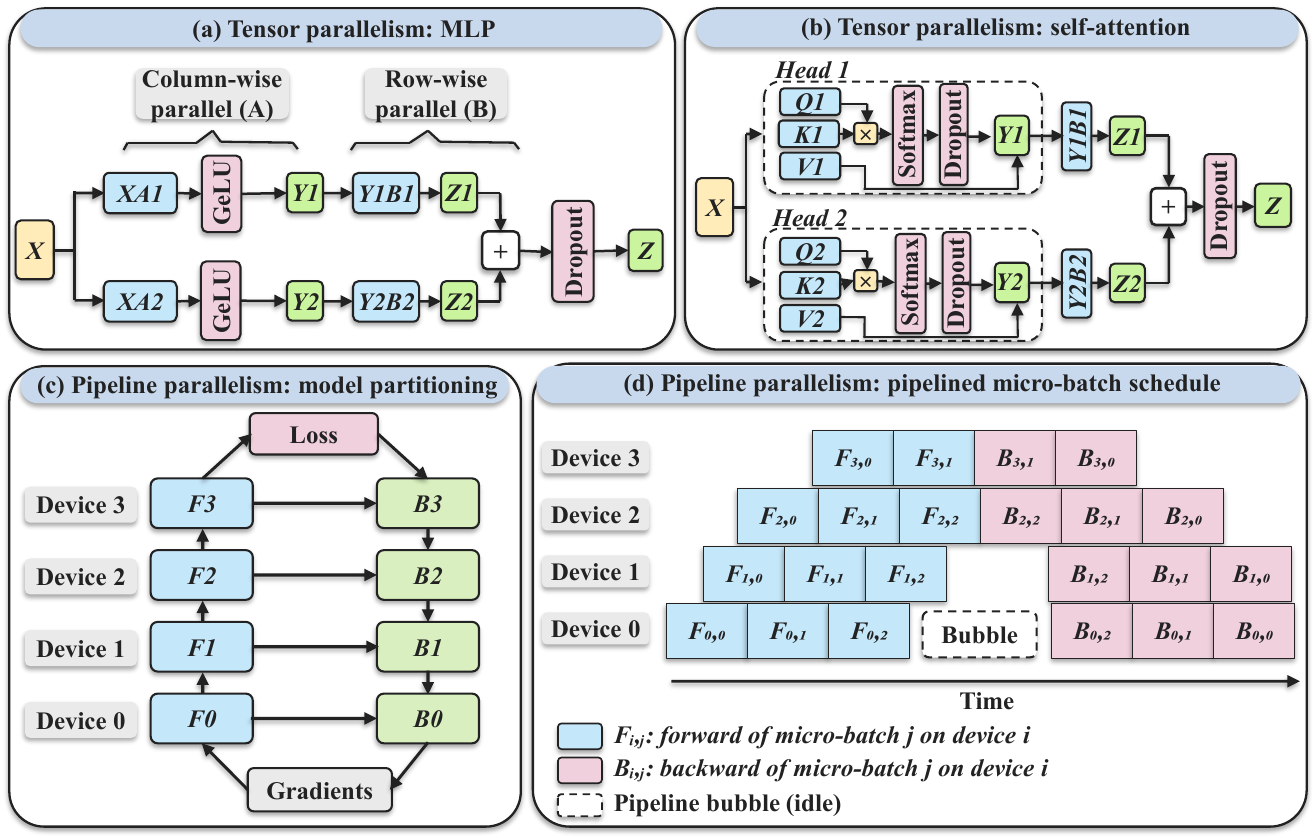}
\vspace{-7mm}
\caption{Tensor parallelism for MLP and self-attention, and pipeline parallelism with micro-batch scheduling across devices; adapted from \cite{shoeybi2019megatron}.}
\vspace{-2mm}
\label{fig:Parallelism}
\end{figure}

\textbf{Data, tensor, and pipeline parallelism.}
\emph{Data parallelism} distributes training batches across workers, each holding a model replica, and synchronizes gradients through all-reduce. \emph{Tensor parallelism} instead splits computations within layers across graphics processing units (GPUs), as in Megatron-LM \cite{shoeybi2019megatron}, which partitions attention heads and feed-forward matrices. \emph{Pipeline parallelism} divides model layers across accelerators and processes micro-batches through stages, as demonstrated by GPipe \cite{huang2019gpipe}, improving utilization while introducing communication and pipeline overhead. Fig.~\ref{fig:Parallelism} shows these methods.

\begin{figure}[!t]
\centering
\includegraphics[width=0.9\columnwidth]{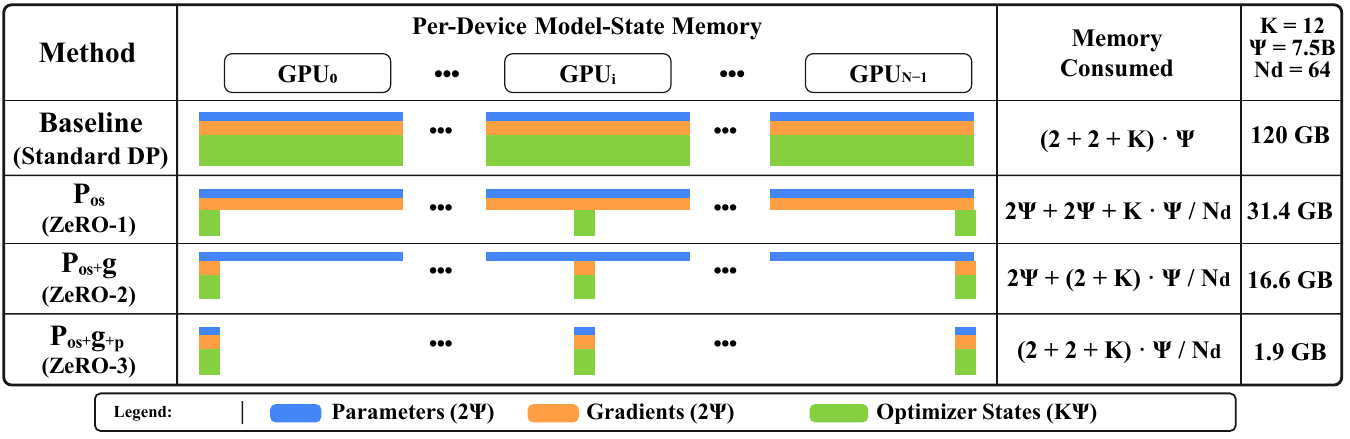}
\vspace{-3mm}
\caption{Model-state memory reduction through the three ZeRO stages \cite{rajbhandari2020zero}.}
\vspace{-2mm}
\label{fig:zero}
\end{figure}

\textbf{Zero Redundancy Optimizer (ZeRO).}
Mixed-precision Adam or AdamW training stores parameters, gradients, and
optimizer states on each data-parallel worker, using about $16\Psi$ bytes for
$\Psi$ parameters \cite{rajbhandari2020zero}. Because every worker holds an
identical copy of this state, adding workers increases throughput but does not
reduce the memory required per device, which limits the model size that can be
trained. ZeRO removes this redundancy by progressively partitioning optimizer
states (ZeRO-1), gradients (ZeRO-2), and parameters (ZeRO-3) across $N_d$
workers, with each worker storing only its share and retrieving the rest through
communication when needed (Fig.~\ref{fig:zero}) \cite{rajbhandari2020zero}.

\textbf{Mixed precision and memory optimization.}
\emph{Mixed-precision training} uses 16-bit floating point (FP16) or 16-bit brain floating point (BF16) to reduce memory usage and accelerate computation. FP16 typically requires loss scaling and 32-bit floating-point (FP32) master weights, whereas BF16 has a wider exponent range and generally avoids explicit loss scaling \cite{micikevicius2018mixed}. \emph{Gradient accumulation} combines gradients from multiple micro-batches before updating parameters, increasing the effective batch size without increasing per-step activation memory. \emph{Activation checkpointing} stores selected intermediate activations and recomputes others during backpropagation, reducing memory from $O(n)$ to about $O(\sqrt{n})$ with suitable segmentation, at extra compute cost \cite{chen2016training}.

These methods enable large-scale FM training through distributed computation, less state redundancy, and memory-efficient optimization.

\subsubsection{Scaling Laws and Compute-Optimal Training}
\label{sec:scaling}

\emph{Scaling laws} describe how FM performance depends on model size, training data, and computational resources. Kaplan et al.\ \cite{kaplan2020scaling} found approximate power laws linking language-model loss and parameter count $N$, including
\begin{equation}
L(N)=\left(\frac{N_c}{N}\right)^{\alpha_N},
\qquad \alpha_N\approx0.076
\label{eq:kaplan}
\end{equation}
where $N_c$ is a fitted scaling constant, assuming sufficient data and computation. Hoffmann et al.\ \cite{hoffmann2022training} showed that optimal performance under a fixed compute budget requires balancing model size and training tokens. Their \emph{Chinchilla scaling law} estimates loss as
\begin{equation}
\hat L(N,D)=E+\frac{A}{N^\alpha}+\frac{B}{D^\beta}
\label{eq:chinchilla_loss}
\end{equation}
where $D$ is the number of training tokens and the remaining terms are fitted constants. The results suggest scaling model parameters and training tokens approximately together, with roughly 20 tokens per parameter for compute-optimal training. For dense Transformers, the training compute can be estimated as
\begin{equation}
C\approx6PD
\label{eq:training_compute}
\end{equation}
where $P$ denotes model parameters and $C$ is measured in floating-point operations (FLOPs). For example, training LLaMA-7B ($P=6.7\times10^9$) on $10^{12}$ tokens requires approximately $4.0\times10^{22}$ FLOPs.

Although useful for resource planning, these empirical relationships were developed for language models and may not directly generalize to power-system FMs, where highly correlated measurements, operating diversity, and physical constraints influence the effective value of training data. FM training involves several complementary mechanisms: pretraining objectives determine what is learned, post-training shapes model behavior, domain adaptation provides specialization, and scaling and distributed optimization govern computational feasibility.

\subsection{Fine-Tuning and Parameter-Efficient Adaptation}
\label{sec:adapt}

Pretrained FMs can be adapted to tasks or domains by updating all or selected parameters, or by training lightweight modules while keeping the backbone frozen. These approaches differ in flexibility, computational cost, and preservation of pretrained knowledge. Unlike prompting and retrieval (Section~\ref{sec:prompting}), fine-tuning updates weights.

\subsubsection{Full, Partial, and Linear-Probe Fine-Tuning}

Full fine-tuning updates all model parameters, offering maximum flexibility but requiring substantial memory and risking overfitting or catastrophic forgetting. \emph{Linear probing} trains only a task-specific output head on a frozen backbone, while \emph{partial fine-tuning} updates selected layers. The latter offers a compromise between adaptation cost and flexibility and has been investigated for transferring pretrained graph-based OPF models to the IEEE 118-bus system in \cite{lupopasini2026hydragnn}.

\subsubsection{PEFT}

\emph{PEFT} reduces adaptation cost by training only a small fraction of model parameters. The principal approaches include:

\textbf{Adapters.}
Adapters insert trainable bottleneck modules into frozen layers, typically using
$u+W_{\rm up}\sigma(W_{\rm down}u)$, where the bottleneck dimension $r\ll d$. Compact task-specific modules add inference overhead \cite{houlsby2019parameter}.

\begin{figure}[!t]
\centering
\includegraphics[width=0.8\columnwidth]{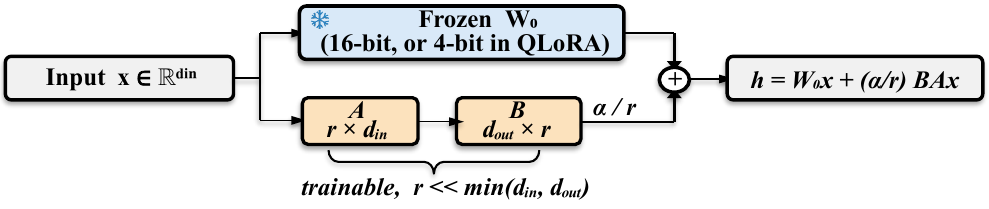}
\vspace{-3mm}
\caption{LoRA with a frozen pretrained matrix and trainable low-rank updates.}
\vspace{-2mm}
\label{fig:lora}
\end{figure}

\textbf{Low-Rank Adaptation (LoRA).}
LoRA freezes a pretrained weight matrix $W_0$ and learns a low-rank update through matrices $A$ and $B$ \cite{hu2022lora}.
\begin{equation}
W'=W_0+\frac{\alpha}{r}BA,
\qquad
A\in\mathbb{R}^{r\times d_{\rm in}},
\quad
B\in\mathbb{R}^{d_{\rm out}\times r}
\label{eq:lora}
\end{equation}
where $r$ is the adaptation rank and $\alpha$ controls the update magnitude. Zero-initialized $B$ preserves the original model at initialization. Only $r(d_{\rm in}+d_{\rm out})$ parameters change per matrix; for a $4{,}096\times4{,}096$ matrix with $r=8$, this is 65,536 parameters instead of 16.8 million (0.39\%). As illustrated in Fig.~\ref{fig:lora}, the update can merge into the backbone after training without additional inference latency. Gated LoRA uses market data for price-forecast transfer \cite{fan2026gatedlora}.

\textbf{Quantized LoRA (QLoRA).}
QLoRA further reduces memory by storing the frozen backbone in 4-bit NormalFloat (NF4), applying double quantization to scaling constants, and using paged optimizers while training higher-precision LoRA adapters. This enabled fine-tuning a 65B-parameter model on a single 48\,GB GPU \cite{dettmers2023qlora}.

\textbf{Prefix and prompt tuning.}
Prefix tuning learns continuous key/value vectors at attention layers \cite{li2021prefix}, whereas prompt tuning learns soft embeddings prepended to the input \cite{lester2021power}. Both preserve the backbone, but prefix tuning provides layer-wise conditioning while prompt tuning uses fewer parameters. Unlike textual prompting, both optimize parameters.

\subsubsection{Multimodal and Domain-Specific Fine-Tuning}

Multimodal fine-tuning aligns representations across data types. LLaVA illustrates projector-based multimodal adaptation (Fig.~\ref{fig:fusion}(c)) \cite{liu2023visual}. Domain-specific fine-tuning instead specializes pretrained representations using domain data, although performance depends on data diversity and distributional relevance \cite{gururangan2020dont}. For power-system FMs, adaptation should preserve numerical precision, operating-condition diversity, and physical relationships while avoiding overfitting to particular networks or utilities. Table~\ref{tab:finetuning} compares the main approaches.

\begin{table*}[!tp]
\centering
\scriptsize
\setlength{\tabcolsep}{3pt}
\renewcommand{\arraystretch}{1.10}
\caption{Comparison of Fine-Tuning and Parameter-Efficient Adaptation Methods}
\vspace{-2mm}
\label{tab:finetuning}
\begin{tabularx}{\textwidth}
{|P{1.8cm}|P{1.6cm}|P{2.6cm}|P{4.4cm}|P{3.5 cm}|Y|}
\hline
\textbf{Method} & \textbf{Backbone} &
\textbf{Trainable components} &
\textbf{Memory / inference cost} &
\textbf{Main advantages} &
\textbf{Main limitations}\\
\hline

Full fine-tuning
& Updated & All parameters
& High training memory / no additional architectural inference overhead
& Maximum flexibility
& Full checkpoint per task; forgetting\\
\hline

Linear probing
& Frozen & Output head only
& Very low training memory / minimal overhead
& Fast, low-cost baseline
& Limited adaptation capacity\\
\hline

Partial fine-tuning \cite{lupopasini2026hydragnn}
& Partly frozen & Selected layers
& Moderate / no added inference cost
& Balances flexibility and cost
& Layer selection matters\\
\hline

Adapters \cite{houlsby2019parameter}
& Frozen & Bottleneck modules
& Moderate / additional layers
& Modular, compact checkpoints
& Additional latency\\
\hline

LoRA \cite{hu2022lora}
& Frozen & Low-rank matrices $A,B$
& Low / none after merging
& Efficient, mergeable updates
& Rank and placement sensitivity\\
\hline

QLoRA \cite{dettmers2023qlora}
& Frozen, 4-bit & LoRA adapters
& Reduced backbone memory / quantized inference and dequantization overhead
& Large-model tuning on limited hardware
& Quantization and kernel overhead\\
\hline

Prefix tuning \cite{li2021prefix}
& Frozen & Attention prefix vectors
& Low / longer effective context
& Layer-wise task conditioning
& Increased attention context\\
\hline

Prompt tuning \cite{lester2021power}
& Frozen & Soft input embeddings
& Very low / longer input
& Simple and parameter-efficient
& Limited capacity in smaller models\\
\hline

Multimodal fine-tuning \cite{liu2023visual}
& Partly frozen or updated & Projector, encoder, or LLM
& Variable, potentially high
& Cross-modal alignment
& Data and computational demands\\
\hline

Domain-specific fine-tuning \cite{gururangan2020dont}
& Partly frozen or updated & Task-dependent parameters
& Variable
& Domain specialization
& Distribution dependence; forgetting\\
\hline

\end{tabularx}
\end{table*}

\subsubsection{Hardware, Memory, and Cost}
\label{sec:cost}

FM adaptation and deployment depend on model size, precision, training states, and available hardware. For $P$ parameters stored at $b$ bits, weight memory is approximately $Pb/8$ bytes. Full fine-tuning with mixed-precision Adam typically requires about 16 bytes per parameter for model and optimizer states, whereas PEFT and quantization substantially reduce memory requirements. Table~\ref{tab:memory} compares these methods, excluding activations and KV cache, which also depend on batch size, sequence length, and implementation.

\begin{table}[!t]
\centering
\scriptsize
\setlength{\tabcolsep}{3pt}
\caption{Approximate Model Memory (Excluding Activations and KV Cache)}
\vspace{-2mm}
\label{tab:memory}
\begin{tabularx}{\columnwidth}
{|P{1.0cm}|Y|Y|Y|Y|}
\hline
\textbf{Model} &
\textbf{16-bit weights} &
\textbf{4-bit weights} &
\textbf{Full fine-tuning (Adam)} &
\textbf{QLoRA fine-tuning}\\
\hline
1B & 2\,GB & 0.5\,GB & $\sim$16\,GB & $<$2\,GB\\
\hline
7B & 14\,GB & 3.5\,GB & $\sim$112\,GB & $\sim$5--6\,GB\\
\hline
13B & 26\,GB & 6.5\,GB & $\sim$208\,GB & $\sim$9--10\,GB\\
\hline
70B & 140\,GB & 35\,GB & $\sim$1.1\,TB & $\sim$40--48\,GB\\
\hline
\end{tabularx}
\end{table}

The actual training memory also depends on sequence length, batch size, optimizer, and implementation. For utility applications, PEFT and quantization therefore provide practical alternatives to full fine-tuning when computational resources or data access are limited.

\subsection{Prompt Engineering, ICL, and Tools}
\label{sec:prompting}

Unlike fine-tuning, inference-time strategies guide FMs without
updating their parameters. These include prompting, in-context
learning, retrieval, and tool-assisted workflows, whose reliability
depends on the input context and external systems.

\subsubsection{Zero-Shot, Few-Shot, and ICL}

Zero-shot prompting uses instructions alone, while one-shot and few-shot prompting provide solved examples. \emph{ICL} enables the model to infer the task from these examples without updating its weights \cite{brown2020language}. Its effectiveness depends on demonstration quality, relevance, and ordering. Unlike few-shot fine-tuning, which updates model parameters, ICL operates through the input context.

\subsubsection{Reasoning-Oriented Prompting}

Chain-of-Thought (CoT) prompting elicits intermediate reasoning to improve multistep tasks \cite{wei2022chain}. Self-consistency generates multiple reasoning paths and aggregates their answers, improving reliability at additional inference cost \cite{wang2023selfconsistency}. Beyond prompting, reasoning-oriented models such as DeepSeek-R1 use reinforcement learning with verifiable rewards and Group Relative Policy Optimization (GRPO), which compares groups of sampled responses without a separate value network \cite{deepseekr1}. Increasing inference-time computation can improve reasoning performance. However, engineering outputs require independent numerical and physical validation.

\subsubsection{Retrieval-Augmented Generation (RAG)}

RAG conditions generation on retrieved external knowledge without updating model parameters \cite{lewis2020rag}. It generates via
\begin{equation}
p(y\mid x)
\approx
\sum_{z\in\mathrm{top}\text{-}k}
p(z\mid x)\,p(y\mid x,z)
\label{eq:rag}
\end{equation}
where $x$ is the query, $z$ denotes retrieved information, and $y$ is the generated response. 
For power systems, RAG can access manuals, procedures, and
standards, provided retrieval preserves document provenance,
version, equipment applicability, and access permissions. Retrieved evidence and generated answers must be validated separately.

\subsubsection{Tool Use and Agentic Workflows}

Tool use connects FMs to external tools such as databases, simulators, and optimization solvers. ReAct combines reasoning, tool actions, and observations \cite{yao2023react}, while Toolformer learns when and how to invoke tools \cite{schick2023toolformer}. Standardized interfaces such as the Model Context Protocol (MCP) facilitate tool integration. \emph{Agentic workflows} extend these capabilities into iterative decision loops that select actions, observe results, and update the execution state until they reach a goal or stop condition \cite{zhang2025poweragent}. For grid applications, tool permissions, state management, solver verification, and human authorization are essential before operational actions.

\subsubsection{Multimodal and Engineering Prompting}

Multimodal prompting combines text with images, audio, video, or structured data. Flamingo, for example, supports multimodal ICL using interleaved image--text demonstrations \cite{flamingo_paper}. For power-system tasks, prompts should define input measurements, units, time conventions, operating constraints, permitted tools, and output formats. 
Structured prompts improve consistency but cannot guarantee
numerical accuracy or physical feasibility.

\section{FMs for Power Systems}
\label{sec:PowerFM}
Building on the general FM architectures and learning strategies
reviewed in Sections~\ref{sec:arch}--\ref{sec:techniques}, this section examines their evolution
toward power-system applications and grid-native intelligence.
It establishes the domain-specific motivations, proposes a
taxonomy of existing approaches, and traces how general FM
techniques are adapted to represent electrical
measurements, network topology, and physical constraints.

\subsection{Motivations and Technical Requirements for Power-System FMs}
\label{sec:why}

The growing diversity of power-system operating conditions,
including high renewable penetration, DERs, dynamic electricity markets, extreme weather,
and gigawatt-scale AI data centers, increases the need for
models that capture coupled temporal, spatial, and physical
relationships \cite{hamann2024foundation,chen2025datacenter}.
Although conventional ML performs well on individual grid
tasks, its task-specific formulation presents five limitations:

\begin{enumerate}
\item Models trained for individual utilities, networks, wind farms,
or markets often generalize poorly across topologies, equipment
configurations, and operating regimes
\cite{hamann2024foundation,zhao2026review}.

\item Rare faults, instabilities, cascading outages, and
cyberattacks provide limited labeled data, motivating
self-supervised pretraining on operational and simulated
measurements.

\item Maintaining separate models for each task,
site, and prediction horizon increases training, validation,
and deployment costs.

\item Measurements, network models, images, documents, and
event logs are often analyzed independently despite describing
interconnected physical and operational processes.

\item Technical standards, operating procedures, and regulatory
knowledge require retrieval and integration with trusted
engineering tools beyond the capabilities of general-purpose
language models alone
\cite{majumder2024llmenergy,huang2024largefm}.
\end{enumerate}

Power-system FMs seek to address these limitations by learning
reusable representations from diverse energy and grid datasets.
Their effectiveness depends on pretraining diversity,
cross-task transfer, and structural consistency rather than
parameter count alone. Unlike predominantly text-based
language FMs, grid models must process heterogeneous data
with different temporal resolutions, physical meanings,
and network relationships, as summarized in
Table~\ref{tab:griddata}.

\begin{table}[!t]
\centering
\scriptsize
\caption{Principal Power-System Data Sources and Their Implications for FM Representation}
\vspace{-2mm}
\label{tab:griddata}
\setlength{\tabcolsep}{3pt}
\renewcommand{\arraystretch}{1.15}
\begin{tabularx}{\columnwidth}{|P{2.8cm}|P{1.1cm}|P{2.4cm}|Y|}
\hline
\textbf{Source} &
\textbf{Resolution} &
\textbf{Content} &
\textbf{FM representation}\\
\hline
SCADA / energy management system (EMS) &
Typically seconds &
Power flows, voltages, breaker states &
Multivariate series; switching events\\
\hline
Phasor measurement units (PMUs) &
30--120 Hz &
Synchronized phasors, frequency &
High-rate series; oscillations\\
\hline
Waveform recorders &
kHz or higher &
Instantaneous voltage and current &
Long sequences; fast transients\\
\hline
AMI &
Typically 5--60 min &
Customer consumption &
Large-scale series; privacy\\
\hline
Weather &
Min--hours &
Wind, irradiance, temperature, icing &
Spatial grids; exogenous inputs\\
\hline
Markets &
Typically 5--60 min &
Prices, bids, reserves &
Heavy-tailed; rule-dependent\\
\hline
Network models &
Event-driven &
Topology, impedances, limits &
Graphs; physical constraints\\
\hline
Images &
Periodic / ad hoc &
Visible, infrared, drone, satellite &
Visual patches; small defects\\
\hline
Text / logs &
Event-driven &
Manuals, procedures, outage and cyber logs &
Text tokens; access control\\
\hline
\end{tabularx}
\end{table}

Grid data span microsecond-scale electromagnetic transients,
second-scale electromechanical dynamics, hourly market
operations, and long-term planning. Their representations
must accommodate changing network topology, remain
invariant to arbitrary bus numbering, and account for
electrical constraints such as power balance and equipment
limits. Nonstationary operating conditions, rare critical
events, and restrictions on sharing sensitive utility data
further complicate pretraining and transfer. These characteristics impose additional requirements beyond
those of general-purpose FMs. To connect the general FM
mechanisms reviewed in Sections~\ref{sec:arch}--\ref{sec:techniques} with the specific
requirements of power-system FMs, seven aspects are
particularly relevant: multirate temporal modeling
(Sections~\ref{sec:numtok}, \ref{sec:tsfm}),
topology-aware representations
(Sections~\ref{sec:graphtok}, \ref{sec:opf}),
physical consistency and constraint satisfaction
(Sections~\ref{sec:opf}, \ref{sec:evaluation}),
calibrated uncertainty under rare events
(Sections~\ref{sec:tsfm}, \ref{sec:evaluation}),
privacy-preserving adaptation
(Sections~\ref{sec:enabled}, \ref{subsec:future}),
solver-verified and human-authorized decisions
(Sections~\ref{sec:prompting}, \ref{sec:enabled}),
and computationally feasible deployment
(Sections~\ref{sec:adapt}, \ref{sec:efficiency},
and~\ref{subsec:future}).

Nevertheless, FMs do not universally outperform specialized
models. A comparison of ten models, including five TSFMs, on load, wind,
and solar forecasting found advantages primarily when local training
data were scarce, whereas specialized Transformers matched
or exceeded their accuracy with sufficient data; zero-shot
performance remained inadequate for operational use
\cite{zater2026tsfmpower}. Additional training energy,
inference costs, cybersecurity exposure, and verification
requirements
\cite{luccioni2024powerhungry}
further emphasize that FM adoption must be justified by
gains in transfer, operational
reliability, and lifecycle efficiency
(Sections~\ref{sec:efficiency}, \ref{sec:evaluation},
and~\ref{subsec:future}).

Consequently, the suitability of FMs for power systems
depends on how effectively their pretraining data,
representations, and architectures address these
domain-specific requirements. The resulting differences in domain specialization, network
representation, and physical modeling motivate the taxonomy
developed in Section~\ref{sec:taxonomy}.

\begin{figure}[!t]
\centering
\includegraphics[width=0.7\columnwidth]
{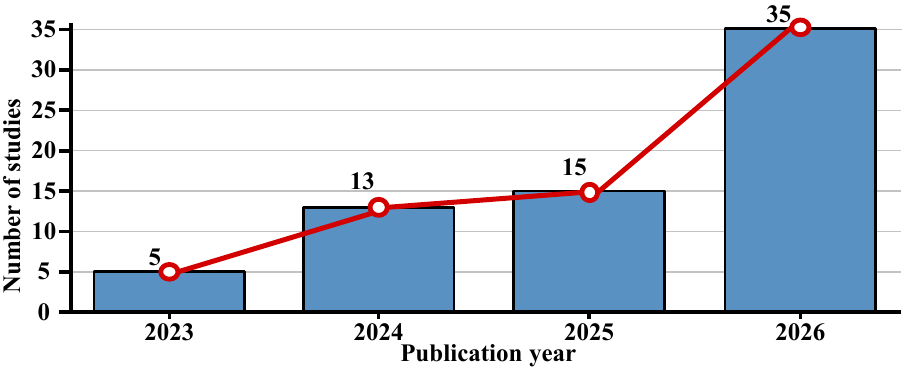}
\vspace{-2mm}
\caption{Annual distribution of the 68 reviewed studies (2023--2026).}
\vspace{-2mm}
\label{fig:surveyPSFM}
\end{figure}

\subsection{Overview of the Surveyed Literature}
\label{sec:lineage}\label{sec:taxonomy}

Building on the motivations and requirements discussed
in Section~\ref{sec:why}, this survey reviews 68 model
and study papers published between 2023 and 2026
that contribute to the development or application of FMs
in power and energy systems. As illustrated in Fig.~\ref{fig:surveyPSFM}, the
number of reviewed studies increased sevenfold, from
5 in 2023 to 35 in 2026, reflecting the growing
research interest in energy-domain and grid-native FMs.

\begin{figure}[!t]
\centering
\includegraphics[width=\columnwidth]
{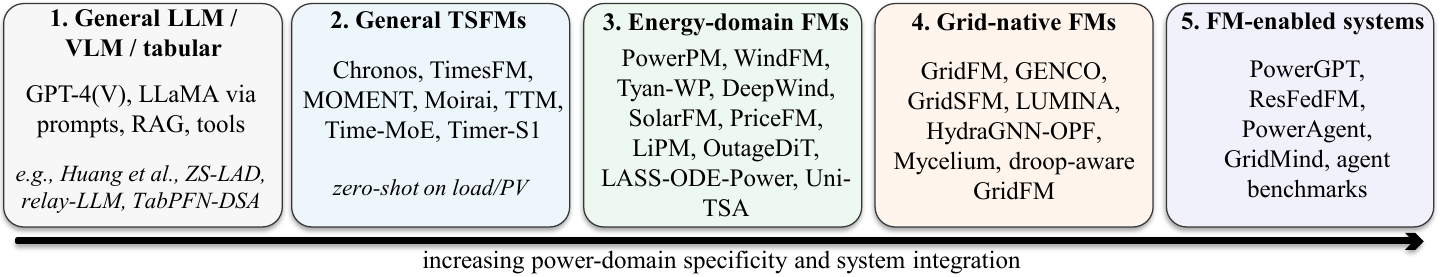}
\vspace{-5mm}
\caption{Five groups of FM approaches investigated
for power-system applications.}
\label{fig:taxonomy}
\end{figure}

The reviewed literature spans a wide range of power-system
applications, with particularly substantial activity in
load and renewable-generation forecasting, electricity
markets, and steady-state network analysis. Other
studies investigate electricity consumption, storage,
equipment inspection, anomaly and cyberattack detection,
dynamic security assessment, and operator assistance.
Research on protection, restoration, real-time control,
and integrated cyber--physical applications remains
comparatively limited. These areas also differ in
their data availability, modeling objectives, and
operational requirements. To organize this diverse literature, we distinguish
five broad groups according to the origin of the
pretrained model, its degree of power-domain
specialization, and its grid applications, as shown in Fig.~\ref{fig:taxonomy}:

\begin{enumerate}
\item \textbf{General language, multimodal, and tabular FMs:}
General-purpose models applied to power-system tasks
such as document analysis, anomaly detection,
scheduling, and security assessment
\cite{huang2024largefm,gougheri2026zslad}.

\item \textbf{General TSFMs:}
Models pretrained across domains and used for load, renewable generation,
and related tasks
\cite{ansari2024chronos,das2024timesfm,
goswami2024moment,woo2024moirai}.

\item \textbf{Energy-domain FMs:}
Models developed using energy-related data for
applications such as electricity consumption,
wind forecasting, market prices, storage,
and power system dynamics
\cite{powerpm2024,windfm2025,deepwind2026,
yu2025pricefm,li2025lipm,shen2025unitsa}.

\item \textbf{Grid-native FMs:}
Models designed to incorporate electrical-network
information for tasks including power flow (PF),
OPF, state estimation, and
distribution system analysis
\cite{mazzonelli2025gridfm,yang2026gridsfm,
puech2026genco,wei2026mycelium}.

\item \textbf{FMESs:}
Frameworks that integrate pretrained models with
additional components for multimodal inspection,
privacy-preserving learning, operator assistance,
and engineering tool use
\cite{zhong2026powergpt,hasan2025resfedfm,
zhang2025poweragent}.
\end{enumerate}

The first four groups primarily distinguish the
pretraining domain and model representation, whereas
the fifth describes system integration and may overlap
with any of the preceding groups. The reviewed studies
also show a transition from applying existing FMs to
individual grid tasks toward developing reusable models
from energy measurements, operating conditions, and
electrical-network data. Nevertheless, greater domain
specialization does not necessarily imply superior
performance or guaranteed physical feasibility. Section~\ref{sec:powerfm} examines these studies in
detail, focusing on their objectives, input data,
architectures, training and adaptation strategies,
reported results, and limitations.

\subsection{Evolution from Cross-Domain FMs to Grid-Native Intelligence}
\label{sec:evolution}
The evolution of FMs toward grid-native intelligence
is characterized by the transfer and adaptation of
general FM mechanisms to power-system applications,
followed by increasing specialization in input
representations, pretraining data, learning objectives,
and model architectures. These developments represent
complementary technical directions rather than a strictly
sequential progression. One direction applies pretrained language,
multimodal, or tabular FMs to grid tasks through
prompting, numerical serialization, retrieval,
fine-tuning, and external tools
\cite{huang2024largefm,gruver2023llmtime,
jin2024timellm,zhou2023onefitsall,
liu2024unitime,arowolo2026tfmdsa}.
A second direction transfers general TSFMs
to electricity data. Chronos adapts
language-model training to quantized numerical
sequences, TimesFM uses continuous temporal
patches with causal decoding, MOMENT learns
through masked reconstruction, and Lag-Llama
incorporates lagged observations and covariates
\cite{ansari2024chronos,das2024timesfm,
goswami2024moment,rasul2024lagllama}.
Sparse MoE architectures
expand modeling capacity, as in Moirai-MoE, Time-MoE, and Timer-S1
\cite{liu2024moiraimoe,shi2025timemoe,
liu2026timers1}.

Greater domain specialization is achieved through
pretraining on electricity measurements, renewable
generation, weather conditions, electricity markets,
battery data, and dynamic operating trajectories.
Representative models include PowerPM, WindFM,
Tyan-WP, DeepWind, PriceFM, LiPM, and Uni-TSA
\cite{powerpm2024,windfm2025,tyanwp2026,
deepwind2026,yu2025pricefm,li2025lipm,
shen2025unitsa}. Unlike general TSFMs,
these approaches can learn representations
adapted to energy-specific variables and
operating regimes, although they do not
necessarily represent electrical connectivity.

Grid-native FMs extend this specialization by
incorporating electrical-network structure,
including buses, branches, component types,
and their relationships. GNNs,
graph Transformers, and neural operators
provide mechanisms for processing networks
with different sizes and configurations
\cite{hamann2024foundation,mazzonelli2025gridfm,
yang2026gridsfm,puech2026genco,
li2026luminafm,lupopasini2026hydragnn,
wei2026mycelium}. Physical relationships
may additionally enter the learning objectives
or downstream validation. In parallel,
FMESs combine pretrained
backbones with multimodal inspection,
federated learning, uncertainty calibration,
retrieval, and solver-connected agents
\cite{zhong2026powergpt,hasan2025resfedfm,
alcantara2026trust,zhang2025poweragent,
jin2025gridmind,powermcp2025}.
These system-level integrations may use
backbones from any of the preceding groups.

Table~\ref{tab:mechmatrix} summarizes how the
general FM mechanisms reviewed in Sections~\ref{sec:arch}--\ref{sec:techniques}
are reused or modified by the surveyed models.
The mapping distinguishes mechanisms explicitly
identified by the original authors, marked by
$\dagger$, from architectural similarities
identified in this review. Similarity does
not necessarily establish direct model ancestry.

\begin{table*}[!tp]
\centering
\scriptsize
\caption{Transfer of General FM Mechanisms to Power-System Models
($^\dagger$ denotes an explicitly reported technical connection;
other mappings indicate architectural similarity).}
\vspace{-2mm}
\label{tab:mechmatrix}
\setlength{\tabcolsep}{4pt}
\renewcommand{\arraystretch}{1.12}
\begin{tabularx}{\textwidth}{|P{3.0cm}|P{3.9cm}|Y|}
\hline
\textbf{General FM mechanism} &
\textbf{General FM origin} &
\textbf{Application or adaptation in power-system FMs}\\
\hline
Digit-string serialization &
LLM tokenizers \cite{gruver2023llmtime} &
ZS-LAD and LLM-based forecasters represent measurements
as fixed-point integers for pretrained language models
\cite{gougheri2026zslad}\\
\hline
Numerical scaling and temporal representations &
Chronos \cite{ansari2024chronos}, Chronos-2 \cite{ansari2025chronos2} &
Chronos representations reused by SolarFM; continuous Chronos-2 representations adapted through Gated LoRA \cite{shan2026solarfm,fan2026gatedlora}\\
\hline
Continuous temporal patching &
ViT, PatchTST \cite{dosovitskiy2021vit,nie2023patchtst} &
TimesFM, MOMENT, Moirai, PowerPM, Tyan-WP, DeepWind,
Uni-TSA, and LiPM; some incorporate energy covariates
or site information\\
\hline
Vector-quantized tokens &
VQ-VAE, DALL-E
\cite{oord2017vqvae,ramesh2021dalle} &
WindFM$^\dagger$ applies binary spherical quantization
to wind-power and weather sequences
\cite{windfm2025}\\
\hline
Masked reconstruction &
BERT and masked autoencoders &
MOMENT$^\dagger$, PowerPM$^\dagger$,
LiPM$^\dagger$, GridFM$^\dagger$,
and SDOFMv2$^\dagger$ reconstruct masked inputs\\
\hline
Autoregressive decoding &
GPT, LLaMA \cite{radford2019gpt2,llama_paper} &
TimesFM$^\dagger$, Time-MoE, Lag-Llama$^\dagger$,
WindFM$^\dagger$, DeepWind, and Uni-TSA$^\dagger$\\
\hline
Encoder--decoder learning &
T5 \cite{t5_paper} &
Chronos$^\dagger$ adopts a T5 backbone;
TimeGPT employs an encoder--decoder architecture\\
\hline
Sparse MoE &
Switch, Mixtral
\cite{fedus2022switch,mixtral_paper} &
Time-MoE, Moirai-MoE, Timer-S1, DeepWind,
PriceFM, Tyan-WP, LLaTSA, and NYISO GridFM\\
\hline
Contrastive learning &
CLIP \cite{radford2021learning} &
PowerPM learns complementary electricity
representations through a dual-view contrastive objective\\
\hline
Vision--language adaptation &
LLaVA \cite{liu2023visual} &
PowerGPT$^\dagger$ projects equipment-image
features into a language model for inspection\\
\hline
Parameter-efficient adaptation &
LoRA, QLoRA \cite{hu2022lora,dettmers2023qlora} &
Gated LoRA adapts Chronos-2; DeepWind updates a small parameter subset; HydraGNN uses partial fine-tuning; NYISO GridFM adapts Moirai-MoE through LoRA.\\
\hline
Diffusion and flow matching &
denoising diffusion probabilistic model (DDPM), flow matching, diffusion Transformer (DiT)
\cite{ho2020ddpm,lipman2023flowmatching,
peebles2023dit} &
OutageDiT and SmartMeterFM generate
outage trajectories and electricity-consumption profiles\\
\hline
Graph message passing and attention &
graph convolutional network (GCN) \cite{kipf2017gcn} &
GridFM, GridSFM, GENCO, LUMINA, HydraGNN,
and Mycelium represent electrical-network components\\
\hline
Neural operators &
Fourier neural operator \cite{li2021fno} &
Operator-style layers in GridSFM\\
\hline
Scientific weather FMs &
GraphCast, Aurora
\cite{lam2023graphcast,bodnar2025aurora} &
Adaptation of generative weather models to
utility observations and weather-related risks
\cite{bodnar2025weathergrid}\\
\hline
Prompting, retrieval, and tools &
ICL, RAG, ReAct
\cite{brown2020language,lewis2020rag,yao2023react} &
GPT-4 pipelines, PowerAgent, GridMind,
and engineering tool interfaces\\
\hline
Federated learning and uncertainty calibration &
Federated FMs, conformal inference
\cite{angelopoulos2023conformal} &
ResFedFM enables distributed learning;
conformal methods support GridFM screening
\cite{hasan2025resfedfm,alcantara2026trust}\\
\hline
\end{tabularx}
\end{table*}

A central consequence of this evolution is
the change in how power-system information
is presented to an FM. General language
models process numerical measurements through
text serialization, whereas TSFMs use discrete
numerical tokens, continuous patches, or
lag-based representations. Energy-domain FMs
extend these inputs with weather, site,
market, and operating-condition information.
Grid-native models additionally preserve
electrical-network components and their
connectivity. Table~\ref{tab:inputadopted}
compares the main input representations
used in the surveyed models.

\begin{table*}[!t]
\centering
\scriptsize
\caption{Input Representations Adopted by General and
Power-System FMs ($^\dagger$ denotes an explicitly
reported technical connection).}
\label{tab:inputadopted}
\setlength{\tabcolsep}{4pt}
\renewcommand{\arraystretch}{1.12}
\begin{tabularx}{\textwidth}{|P{4.2cm}|P{5.5cm}|P{3.1cm}|Y|}
\hline
\textbf{Representative models} &
\textbf{Input representation} &
\textbf{Representation family} &
\textbf{General FM connection}\\
\hline
LLMTime, ZS-LAD
\cite{gruver2023llmtime,gougheri2026zslad} &
Digit strings or fixed-point integers &
Numerical serialization &
Text LLM tokenization\\
\hline
Chronos \cite{ansari2024chronos} &
Mean-scaled numerical values mapped into discrete bins &
Quantized tokens &
T5$^\dagger$ and language-model loss\\
\hline
TimesFM, MOMENT, Moirai
\cite{das2024timesfm,goswami2024moment,
woo2024moirai} &
Fixed or variable-length temporal patches &
Continuous patches &
ViT and PatchTST representations\\
\hline
Chronos-2, Timer-S1, TTM
\cite{ansari2025chronos2,liu2026timers1,
ekambaram2024ttm} &
Temporal patches with adaptive processing
or covariate information &
Continuous patches &
Patch-based TSFMs\\
\hline
Time-MoE \cite{shi2025timemoe} &
Individual time-step values &
Point-wise tokens &
Decoder-only LMs\\
\hline
Lag-Llama \cite{rasul2024lagllama} &
Lagged measurements and covariates &
Lag features &
LLaMA$^\dagger$\\
\hline
UniTS \cite{gao2024units} &
Temporal patches and learned task tokens &
Task-conditioned patches &
Task and prompt embeddings\\
\hline
PowerPM \cite{powerpm2024} &
Masked electricity measurements with
exogenous variables and hierarchical structure &
Masked patches; hierarchical graph &
Masked modeling and contrastive learning$^\dagger$\\
\hline
WindFM \cite{windfm2025} &
Hierarchical discrete tokens from wind and
meteorological sequences &
Learned discrete tokens &
Binary spherical quantization;
decoder-only learning$^\dagger$\\
\hline
Tyan-WP, DeepWind
\cite{tyanwp2026,deepwind2026} &
Power and meteorological patches with site metadata &
Multi-source temporal patches &
Sparse-expert temporal modeling\\
\hline
SolarFM, NYISO GridFM
\cite{shan2026solarfm,sayghe2026gridfm} &
Transferred TSFM features with domain-specific
spatial or physics-informed adaptation &
Transferred TSFM representations &
Chronos, TimesFM, Moirai-MoE$^\dagger$\\
\hline
PriceFM \cite{yu2025pricefm} &
Regional price and covariate embeddings
with transmission-connectivity masks &
Graph-constrained temporal &
Sparse Transformer attention\\
\hline
LiPM, Uni-TSA, LLaTSA
\cite{li2025lipm,shen2025unitsa,
shen2026llatsa} &
Battery and dynamic-trajectory patches;
some include text descriptions &
Masked or channel-independent patches &
Masked autoencoders$^\dagger$,
GPT-2$^\dagger$\\
\hline
GridFM, GridSFM, GENCO, LUMINA,
HydraGNN, Mycelium
\cite{mazzonelli2025gridfm,yang2026gridsfm,
puech2026genco,li2026luminafm,
lupopasini2026hydragnn,wei2026mycelium} &
Bus, branch, and component features
on electrical-network graphs &
Node--edge and heterogeneous graphs &
Graph neural networks and graph attention\\
\hline
PowerGPT \cite{zhong2026powergpt} &
Equipment-image patches projected into
a language-model embedding space &
Visual patches and projection &
LLaVA$^\dagger$\\
\hline
TimeGPT \cite{garza2023timegpt} &
Not publicly disclosed &
Undisclosed &
Closed Transformer\\
\hline
\end{tabularx}
\end{table*}

These representation choices determine which
relationships a model can learn directly.
Quantization enables token-based generation
but introduces numerical resolution error,
while temporal patching reduces sequence length
at the risk of obscuring short-duration events.
Hierarchical measurement structures and
market-connectivity masks introduce useful
dependencies but are not equivalent to
electrical bus--branch topology. Graph-based
representations preserve component identities
and connectivity, although their use alone
does not ensure compliance with physical
operating constraints.

\begin{figure}[!t]
\centering
\includegraphics[width=0.9\columnwidth]{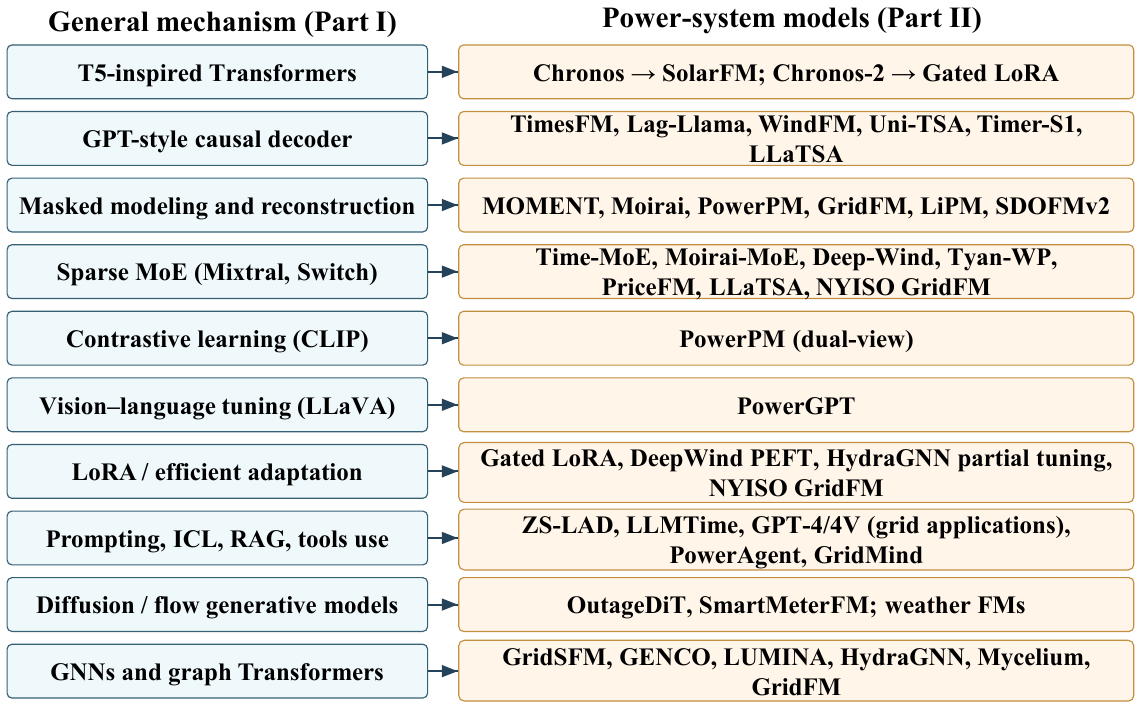}
\vspace{-2mm}
\caption{Transfer and adaptation of general FM
mechanisms to power-system models.}
\label{fig:lineage}
\end{figure}

The principal architectural relationships
are summarized in Fig.~\ref{fig:lineage}.
Together with Tables~\ref{tab:mechmatrix}
and~\ref{tab:inputadopted}, this figure
shows how general FM mechanisms underlie power-system models,
while domain-specific pretraining and
electrical structure introduce new capabilities.

The transition toward grid-native intelligence requires more than larger models or additional energy-domain training data. It depends on transferable representations that account for electrical components, network relationships, and physical operating conditions. Nevertheless,
domain-specific pretraining, topology
awareness, physics-informed objectives,
and guaranteed feasibility are distinct
properties. In particular, physical constraints in the training loss do not guarantee feasibility without verification.

This architectural perspective connects the general FM principles
reviewed in Sections~\ref{sec:arch}--\ref{sec:techniques}
with the power-system models examined in Section~\ref{sec:powerfm},
while Section~\ref{sec:compare} assesses their reported performance,
limitations, and supporting evaluation evidence.

\section{Detailed Review of FMs for Power Systems}\label{sec:powerfm}

Following the taxonomy introduced in Section~\ref{sec:taxonomy}, this section examines the architectures, data representations, adaptation strategies, reported results, and limitations of power-system FM approaches. Their comparative evaluation is presented in Section~\ref{sec:compare}.

\subsection{General Language and Multimodal FMs Applied to Power-System Tasks}
\label{sec:llmapplied}

\begin{figure}[!t]
\centering
\includegraphics[width=1\columnwidth]{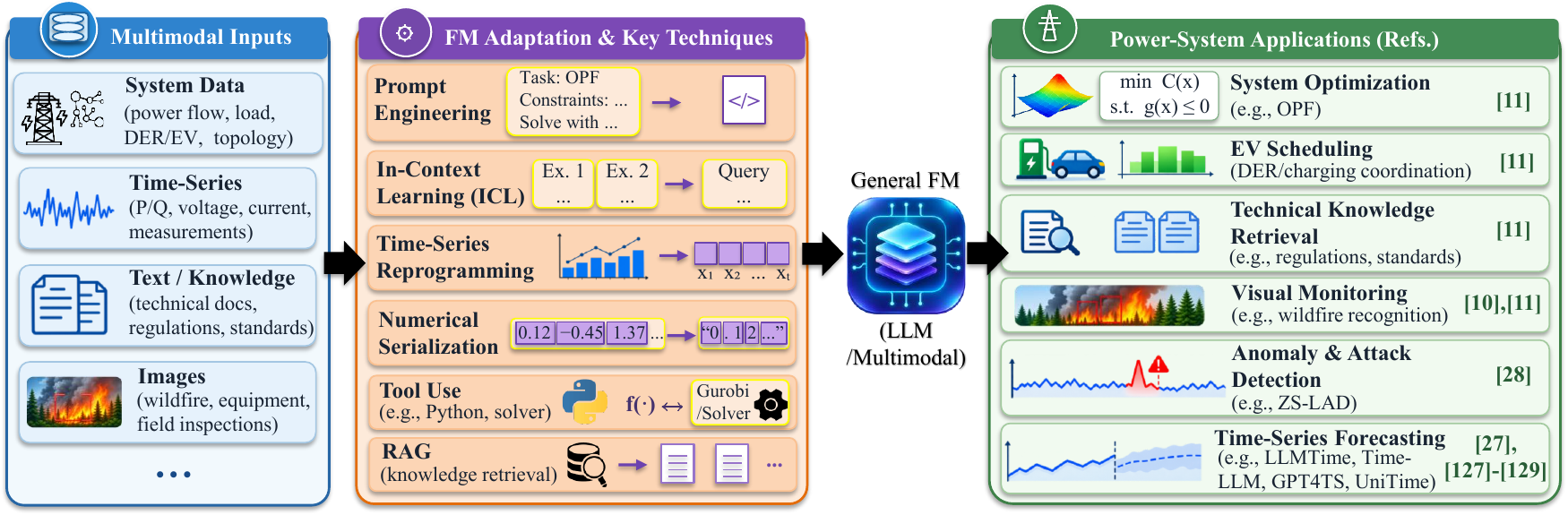}
\caption{General language and multimodal FMs applied to power-system tasks through prompting, numerical serialization, RAG, tool integration, and lightweight adaptation.}
\label{fig:llm_power_overview}
\end{figure}

This category examines general language and multimodal FMs for power-system optimization, knowledge retrieval, visual monitoring, forecasting, and anomaly detection, through prompting, tool use, and numerical encoding rather than grid pretraining (Fig.~\ref{fig:llm_power_overview}).

Huang et al.~\cite{huang2024largefm} applied GPT-4/GPT-4V to OPF, EV scheduling, document retrieval, and wildfire recognition using engineering prompts, iterative optimization, Python tools, RAG, and multimodal ICL. The results showed generation costs within 0.016\% of Gurobi in the two reported OPF cases, improved technical retrieval through RAG, and 91\% wildfire-recognition accuracy, below specialized baselines (94--96\%). These findings demonstrate broad task flexibility but not solver-level reliability or operational readiness. Majumder et al.~\cite{majumder2024llmenergy} evaluated GPT-based analysis of power-flow data, load series, and equipment imagery through prompting, multimodal inputs, and external tools. Their findings supported engineering assistance but exposed limitations in physical reasoning, domain knowledge, privacy, and safety, motivating domain-specific retrieval and validated power system tools.

Sadeghi and Sun~\cite{gougheri2026zslad} developed ZS-LAD for unlabeled cyber--physical anomaly detection using feeder active/reactive power, voltage, and voltage-angle measurements. Fixed-point serialization and rolling-window forecasts from a frozen LLM are combined with median absolute deviation (MAD)-based residual scoring, spike/level-shift detection, morphological filtering, and LLM-guided event classification and mitigation. On the IEEE 13-bus feeder, the framework attained 0.882 point-wise attack recall, 100\% event recall, and 170\,s mean detection latency, outperforming the reported baselines. It avoids attack-label training and provides operator guidance, but lacks intrinsic physical constraints and requires verification of recommended actions.

Related cross-domain approaches establish the numerical interfaces underlying such applications. LLMTime~\cite{gruver2023llmtime} converts scaled series into tokenizer-aware digit strings and derives continuous predictive distributions from language-token probabilities, enabling competitive zero-shot forecasting but remaining sensitive to tokenization and calibration. Time-LLM~\cite{jin2024timellm} instead aligns temporal patches with frozen LLM embeddings through cross-attention reprogramming and a Prompt-as-Prefix mechanism, reporting strong few-/zero-shot forecasting with lightweight trained adapters. GPT4TS~\cite{zhou2023onefitsall} retains pretrained GPT-2 attention and feed-forward blocks while adapting embeddings and prediction heads, attaining competitive results across forecasting, imputation, classification, and anomaly detection. UniTime~\cite{liu2024unitime} combines channel-independent patches, domain instructions, a Language--TS Transformer, and gated masking for cross-domain forecasting and transfer.

Together, these studies demonstrate the transfer of general FM capabilities through prompts, tools, numerical encoding, and lightweight adaptation, while explicit grid topology and physics remain largely outside the pretrained backbones.

\begin{table*}[!tp]\centering\scriptsize
\caption{Problems Addressed by Power-System FMs and Headline Reported Results}\label{tab:problems}
\begin{tabularx}{\textwidth}{|P{2.5cm}|P{4.2cm}|P{3.6cm}|Y|}
\hline \textbf{Problem class} & \textbf{Representative FMs} & \textbf{Input representation} & \textbf{Headline reported result}\\\hline
Operator tasks with a general LLM & GPT-4/GPT-4V pipelines \cite{huang2024largefm} & Prompts, code, retrieved text & Solved small OPF and scheduling cases by generating code; RAG improved answers on Federal Energy Regulatory Commission Order No.~901\\\hline
Cyber--physical anomaly detection & ZS-LAD \cite{gougheri2026zslad} & Serialized measurements & Event recall 100\%, point-wise recall 0.882, mean latency 170\,s on an IEEE 13-bus hardware-in-the-loop test\\\hline
Zero-shot load and general forecasting & Chronos, TimesFM, MOMENT, Moirai, Time-MoE \cite{ansari2024chronos,das2024timesfm,goswami2024moment,woo2024moirai,shi2025timemoe} & Quantized tokens; patches; point-wise tokens & Close to supervised models on public benchmarks; strongest when local data are scarce \cite{zater2026tsfmpower}\\\hline
Electricity analytics across tasks & PowerPM \cite{powerpm2024} & Hierarchical masked windows & State of the art on 44 tasks (forecasting, imputation, theft and anomaly detection)\\\hline
Coupled forecasts & NYISO GridFM \cite{sayghe2026gridfm} & Frozen TSFM representations + physics module & Load MAPE 2.14\%, price MAPE 7.8\%, and 67\% fewer
power-balance violations than Moirai-MoE.\\\hline
Wind power forecasting & WindFM, Tyan-WP, DeepWind \cite{windfm2025,tyanwp2026,deepwind2026} & Discrete tokens; multi-source patches & WindFM (8.1M parameters) zero-shot state of the art; Tyan-WP MAE $-$19.9\% on 127 in-domain sites; DeepWind nMAE $-$20.86\% versus the best FM\\\hline
Solar and weather & SolarFM, weather FM \cite{shan2026solarfm,bodnar2025weathergrid} & Chronos features; generative weather Transformer & Root mean square error (RMSE) $-$2.6 to $-$15.1\%; temperature error $-$15\%, icing average precision 0.72\\\hline
Electricity prices and markets & PriceFM, gated LoRA \cite{yu2025pricefm,fan2026gatedlora} & Region embeddings with topology mask; LoRA on Chronos-2 & 38 European regions; gated LoRA MAE $-$6.24\% and RMSE $-$7.99\% vs. market-informed zero-shot Chronos-2\\\hline
PF, OPF, state estimation & GridFM, GridSFM, GENCO, LUMINA, HydraGNN, unified encoder \cite{mazzonelli2025gridfm,yang2026gridsfm,puech2026genco,li2026luminafm,lupopasini2026hydragnn,huang2026unifiedgrid} & Bus--branch graphs & GridSFM 1.66$\times$ geometric-mean wall-clock warm-start speedup over 54 grids; GENCO up to 29.1$\times$ (PF) and 84.5$\times$ (OPF); frozen encoder transfers to 70,000-bus grids\\\hline
Distribution systems & Mycelium \cite{wei2026mycelium} & Heterogeneous feeder graphs & Beats task-specific baselines on most metrics on unseen feeders\\\hline
Dynamics and stability & LASS-ODE-Power, Uni-TSA, LLaTSA \cite{li2026lass,shen2025unitsa,shen2026llatsa} & Trajectory patches & Uni-TSA: expert-level accuracy on a 189-bus system with 5\% of the target-system training set\\\hline
Protection and waveforms & Synchro-waveform FM, implicit neural representation \cite{tong2025waveform,ehsani2025inr} & Waveform innovations; implicit representations & Prototype anomaly detection and over-current protection\\\hline
Storage and outages & LiPM, OutageDiT \cite{li2025lipm,zhu2026outagedit} & Irregular patches; condition encoder + flow decoder & LiPM was compared with nine baselines; seven-day, 15-minute outage scenarios\\\hline
Visual inspection & PowerGPT \cite{zhong2026powergpt} & Image patches + projector & $+$0.7 to $+$2.8 points over LLaVA on a 10-point scale\\\hline
Privacy-preserving forecasting & ResFedFM \cite{hasan2025resfedfm} & LSTM + Transformer, federated & Secure distributed generative forecasting\\\hline
Operator assistance and agents & PowerAgent, GridMind, X-GridAgent, benchmarks \cite{zhang2025poweragent,jin2025gridmind,wen2025xgridagent,trashchenkov2026psab} & Prompts, tools, MCP & Correct OPF and N-1 solutions with solver tools; a benchmark with 41 task families across eight domains\\\hline
\end{tabularx}\end{table*}

\begin{figure}[!b]
\centering
\includegraphics[width=1\columnwidth]{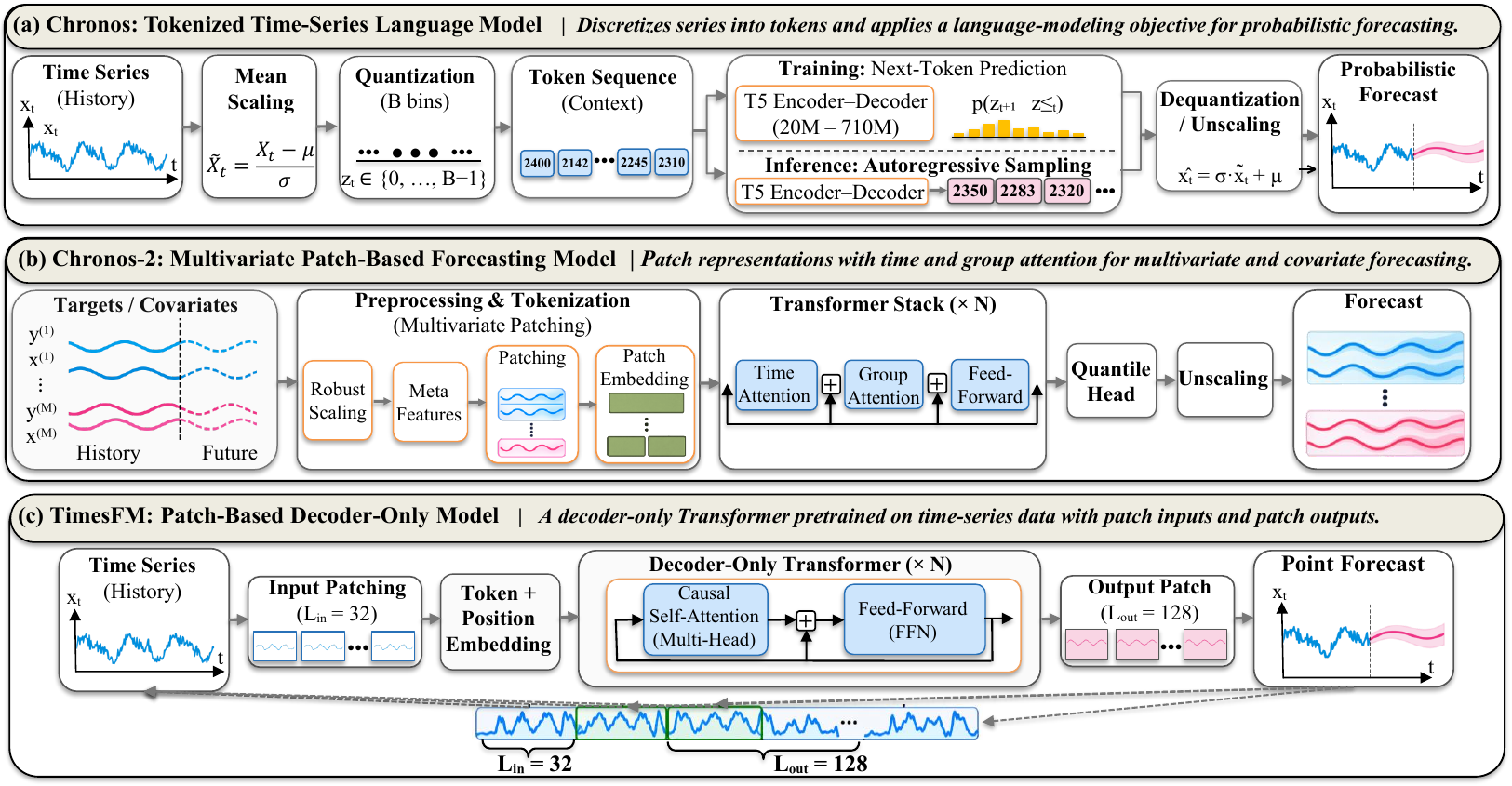}
\vspace{-5mm}
\caption{Architectural comparison of general TSFMs:
(a) Chronos adopts T5-based tokenized forecasting,
(b) Chronos-2 introduces multivariate patching and group
attention, and (c) TimesFM employs GPT-style causal
decoding with patchwise prediction \cite{das2024timesfm,ansari2024chronos}.}
\vspace{-5mm}
\label{fig:tsfm_comparison}
\end{figure}

\subsection{General TSFMs}\label{sec:tsfm}

General TSFMs transfer sequence-learning principles from language FMs to numerical signals, learning temporal patterns without relying on linguistic knowledge. In power systems, they mainly forecast demand, renewable generation, and related variables when local training data are limited. A probabilistic forecaster estimates
\begin{equation}
p_\theta\big(X_{T+1:T+H}\mid X_{1:T},\,U\big)\label{eq:forecast}
\end{equation}
where $H$ denotes the forecast horizon and $U$ contains information available at forecast time, such as calendar features and weather forecasts, but not subsequently observed weather. These models adapt tokenization, attention, pretraining objectives, and prediction heads to continuous measurements, temporal dependencies, uncertainty, and covariates. Although several pretraining corpora include electricity series, these backbones rarely encode grid connectivity or constraints.

\emph{Language-model-style forecasting and patch decoders.}
Chronos~\cite{ansari2024chronos} transfers T5-style sequence modeling to numerical forecasting by mean-scaling observed values and quantizing them into a fixed token vocabulary. A T5-based encoder--decoder ranging from 20M to 710M parameters is pretrained with cross-entropy on public time-series datasets augmented through Gaussian-process-based KernelSynth and TSMixup. During inference, sampled tokens are dequantized and rescaled to obtain probabilistic forecast trajectories (Fig.~\ref{fig:tsfm_comparison}(a)). Evaluations across 42 datasets showed zero-shot accuracy comparable to or occasionally better than dataset-trained alternatives. This adaptation of token-based generation enables transfer, but finite-bin quantization constrains numerical resolution and the original model mainly forecasts single series.

Chronos-2~\cite{ansari2025chronos2} extends the Chronos family beyond discrete-token forecasting to multivariate inputs and covariates. It replaces scalar tokenization with robust scaling, temporal patches, time-index and observation-mask features, and a quantile prediction head. Its distinguishing group attention exchanges information across related targets and covariates, while time attention captures temporal dependencies within each series (Fig.~\ref{fig:tsfm_comparison}(b)). Synthetic multivariate structures introduced during training enable zero-shot inference with past-only or known-future covariates, including energy- and retail-related examples. The authors report improvements on fev-bench, GIFT-Eval, and Chronos Benchmark II, particularly for covariate-informed tasks. However, group attention captures statistical dependencies among variables without explicitly representing the underlying electrical network topology.

Drawing on GPT-style autoregression rather than discrete quantization, TimesFM~\cite{das2024timesfm} embeds 32-point input patches through residual projections and uses a 200-million-parameter causal decoder to predict 128-point output patches (Fig.~\ref{fig:tsfm_comparison}(c)). Its pretraining corpus contains approximately 100 billion observations from web-search and Wikipedia traffic, other public series, and synthetic data. Longer output patches reduce autoregressive steps for long horizons. On Monash, Darts, and electricity-transformer-temperature benchmarks, its zero-shot results approached supervised performance. This patchwise design retains numerical values but omits explicit links between grid measurements.

\begin{figure}[!b]
\centering
\includegraphics[width=1\columnwidth]{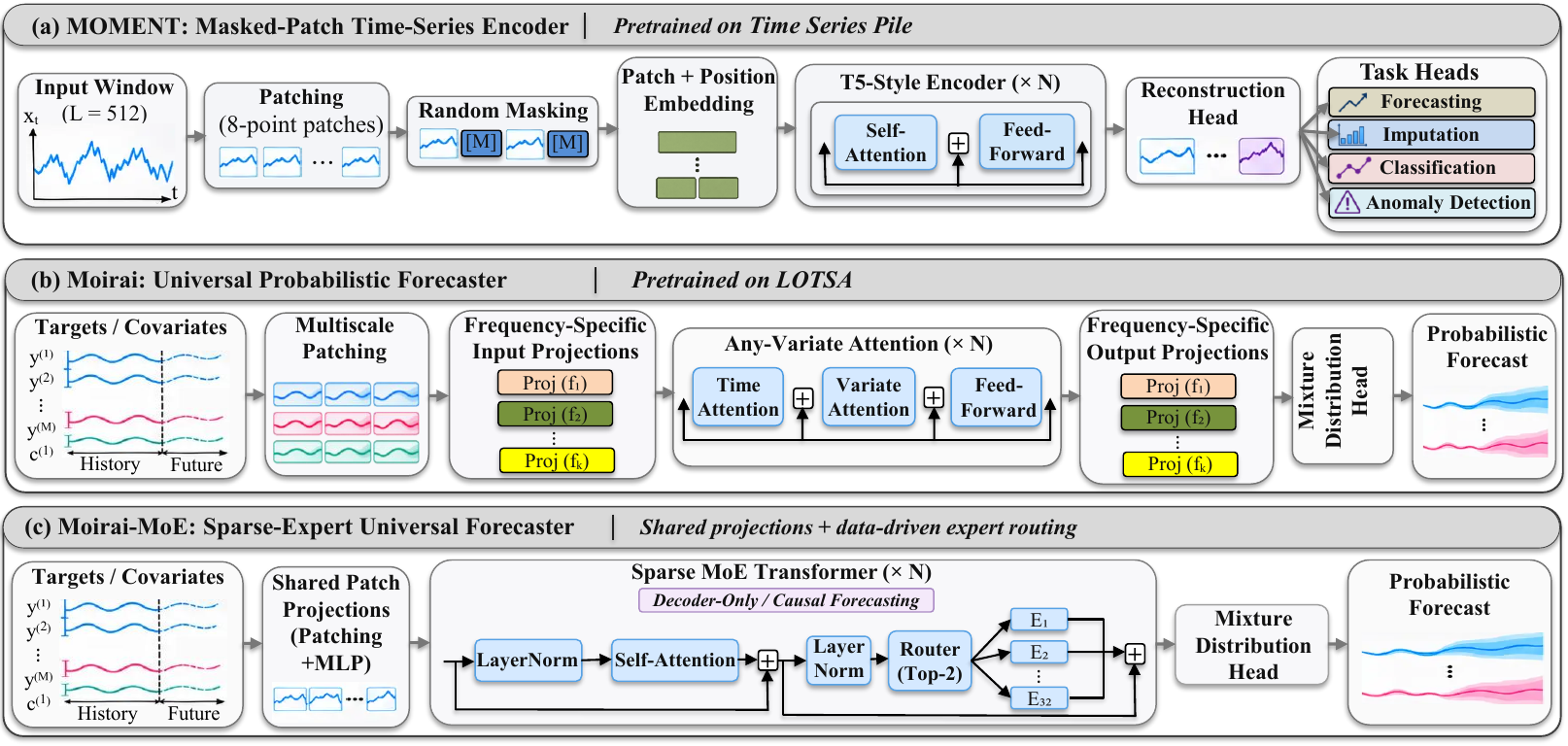}
\vspace{-5mm}
\caption{Architectural comparison of masked and adaptive time-series FMs:
(a) MOMENT employs T5-style masked-patch reconstruction for multi-task learning,
(b) Moirai introduces multiscale patching and any-variate attention for probabilistic forecasting, and
(c) Moirai-MoE extends this approach with shared projections, causal decoding, and sparse expert routing.}
\vspace{-3mm}
\label{fig:masked_adaptive_tsfm}
\end{figure}

\emph{Masked encoders and adaptive specialization.}
Building on BERT-style masked modeling, MOMENT~\cite{goswami2024moment} adopts a T5-inspired encoder pretrained from scratch on the heterogeneous Time Series Pile. Its 512-point inputs are normalized, divided into 8-point patches, and randomly masked before reconstruction through a lightweight head. Channel-independent processing and task-specific heads extend the learned representations to forecasting, imputation, classification, and anomaly detection (Fig.~\ref{fig:masked_adaptive_tsfm}(a)). MOMENT achieved competitive results under limited supervision, particularly in classification and anomaly detection, although supervised forecasting baselines remained stronger in several settings. Its fixed input length and independent channel processing limit direct modeling of coupled electrical measurements.

Moirai~\cite{woo2024moirai} extends masked-encoder pretraining toward universal probabilistic forecasting across varying frequencies and numbers of variables. Pretrained on the Large-scale Open Time Series Archive (LOTSA) with over 27 billion observations, it combines multiscale patching, frequency-specific input/output projections, any-variate attention, and a mixture-distribution head as shown in Fig.~\ref{fig:masked_adaptive_tsfm}(b). These adaptations enable zero-shot forecasting of heterogeneous univariate and multivariate series, with competitive performance against supervised approaches. However, its predefined frequency-based projections may not capture distinct patterns at the same sampling frequency.

To overcome this limitation, Moirai-MoE~\cite{liu2024moiraimoe} replaces frequency-specific projections with shared projections and introduces sparse MoE layers inspired by language FMs. Its causal Transformer uses cluster-informed gating, derived from pretrained Moirai representations, to route each temporal token to two of 32 experts depicted in Fig.~\ref{fig:masked_adaptive_tsfm}(c). Decoder-only training improves efficiency while retaining probabilistic mixtures. Across 39 datasets, Moirai-MoE reported up to 17\% lower forecasting error than Moirai at comparable model sizes, with up to 65$\times$ fewer activated parameters than selected competing FMs. Token specialization aids adaptation to varied, nonstationary signals.

\begin{figure}[!t]
\centering
\includegraphics[width=0.7\columnwidth]{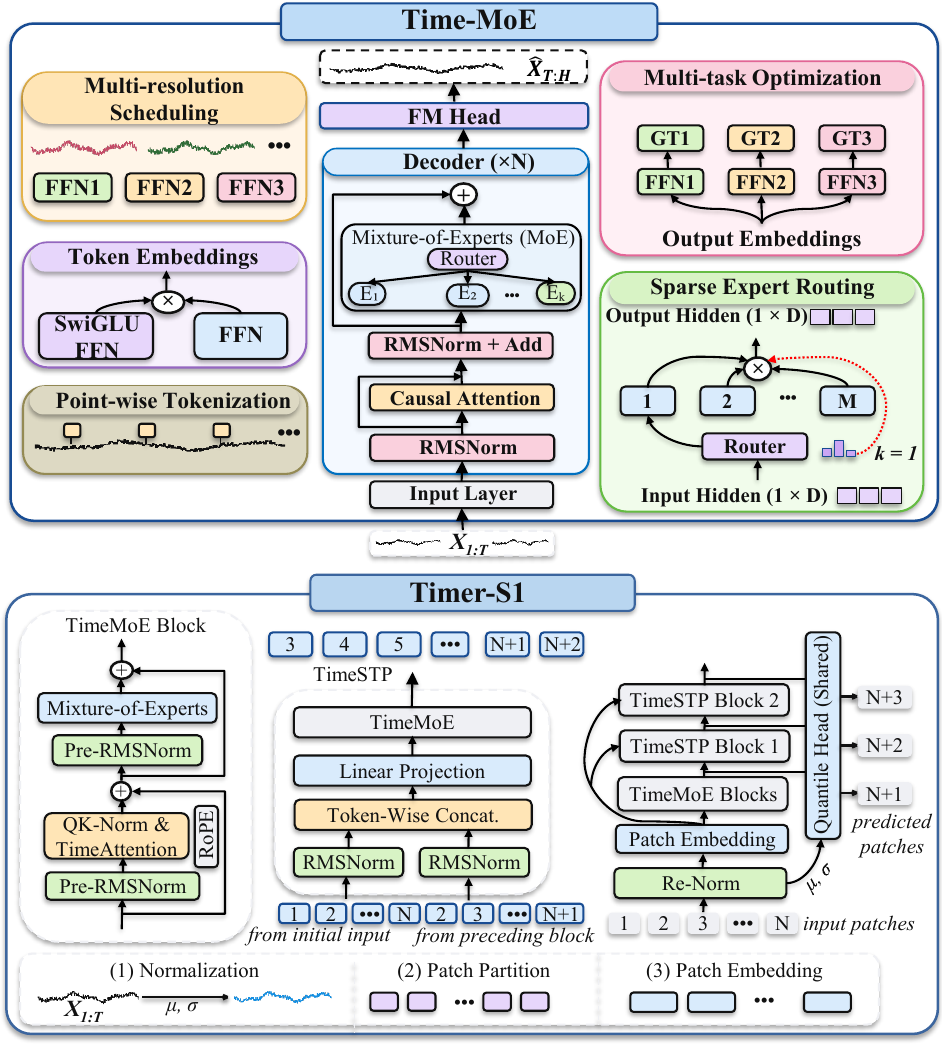}
\vspace{-2mm}
\caption{Architectures of sparse TSFMs:
(a) Time-MoE combines causal decoding, sparse experts,
and multi-resolution forecasting;
(b) Timer-S1 introduces patch embeddings and serial-token
prediction for probabilistic forecasting.
Based on \cite{shi2025timemoe,liu2026timers1}.}
\label{fig:timemoe_timers1}
\end{figure}

\emph{Sparse scaling and long-horizon generation.}
Time-MoE~\cite{shi2025timemoe} adapts GPT-style causal
Transformers and sparse MoE architectures to numerical
forecasting. Rather than using discrete language tokens,
individual observations are embedded through SwiGLU
projections and processed by causal attention with RoPE, RMSNorm, and sparsely routed
feed-forward experts, including a shared expert. To
accommodate varying forecast horizons, multiple prediction
heads are jointly trained using Huber loss and dynamically
scheduled during inference
(Fig.~\ref{fig:timemoe_timers1}(a)). Pretrained on Time-300B,
containing over 300 billion observations across nine
domains, Time-MoE scales to 2.4 billion parameters
and reports approximately 20\% lower zero-shot forecasting
error than competing FMs on the evaluated benchmarks.
Its sparse architecture improves computational efficiency,
although channel-independent processing does not explicitly
capture dependencies among electrical measurements.

Timer-S1~\cite{liu2026timers1} further adapts sparse
decoder-only Transformers through instance normalization,
patch embeddings, and a novel serial-token-prediction
(STP) objective. Its TimeMoE blocks combine causal
attention with sparse expert routing, while successive
TimeSTP blocks reuse historical embeddings to generate
future patches with progressively deeper computations,
avoiding repeated autoregressive rollouts
(Fig.~\ref{fig:timemoe_timers1}(b)). A shared quantile head
provides probabilistic forecasts. Trained on the
trillion-point TimeBench corpus with continued pretraining
and long-context extension, Timer-S1 contains 8.3 billion
parameters, with 0.75 billion activated per token. It
achieved mean absolute scaled error of 0.693 and continuous ranked probability score (CRPS) of 0.485 on GIFT-Eval,
with particular gains at longer horizons. However, its
univariate pretraining does not explicitly model cross-variable
dependencies, exogenous covariates, or grid topology.

\begin{figure}[!t]
\centering
\includegraphics[width=1\columnwidth]{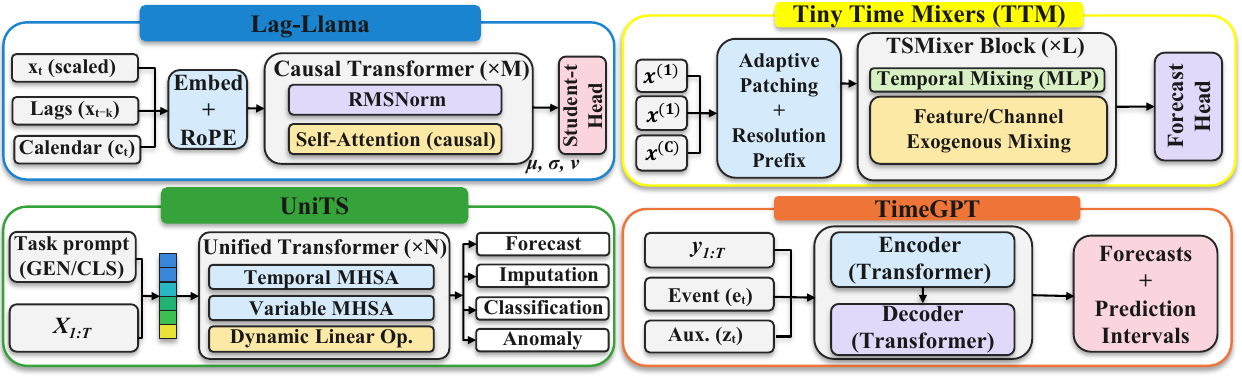}
\vspace{-5mm}
\caption{Architectures of general TSFMs:
(a) Lag-Llama with lag-based causal decoding \cite{rasul2024lagllama};
(b) TTM with multiresolution MLP mixing \cite{ekambaram2024ttm};
(c) UniTS with task tokens and unified attention \cite{gao2024units};
(d) TimeGPT with encoder--decoder forecasting \cite{garza2023timegpt}.}
\vspace{-2mm}
\label{fig:tsfm_alternatives}
\end{figure}

\emph{Probabilistic, compact, and multi-task alternatives.}
Lag-Llama~\cite{rasul2024lagllama} adapts the LLaMA decoder-only architecture to probabilistic forecasting by replacing text tokens with normalized numerical observations, historical lag features, and calendar covariates. Its causal Transformer retains RMSNorm and RoPE, while a Student-$t$ distribution head enables autoregressive sampling and uncertainty estimation (Fig.~\ref{fig:tsfm_alternatives}(a)). Pretraining across diverse time-series datasets demonstrated strong zero-shot transfer, further improved through limited-data fine-tuning. Lag-based representations capture recurring temporal patterns but do not explicitly model dependencies among electrical variables.

Unlike attention-based FMs, Tiny Time Mixers (TTM)~\cite{ekambaram2024ttm} adopts a compact TSMixer backbone with MLP-based temporal and feature mixing. To enable transferable pretraining across heterogeneous sampling rates, it introduces adaptive patching, diverse-resolution sampling, and resolution-prefix tuning (Fig.~\ref{fig:tsfm_alternatives}(b)). Channel-independent pretraining is followed by channel and exogenous-variable mixing during adaptation. Starting at approximately 1M parameters, TTM reported 4--40\% improvements in selected zero-/few-shot comparisons with substantially lower computational requirements. Its efficiency supports resource-constrained forecasting, although performance remains sensitive to differences between pretraining and target distributions.

UniTS~\cite{gao2024units} extends the task-token and prompting mechanisms of general FMs to unified numerical sequence modeling. Temporal patches are combined with learnable prompt tokens and generation (GEN) or classification (CLS) tokens to specify forecasting, imputation, anomaly detection, and classification tasks. Its modified Transformer integrates temporal and variable attention with a dynamic linear operator, enabling shared representations across different sequence lengths and channel counts (Fig.~\ref{fig:tsfm_alternatives}(c)). Masked reconstruction and multi-task pretraining yielded leading results on 27 of 38 evaluated tasks, with effective prompt-based adaptation. TimeGPT~\cite{garza2023timegpt} transfers Transformer encoder--decoder pretraining to continuous-valued forecasting rather than adapting pretrained language-model weights. Historical observations and exogenous variables are processed through numerical embeddings and positional encoding, followed by attention-based sequence modeling and a linear forecasting head (Fig.~\ref{fig:tsfm_alternatives}(d)). Pretrained on over 100 billion time points, it demonstrated competitive zero-shot forecasting, with conformal prediction providing uncertainty intervals. Its hosted interface reduces development effort but limits transparency and deployment control for sensitive utility data.

The applicability of these transferable representations to electricity forecasting has been further investigated through domain-specific datasets and assessments. BuildingsBench~\cite{emami2023buildingsbench} introduced approximately 900,000 simulated buildings and over 1,900 real buildings for evaluating load-forecasting transfer. Synthetic pretraining generalized particularly well to commercial loads, while fine-tuning improved performance on many target buildings. Using load, wind, and solar data from the Electric Reliability Council of Texas, Za'ter and Hodge~\cite{zater2026tsfmpower} found that direct zero-shot TSFM forecasting was generally insufficient for operational applications, with local adaptation providing substantial benefits. Related forecasting challenges are reviewed in \cite{zhao2026review}, while grid-specific multi-task adaptation is investigated in \cite{liu2025multitask}. Although temporal representations can be transferred across forecasting tasks, their application to power systems requires local validation and consideration of grid-specific dependencies and constraints.

\subsection{Energy-domain FMs}\label{sec:energyfm}

Energy-domain FMs extend general time-series modeling through pretraining and adaptation on electricity consumption, renewable generation, weather, markets, and operational data. Building on cross-domain FM architectures, they introduce energy-specific representations, covariates, learning objectives, and architectural modifications. Their applications include forecasting, anomaly detection, synthetic data generation, and power-system dynamics, although domain specialization does not necessarily incorporate electrical topology or physical constraints.

\begin{figure}[!t]
\centering
\includegraphics[width=1\columnwidth]{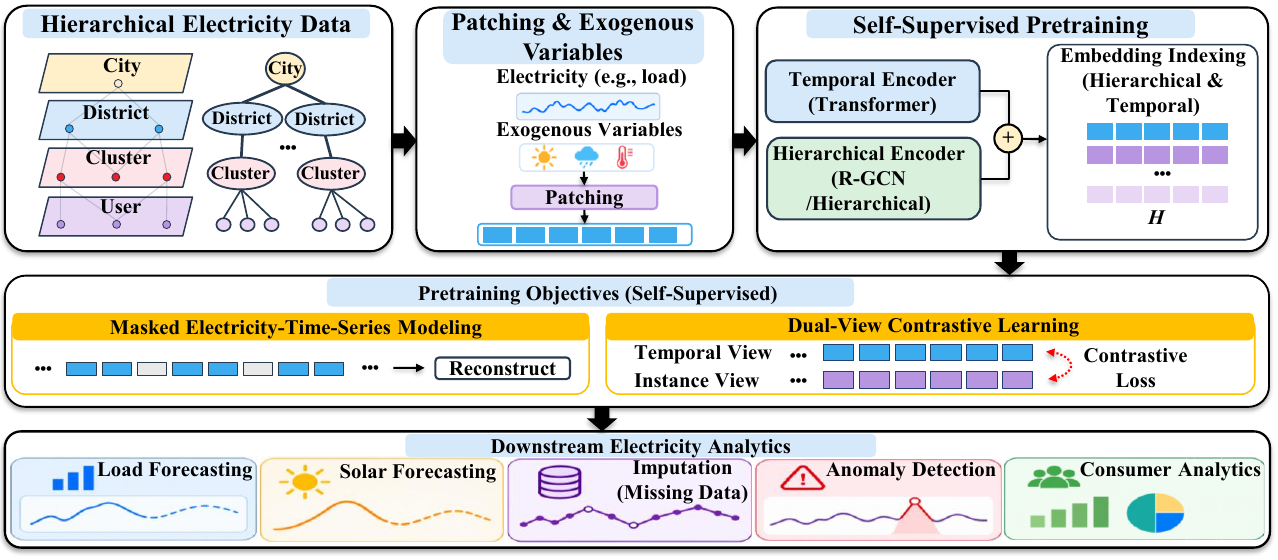}
\vspace{-6mm}
\caption{PowerPM architecture integrating hierarchical graph modeling, Transformer-based temporal encoding, masked time-series pretraining, and dual-view contrastive learning for electricity analytics \cite{powerpm2024}.}
\vspace{-2mm}
\label{fig:powerpm}
\end{figure}

\subsubsection{Electricity Load and Consumption}
\label{sec:load}

Energy-specific modeling of electricity consumption has progressed from transferable temporal representations to hierarchical, physics-informed, and generative FMs. PowerPM~\cite{powerpm2024}, as indicated in Fig. \ref{fig:powerpm}, extends Transformer-based masked time-series learning to city-, district-, and user-level electricity measurements. Its temporal encoder combines patched consumption sequences with exogenous-variable embeddings, while a relational graph convolutional network (R-GCN) captures hierarchical dependencies. Pretraining integrates random and causal masking with dual-view contrastive learning across temporal windows and consumer instances. With approximately 250M parameters pretrained on 987\,GB of electricity data, PowerPM was evaluated across 44 downstream tasks, including forecasting, imputation, anomaly detection, and consumer analytics. Its hierarchical representations improve cross-level transfer, although the administrative graph does not represent electrical connectivity and much of the pretraining data remains private.

\begin{figure}[!t]
\centering
\includegraphics[width=0.9\columnwidth]{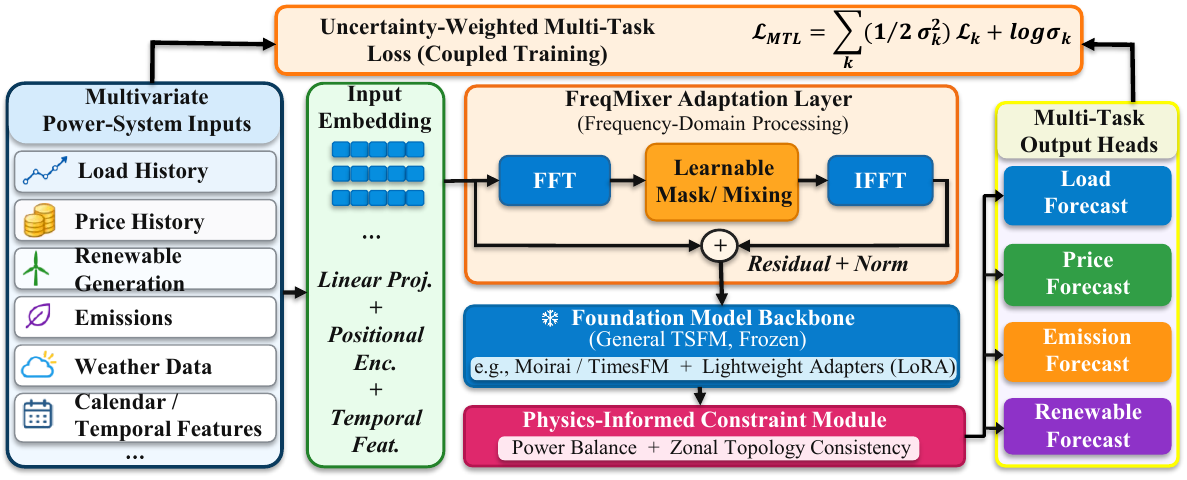}
\vspace{-3mm}
\caption{GridFM: frequency-domain adaptation of a pretrained TSFM with graph-based physical constraints and multi-task forecasting \cite{sayghe2026gridfm}.}
\vspace{-2mm}
\label{fig:GridFM}
\end{figure}

For coupled energy forecasting, Sayghe et al.~\cite{sayghe2026gridfm} developed GridFM by adapting pretrained Moirai-MoE representations through a frequency-domain mixing layer (FreqMixer) and lightweight LoRA updates. FreqMixer employs learnable spectral masks to emphasize grid-related periodicities, while a graph-based physics module incorporates zonal connectivity and power-balance constraints. Uncertainty-weighted multi-task heads jointly forecast load, electricity prices, emissions, and renewable generation as shown in Fig.~\ref{fig:GridFM}. Evaluated primarily on New York Independent
System Operator (NYISO) data, GridFM achieved load and price MAPEs of 2.14\% and 7.8\%, respectively, with 67\% fewer physically inconsistent predictions. This integration aids domain adaptation and forecast consistency, though approximate physics constraints do not guarantee feasibility.

Generative approaches additionally address limited access to smart-meter data. Faraday~\cite{chai2024faraday} combines a conditional VAE with Gaussian-mixture modeling of its latent space. Maximum mean discrepancy and quantile losses improve the representation of skewed household consumption and peak demand. Trained on over 300 million UK smart-meter readings, it generates profiles conditioned on property characteristics and low-carbon technology ownership, with reported agreement against measured substation loads. However, restricted data access and residual privacy risks limit broader validation.

SmartMeterFM~\cite{lin2026smartmeterfm} instead transfers continuous flow matching to high-dimensional smart-meter sequences through a Transformer-based velocity network with calendar-aligned positional embeddings, conditional attention, and valid step masking. Its main contribution is projection-based inference-time guidance, which enables a single pretrained model to perform conditional generation, missing-value imputation, and temporal super-resolution without retraining. Evaluations on approximately 350,000 monthly Dutch smart meter profiles demonstrated improved fidelity and reconstruction performance over task-specific baselines. Still, fidelity and constraint satisfaction alone establish neither privacy nor physical feasibility.

\subsubsection{Wind Power}
\label{sec:wind}

Wind-power FMs extend general sequence modeling with meteorological dependencies, site characteristics, and turbine operating regimes to support transferable forecasting across wind farms.

\begin{figure}[!t]
\centering
\includegraphics[
    width=0.5\textwidth,
    keepaspectratio
]{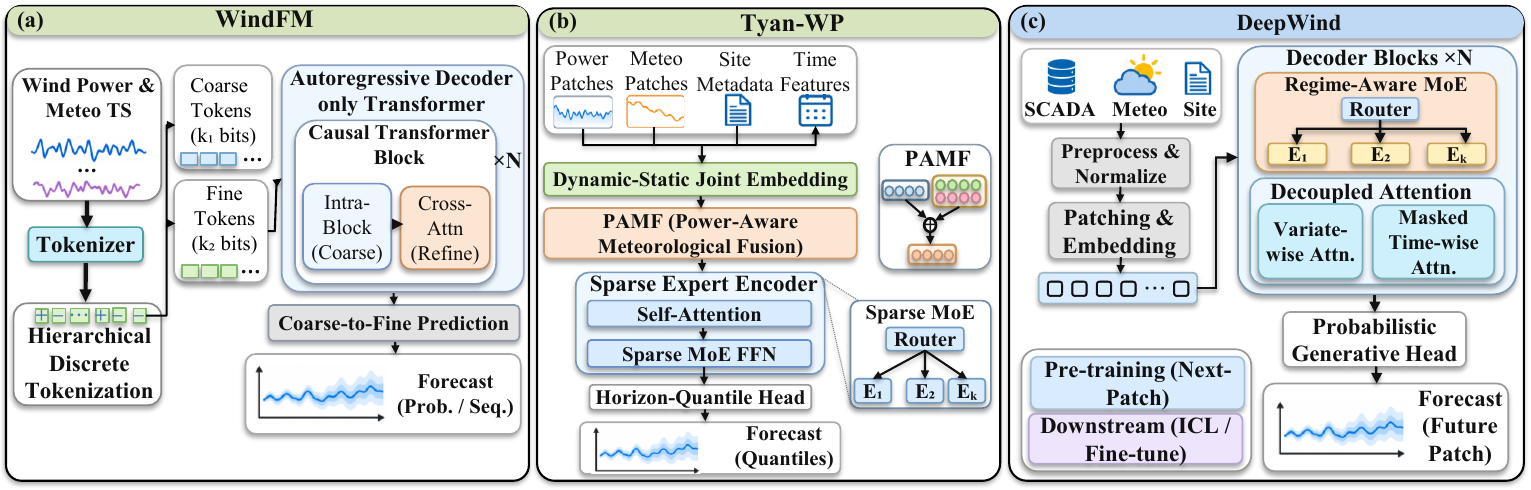}
\vspace{-6mm}
\caption{Architectures of wind-power FMs:
(a) WindFM with hierarchical discrete tokenization and autoregressive forecasting;
(b) Tyan-WP with meteorological fusion and sparse-expert encoding;
(c) DeepWind with decoupled attention and regime-aware MoE.
Based on \cite{windfm2025,tyanwp2026,deepwind2026}.}
\vspace{-2mm}
\label{fig:wind_fms}
\end{figure}

WindFM~\cite{windfm2025} adapts language-model-style autoregressive generation to multivariate wind-power and meteorological measurements. A Transformer autoencoder with binary spherical quantization (BSQ) converts continuous observations into hierarchical coarse and fine tokens, while Fourier-based temporal embeddings capture periodic variations. A decoder-only Transformer subsequently predicts these tokens autoregressively, with cross-attention conditioning fine-token generation on coarse-token predictions; the overall structure is shown in Fig.~\ref{fig:wind_fms}(a). Pretrained on approximately 150 billion time steps from over 126,000 WIND Toolkit sites, the 8.1M-parameter model achieved leading zero-shot deterministic and probabilistic forecasting results against the evaluated baselines. Its compact discrete representation enables efficient transfer, although reliance on simulated pretraining data limits evidence of robustness to real-world operational disturbances.

Tyan-WP~\cite{tyanwp2026} extends Transformer-based forecasting with wind-specific representations for zero-shot probabilistic prediction at newly commissioned sites. Historical power and meteorological measurements are independently patched and combined with calendar embeddings and static geographical attributes, including terrain and ecoregion. Its power-aware meteorological fusion (PAMF) module uses self-attention, cross-attention, and gating to extract meteorological information complementary to recent power dynamics. A sparse MoE encoder with RoPE captures heterogeneous operating patterns, while a horizon-quantile head directly predicts future power distributions (Fig.~\ref{fig:wind_fms}(b)). Pretrained on over 126,000 U.S. sites, Tyan-WP reduced MAE by 19.9\%, RMSE by 16.6\%, and CRPS by 22.2\% on 127 in-domain sites relative to the best general TSFM for each metric, with additional transfer demonstrated on six real U.K. turbines. Site-aware fusion improves cold-start forecasting, although transfer depends on the availability and consistency of meteorological and geographical metadata.

DeepWind~\cite{deepwind2026} further specializes decoder-only Transformers for heterogeneous wind regimes through time-aware patch embeddings of SCADA, meteorological, and site data. Its decoupled attention separates causal temporal dependencies from inter-variable interactions, incorporating RoPE/extrapolatable position embedding (xPOS) for temporal extrapolation and masked attention for unavailable covariates. A regime-aware sparse MoE replaces dense feed-forward layers to learn distinct operating patterns, while a quantile head and density-preserving expand–collapse decoding maintain probabilistic forecasts across multiple horizons as illustrated in Fig.~\ref{fig:wind_fms}(c). Pretrained on approximately 560 billion observations, DeepWind-Base reduced nMAE by 20.86\% on average relative to the best competing FM on WindBench. Few-shot adaptation of DeepWind-Small using LoRA, expert-router tuning, and output-head updates required fewer than 3\% trainable parameters and reported further accuracy gains. These mechanisms improve cross-site transfer and adaptation efficiency.

\begin{figure}[!t]
\centering
\includegraphics[width=0.6\columnwidth]{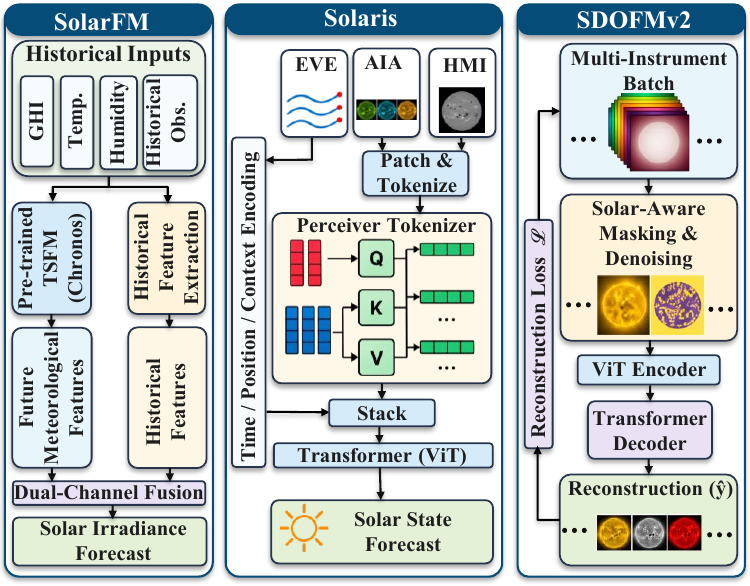}
\vspace{-3mm}
\caption{Architectures of solar-related FMs:
(a) SolarFM combines Chronos forecasting with dual-channel feature fusion \cite{shan2026solarfm};
(b) Solaris uses Perceiver-based tokenization and Transformer processing \cite{majid2024solaris};
(c) SDOFMv2 employs solar-aware masking and ViT-based reconstruction \cite{hong2026sdofmv2}.}
\vspace{-2mm}
\label{fig:solar_fms}
\end{figure}

\subsubsection{Solar Power, Weather, and Solar Physics}
\label{sec:solar}

SolarFM~\cite{shan2026solarfm} adapts the pretrained Chronos TSFM in Fig.~\ref{fig:solar_fms}(a) to multi-site solar irradiance forecasting using historical irradiance and meteorological measurements. Chronos independently generates probabilistic forecasts of weather variables through numerical tokenization and autoregressive modeling. A dual-branch spatiotemporal encoder then combines these future representations with historical observations using convolutional long short-term memory (LSTM), probabilistic aggregation, and tensor regression to preserve high-dimensional dependencies. Evaluated on eight Nevada sites, SolarFM reduced RMSE by 2.6--15.1\% relative to the compared baselines. This hybrid architecture transfers pretrained temporal knowledge to solar forecasting, although the complete framework requires downstream training and does not directly predict photovoltaic generation.

Weather FMs provide another route to energy-domain specialization. GraphCast~\cite{lam2023graphcast} employs multiscale graph message passing for autoregressive atmospheric prediction, while Aurora~\cite{bodnar2025aurora} uses a 3D Swin Transformer with Perceiver-based encoders and decoders to accommodate heterogeneous Earth-system variables. Extending this pretraining paradigm to utility operations, Bodnar et al.~\cite{bodnar2025weathergrid} fine-tuned a 1.5B-parameter Generative Forecasting Transformer (GFT) using Hydro-Qu\'ebec weather-station, wind-farm, and icing observations. Its encoder--Transformer--decoder architecture combines gridded weather inputs with a sparse, location-query decoder for asset level forecasts of temperature, precipitation, wind, and icing risk. The adapted model reduced temperature, precipitation, and wind-speed MAE by 15\%, 35\%, and 15\%, respectively, and achieved 0.72 average precision for day-ahead transmission line rime ice detection. This demonstrates utility-specific adaptation of atmospheric representations, although deployment depends on high-quality asset observations and operational validation.

Beyond terrestrial forecasting, Solaris~\cite{majid2024solaris} transfers Aurora-inspired spatiotemporal modeling to multi-wavelength solar imagery. Its Perceiver-based encoder aggregates patched observations through cross attention, while Fourier positional embeddings and a 3D Swin Transformer capture solar atmospheric evolution as shown in Fig.~\ref{fig:solar_fms}(b). Pretrained on Atmospheric Imaging Assembly (AIA) images from the Solar Dynamics Observatory (SDO), Solaris forecasts future solar states at 12-hour intervals and demonstrated improved transfer to a previously unseen wavelength through fine-tuning. However, evaluation covers only AIA imagery without integrated magnetic field observations.

SDOFMv2~\cite{hong2026sdofmv2} as demonstrated in Fig.~\ref{fig:solar_fms}(c) extends ViT-based masked autoencoding to joint solar imagery and magnetic field representation learning. Pretrained on over 500,000 AIA and Helioseismic and Magnetic Imager (HMI) observations, it introduces solar-disk-aware masking, region-weighted reconstruction losses, and denoising refinement to preserve physically relevant structures.

\begin{figure}[!t]
\centering
\includegraphics[width=0.6\columnwidth]{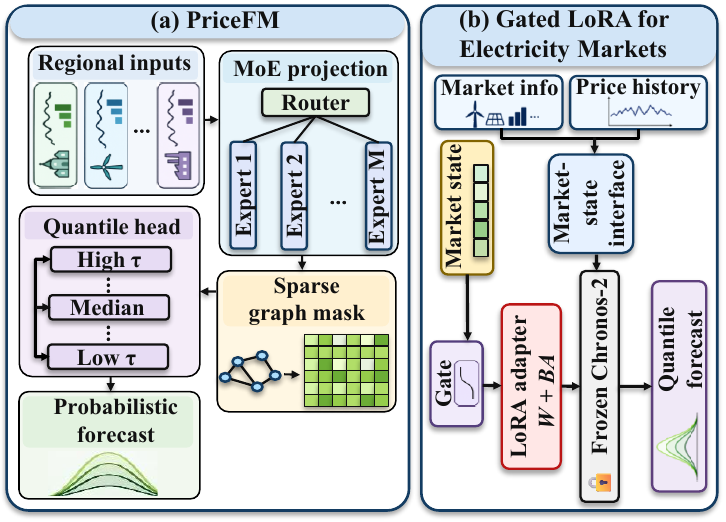}
\vspace{-3mm}
\caption{Electricity-market FMs:
(a) PriceFM with topology-guided MoE forecasting \cite{yu2025pricefm};
(b) market-state-gated LoRA adaptation of Chronos-2 \cite{fan2026gatedlora}.}
\vspace{-2mm}
\label{fig:pricefm_gatedlora}
\end{figure}

\subsubsection{Electricity Markets}
\label{sec:markets}

Market FMs use fundamentals, regional links, and operating states for volatile prices and cross-market transfer.

PriceFM~\cite{yu2025pricefm} introduces a domain pretrained probabilistic model for day-ahead price forecasting across 38 interconnected European regions. Historical prices and known future load, wind, and solar forecasts are projected into shared regional representations through a MoE layer. Unlike general TSFMs, its topology-guided sparse graph mask restricts information aggregation according to cross-border transmission connectivity, while a hierarchical quantile head predicts price distributions (Fig.~\ref{fig:pricefm_gatedlora}(a)). Pretraining across 24 countries yielded improved forecasting accuracy and cross region generalization against the evaluated baselines. The graph prior captures market connectivity but does not explicitly enforce transmission limits or market clearing constraints.

Rather than pretraining a market-specific backbone, Fan et al.~\cite{fan2026gatedlora} adapt Chronos-2 through a multi source market information interface and market state gated LoRA. Historical prices and known-future demand, reserve, generation-capacity, and intertie variables are provided to the frozen TSFM, while a source trained LoRA update is dynamically scaled according to reserve tightness, net load, renewable share, capacity margin, and price volatility (Fig.~\ref{fig:pricefm_gatedlora}(b)). Updating approximately 1\% of parameters without target-market training labels, the approach reduced average MAE and RMSE by 6.24\% and 7.99\%, respectively, against market-information-aware zero-shot Chronos-2 across four held-out markets. Its lightweight adaptation supports data-scarce markets.

For continuous intraday markets, OrderFusion~\cite{yu2026orderfusion} introduces a complementary, task-specific forecasting architecture that replaces aggregated price features with separate buy- and sell-side order sequences containing prices, volumes, and transaction times. Dual masking handles irregular trading histories, while iterative cross-attention captures interactions between market participants. A hierarchical quantile head produces non-crossing probabilistic forecasts. Evaluations across European markets with different liquidity levels demonstrated improvements over conventional baselines. Unlike pretrained market FMs, OrderFusion emphasizes learning representations of buy–sell interactions, with transferability across unseen markets remaining less established.

Independent assessments further clarify the benefits and limitations of market adaptation. Pan and Ezzat~\cite{pan2026epf} found that TSFM forecasting performance depends strongly on exogenous covariates, distribution shifts, and pretraining contamination, while combinations with domain-specific models can improve accuracy. Lettner et al.~\cite{lettner2026tradeoff} reported competitive probabilistic forecasts from adapted Moirai and ChronosX, although comparable specialized models offered lower computational costs. Lipiecki and Weron~\cite{lipiecki2026epf} demonstrated that statistical superiority does not necessarily translate into higher battery-arbitrage profits, particularly under different trading risk preferences. Therefore, market-specific representations can improve FM transferability, but forecast accuracy alone is insufficient to assess economic value and operational suitability.

\subsubsection{Storage, Outages, Dynamics, and Waveforms}
\label{sec:dynamics}

Energy-domain FMs extend representation learning and generation to battery behavior, outages, transient dynamics, and high-resolution waveforms.

LiPM~\cite{li2025lipm} adapts Transformer-based masked pretraining to irregular battery current and voltage measurements. Its dual-scale encoder combines timestamp-aware attention within fixed-duration patches with Transformer attention across patches. Mixed masked autoencoding reconstructs missing temporal segments and variables, while Coulombic Integration Regression (CIR) introduces charge conservation into pretraining. Trained on eight battery datasets without cycle labels, LiPM reduced average mean squared error by 39.2\% across 62 downstream tasks. Its physics-aware representations span battery conditions, but transfer to pack operation and grid storage control is unverified.

For resilience applications, OutageDiT~\cite{zhu2026outagedit} transfers diffusion-inspired Transformer generation to county-level outage trajectories. A condition encoder processes outage histories, weather, and calendar variables, while a shallow decoder uses conditional flow matching to generate seven-day outage scenarios at 15-minute resolution. Its carry-aware numerical encoding preserves integer outage counts, and cached conditioning reduces repeated computation. The model outperformed competing TSFMs in forecasts and scenarios and transferred to unseen regions, although extreme-event uncertainty is poorly calibrated.

LASS-ODE-Power~\cite{li2026lass} transfers pretrained dynamical representations to power-system trajectory prediction. Uni-TSA~\cite{shen2025unitsa} adapts pretrained language representations to post-fault rotor-angle and speed trajectories, while LLaTSA~\cite{shen2026llatsa} extends this approach through language--time-series alignment and state-variable coupling. Their architectures and transfer capabilities are examined in Section~\ref{sec:stability}.

At waveform resolution, Tong et al.~\cite{tong2025waveform} replace language-oriented representations with a causal innovation representation model based on Wiener--Kallianpur--Rosenblatt theory. A pretrained encoder transforms synchronized voltage and current waveforms into innovation sequences, supporting sequential anomaly detection, overcurrent protection, and adaptive data compression. The reported experiments demonstrate faster and more accurate fault detection. Ehsani et al.~\cite{ehsani2025inr} adapt implicit neural representations from computer vision to continuous electrical waveforms using sinusoidal multilayer perceptrons. Shared representations capture correlated three-phase and synchronized measurements, achieving approximately 4--6$\times$ compression while preserving transient and oscillatory features. These compact signal representations offer a potential foundation for waveform FMs, although reusable pretraining and transfer across operating conditions have not yet been established.

\begin{figure}[!t]
\centering
\includegraphics[width=1\columnwidth]{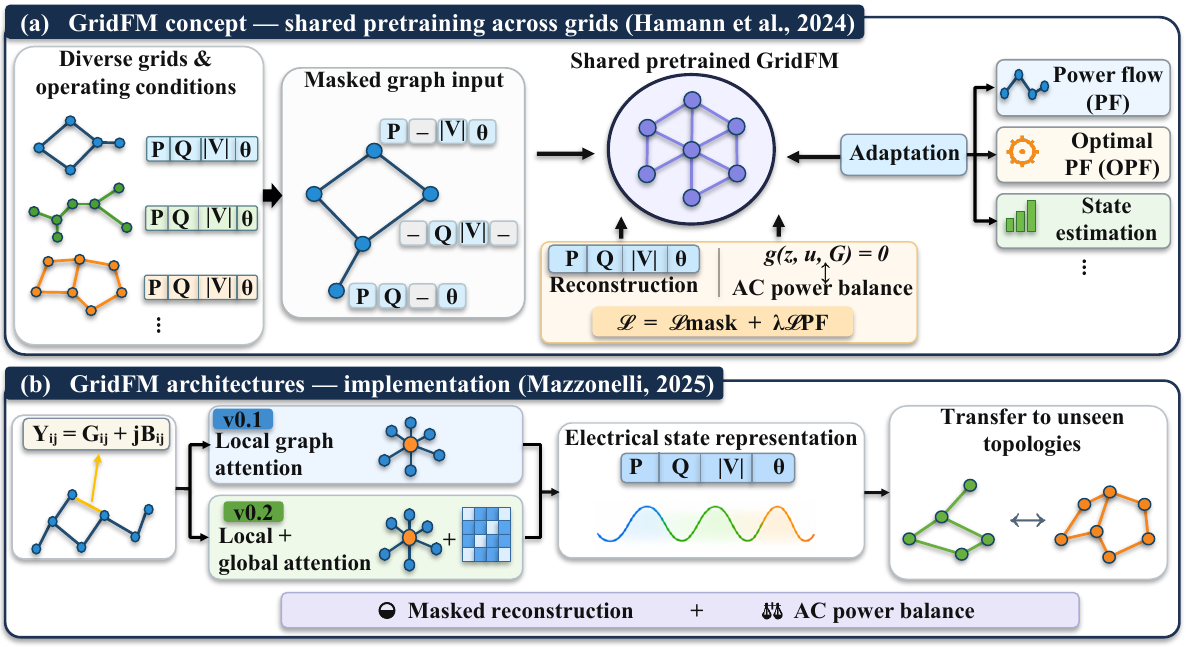}
\vspace{-6mm}
\caption{Evolution of grid-native FMs:
(a) GridFM concept with shared pretraining across electrical networks and downstream adaptation;
(b) GridFMv0.1 and GridFMv0.2 using local message passing and global attention for topology transfer.
Based on \cite{hamann2024foundation,mazzonelli2025gridfm}.}
\vspace{-2mm}
\label{fig:gridfm_concept}
\end{figure}

\subsection{Grid-Native FMs}
\label{sec:opf}

Grid-native FMs extend general graph representation learning and Transformer architectures by incorporating electrical connectivity, network parameters, and operating constraints. Unlike energy-domain FMs that primarily model temporal patterns, these models learn transferable representations across network configurations for PF, OPF, state estimation, and related grid applications.

Hamann et al.~\cite{hamann2024foundation} established an early framework for grid-native FMs, proposing pretraining across diverse network topologies, operating conditions, and grid measurements. Their roadmap connects synthetic power-system data generation, self-supervised graph representation learning, and downstream adaptation to multiple grid tasks, as illustrated in Fig. \ref{fig:gridfm_concept}(a). This work primarily defines the grid FM paradigm rather than demonstrating a fully validated pretrained backbone.

Building on masked autoencoding and graph Transformers, Mazzonelli~\cite{mazzonelli2025gridfm} developed GridFM variants that reconstruct masked bus states, including active and reactive power, voltage magnitude, and phase angle. GridFMv0.2 combines local graph message passing with global attention to represent both neighboring electrical interactions and longer-range dependencies. An alternating-current (AC) power-balance loss introduces physical information during pretraining, as shown in Fig.~\ref{fig:gridfm_concept}(b). Evaluations under load and topology perturbations demonstrated the potential for reusable steady-state representations, although reconstruction accuracy does not guarantee AC feasibility.

Supporting resources have also emerged to enable broader grid pretraining. GridFM-datakit~\cite{puech2025gridfmdatakit} generates PF and OPF samples across diverse operating conditions and network configurations, while OpenGridFM~\cite{lfenergy2026opengridfm} provides a collaborative development framework. Public-data reconstruction pipelines further expand the availability of realistic test networks~\cite{britto2026opendata}. These resources support FM development but should be distinguished from pretrained models.

\begin{figure}[!t]
\centering
\includegraphics[width=1\columnwidth]{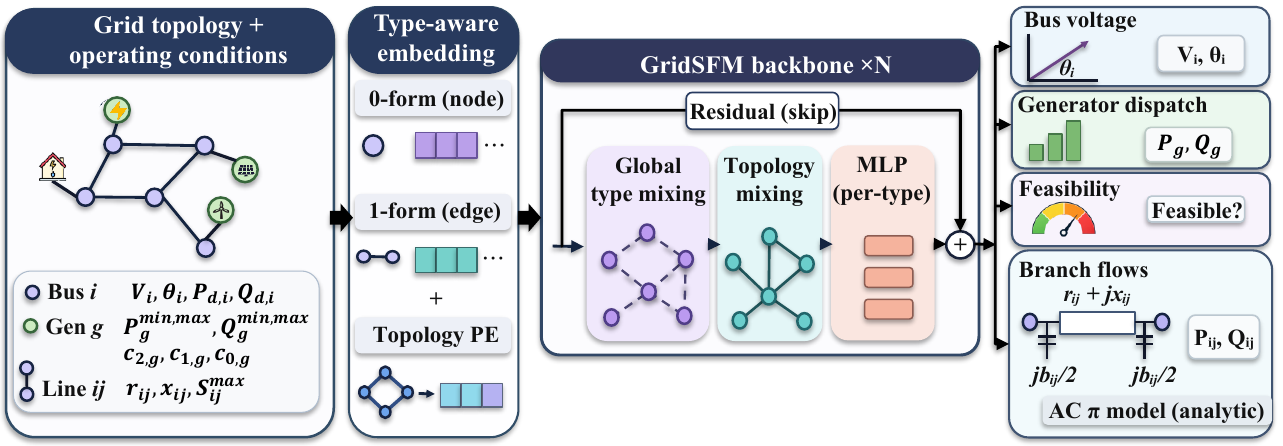}
\vspace{-6mm}
\caption{GridSFM: heterogeneous graph encoding, topological diffusion, and multi-output AC-OPF prediction \cite{yang2026gridsfm}.}
\vspace{-2mm}
\label{fig:gridsfm}
\end{figure}

GridSFM~\cite{yang2026gridsfm} extends heterogeneous graph Transformers to topology-transferable AC-OPF. Bus and branch attributes are represented through type-aware embeddings and learned positional encodings, followed by heterogeneous attention and topological diffusion. Separate heads estimate electrical states, dispatch decisions, and feasibility, as depicted in Fig.~\ref{fig:gridsfm}. Pretrained on more than half a million scenarios from approximately 200 base networks, its 15M and 100M parameter variants support unseen grid configurations. The model achieved a 1.66$\times$ geometric-mean OPF warm-start speedup across 54 networks. Subsequent work introduced elastic OPF training and adaptation with limited target-grid samples~\cite{bhan2026gridsfm}. Despite improved transfer and computational efficiency, predicted feasibility requires verification.

GENCO~\cite{puech2026genco} advances this paradigm toward a shared neural solver for PF, OPF, and state estimation. Its geometric graph representations are pretrained across multiple grids and adapted to different steady-state tasks, combining learned predictions with corrective optimization. Reported speedups reached about 30$\times$ for PF and 85$\times$ for OPF, with SCADA validation on a 1,200-bus Hydro-Qu\'ebec network. 

Complementary studies examine how architectural design and training objectives influence grid transfer. LUMINA~\cite{li2026luminafm} investigates transferable AC-OPF architectures and physics-aware learning objectives, while LUMINA-Bench~\cite{jin2026lumina} provides evaluation settings across seen and unseen topologies. Using HydraGNN, Pasini et al.~\cite{lupopasini2026hydragnn} pretrained heterogeneous GNNs on approximately three million grid graphs, finding that compact models with 1.6--1.7M parameters achieved the lowest prediction errors among the evaluated architectures. Huang et al.~\cite{huang2026unifiedgrid} instead developed fixed-dimensional node, branch, and global representations, demonstrating frozen encoder transfer from smaller networks to systems containing up to 70,000 buses. These studies illustrate transfer without establishing universal feasibility.

Grid-specific adaptations also extend beyond transmission OPF. Mycelium~\cite{wei2026mycelium} employs heterogeneous feeder graphs and structure-aware communication links to support transfer across distribution networks, outperforming specialized baselines on most reported metrics. For security screening, Alc\'antara and Chatzivasileiadis~\cite{alcantara2026trust} combine GridFM predictions with conformal calibration to identify critical contingency violations. Related learning-and-repair and self-certifying proxies~\cite{chen2024e2elr,klamkin2025selfcertifying} demonstrate how optimization and feasibility verification can complement neural predictions, although these methods are not necessarily pretrained FMs.

Grid-native FMs extend general sequence and graph learning by representing electrical connectivity, sharing parameters across network configurations, and incorporating power-system objectives into pretraining and adaptation. Their main limitation is the gap between accurate predictions and guaranteed feasible operation.

\begin{table*}[!tp]\centering\scriptsize
\caption{Stability, Protection, Restoration, and Control
Tasks: Decision Context, Baselines Before FMs, and
FM-Era Work Found (evidence levels follow Section~\ref{sec:transfer_evidence}.
``None found'' indicates that no corresponding FM-based
study was identified among the reviewed studies).}
\vspace{-2mm}
\label{tab:stabprot}
\begin{tabularx}{\textwidth}{|P{2.2cm}|P{4cm}|P{4.3cm}|Y|}
\hline \textbf{Task} & \textbf{Decision context} & \textbf{Baselines before FMs} & \textbf{FM-era work found}\\\hline
Transient (rotor-angle) stability & Seconds after a large disturbance; faster than time-domain simulation for many contingencies & Physics-informed neural networks (PINNs), graph classifiers, graph operator networks \cite{stiasny2021pinntsa,chen2022tsagnn,sun2022deepgraphonet} & LASS-ODE-Power (C), Uni-TSA (B-S) and LLaTSA (B-S) predict post-fault trajectories without explicit electrical-topology encoding. \cite{li2026lass,shen2025unitsa,shen2026llatsa}\\\hline
Dynamic security assessment & Before operation; many credible contingencies, one classifier each & XGBoost, MLP, and a published multi-label model \cite{arowolo2026tfmdsa} & TabPFN classifies by ICL on the IEEE 68-bus system (B-S) \cite{arowolo2026tfmdsa}\\\hline
Small-signal stability & Oscillatory modes around an operating point & Eigenvalue analysis \cite{henriquez2022gfmsmallsignal}; PINN for multi-inverter impedance models \cite{chen2026pinnsss} & None found\\\hline
Frequency stability & Seconds to minutes; rate of change of frequency (RoCoF) and nadir & Neural RoCoF predictor in unit commitment \cite{tuo2022rocof} & Droop-aware GridFM adds droop features to PF; not frequency dynamics (C) \cite{sanjani2026droopfm}\\\hline
Voltage stability & Seconds to minutes; loadability margin & Power-flow-based margin analysis (no learned baseline cited) & None found\\\hline
Converter-driven stability & Milliseconds to seconds; electromagnetic transient (EMT) detail & EMT simulation; eigenvalue analysis \cite{henriquez2022gfmsmallsignal} & Inverter-driven systems in LASS-ODE-Power pretraining (C); no EMT-level FM found\\\hline
Fault detection, classification, location & Within cycles; dependability and security & Deep-learning classifiers; graph networks \cite{shukla2024dlfault,nguyen2022strgnn} & Synchro-waveform FM with innovation-based tests; waveform compression \cite{tong2025waveform,ehsani2025inr}; not graded\\\hline
Cyberattack versus fault at a relay & Within the relay decision window & Machine-learning and deep-learning detectors, compared in \cite{saber2026llmrelay} & Fine-tuned compact language models on textualized relay currents (C) \cite{saber2026llmrelay}\\\hline
Settings coordination & Offline planning; adaptive variants & Rule-based and adaptive coordination & None found\\\hline
Restoration sequencing & Hours; stepwise load pickup within frequency and voltage limits & Optimization \cite{li2019misocp}; rule-based planning; graph and deep reinforcement learning \cite{zhao2022graphrl} & None found for energization planning; an agentic LLM restores PMU observability, comparable to MILP (not graded) \cite{arka2026pmurestore}\\\hline
Closed-loop control & Seconds; hard constraints and safe exploration & OPF-based control; safe reinforcement learning \cite{yu2025saferl} & None for pretrained FMs on transmission control; LLM agents benchmarked on building demand response \cite{wang2026drbench}\\\hline
\end{tabularx}\end{table*}

\subsection{Stability and Dynamics}
\label{sec:stability}

Power-system stability encompasses rotor-angle, frequency, voltage, converter-driven, and resonance phenomena, each requiring different dynamic representations and assessment criteria. Unlike steady-state applications, stability analysis must capture disturbance responses, operating conditions, and interactions across multiple time scales. FMs offer an alternative to separately trained predictors by transferring pretrained representations across contingencies and systems. Table~\ref{tab:stabprot} summarizes their coverage of stability and related operational applications.

For transient dynamics, LASS-ODE-Power~\cite{li2026lass} transfers general dynamical representations learned from more than 40\,GB of ordinary differential equation (ODE) and differential-algebraic equation (DAE) trajectories to power-system simulations. Its parallel temporal architecture supports prediction from short measurement histories, while a mixture of LoRA adapters specializes the pretrained backbone to heterogeneous dynamic regimes. Using approximately 1\,GB of power-system data for adaptation, the model improved trajectory accuracy over the evaluated general TSFMs and supported zero-shot prediction across operating scenarios. However, its learned representations do not explicitly encode network topology or guarantee dynamic feasibility.

Uni-TSA~\cite{shen2025unitsa} instead adapts a pretrained GPT-style decoder to post-fault trajectories through channel-independent normalization, temporal patching, and selective fine-tuning. Teacher forcing and scheduled sampling improve autoregressive prediction over extended horizons. Trained on the New England 39-bus system, it generalized to unseen faults and achieved competitive performance on the Iceland 189-bus system using only 5\% of the target-system training set. Building on this approach, LLaTSA~\cite{shen2026llatsa} introduces structured textual descriptions of operating conditions and disturbances, cross-attention alignment between numerical patches and stability vocabulary, and a sparse MoE decoder with state-variable coupling. Rollout training further supports long-horizon prediction. These adaptations improve transfer across heterogeneous systems, although neither model explicitly learns electrical connectivity or provides certified stability margins.

Moving from post-fault trajectories to pre-fault dynamic security assessment, Arowolo et al.~\cite{arowolo2026tfmdsa} apply the pretrained TabPFN FM to contingency classification through ICL. Operating measurements and contingency descriptors form tabular inputs, while electrical distance coordinates introduce network-related information without modifying the pretrained Transformer. On the IEEE 68-bus system, a single model achieved approximately 90\% macro F1 with 120 labeled examples per contingency, without parameter updates. Modified electrical distance features also improved adaptation to unseen contingencies using limited examples, although generalization remained sensitive to contingency representation and the available demonstrations.

Grid-native specialization is explored by Sanjani and Zhang~\cite{sanjani2026droopfm}, who extend the masked-reconstruction GridFM with active/reactive droop gains and frequency/voltage deadband parameters as bus features. A smooth approximation represents deadband behavior while maintaining differentiability during data generation. The pretrained graph Transformer is subsequently adapted to control-aware power-flow prediction, achieving $R^2\simeq0.99$ for active generation on the IEEE 24-bus system and demonstrating scalability to 300 buses. Despite incorporating inverter control characteristics, this remains a steady-state surrogate rather than a model of frequency or converter dynamics.

These studies demonstrate increasing specialization from general dynamical and language representations toward contingency-aware and control-aware grid models. Nevertheless, the surveyed FMs primarily address trajectory prediction and transient security classification. Explicit FM pretraining for small-signal modal analysis, voltage stability margins, and electromagnetic transient behavior remains largely unexplored. Future grid-native stability FMs must combine transferable temporal representations with electrical topology, physical constraints, and multiple simulation fidelities. Operational assessment also requires validation on unseen networks and disturbances, especially near stability boundaries, where errors can miss instability.

\subsection{Protection and Fault Analysis}
\label{sec:protection}

Power-system protection requires rapid and dependable fault detection while maintaining security against non-fault disturbances. The increasing penetration of inverter-based resources complicates these decisions because fault currents depend on converter controls and operating conditions. Although conventional protection relies on predefined electrical criteria, FMs offer transferable representations learned from measurement data, potentially reducing reliance on labeled faults.

Tong et al.~\cite{tong2025waveform} causal encoder and decoder are pretrained to extract statistical innovations from high-resolution measurements, providing reusable features for anomaly detection, overcurrent protection, and waveform compression. Sequential statistical tests applied to these representations improve fault detection accuracy and speed in the reported experiments. Unlike conventional signal-specific predictors, the framework separates general waveform representation learning from downstream protection tasks. However, its validation remains limited to the studied scenarios, without demonstrating transfer across protection devices or network configurations.

A complementary approach transfers pretrained language models to relay measurements. Saber et al.~\cite{saber2026llmrelay} serialize multivariate current measurements into textual sequences and fine-tune DistilBERT and GPT-2 models, including a LoRA-based variant, to distinguish cyberattacks on transformer differential relays from genuine faults. DistilBERT achieved up to 97.62\% attack detection with 100\% fault classification accuracy in the reported tests. The study also evaluates measurement noise, synchronization attacks, and false-data injection, with inference below 6\,ms on a commercial computer. This demonstrates the feasibility of adapting general language representations to protection measurements, although evaluation is limited to one relay application and does not establish cross-device transfer or real-time tripping reliability.

These studies represent two directions in protection-oriented FMs: learning grid-specific waveform representations and adapting general pretrained models to relay data. However, FM applications to distance protection, fault localization, and coordinated relay settings remain largely unexplored. Practical deployment requires validation across unseen faults, devices, and network conditions, with explicit reporting of dependability, security, detection latency, and hardware performance. Until these requirements are demonstrated, FMs better support fault diagnosis and event discrimination than replace deterministic protection.

\subsection{Restoration and Real-Time Control}
\label{sec:restoration}

Power-system restoration and real-time control require sequential decisions under network, generation, voltage, and frequency constraints. While conventional optimization and specialized learning methods address these tasks, FMs introduce transferable reasoning and tool orchestration capabilities for coordinating engineering workflows. Current developments primarily adapt general LLMs into power-system agents rather than learning grid control policies through domain pretraining.

For restoration, Arka et al.~\cite{arka2026pmurestore} propose an LLM-based agent that coordinates validated tools for post-disaster PMU restoration. The framework integrates rolling-horizon mixed-integer linear programming (MILP), observability assessment, state updates, and human approval through a traceable tool-calling workflow. Evaluations on IEEE 30-bus and 57-bus systems demonstrate observability recovery comparable to optimization, while enabling operator interaction and explanations grounded in tool outputs. However, the framework restores measurement observability rather than performing black-start sequencing or network energization.

The transition toward FM-enabled operational control is further illustrated by PowerAgent, GridMind, and X-GridAgent. Zhang and Xie~\cite{zhang2025poweragent} introduce PowerAgent as a conceptual framework combining FMs, standardized tool interfaces, and structured engineering workflows for operator assistance. GridMind~\cite{jin2025gridmind} implements specialized LLM agents for AC-OPF and contingency analysis, using shared context and deterministic solver calls to preserve numerical accuracy. Extending this approach, X-GridAgent~\cite{wen2025xgridagent} introduces hierarchical planning, coordination, and execution layers, supported by MCP interfaces, schema-adaptive RAG, and human-guided prompt refinement. These architectures transfer general LLM capabilities to grid-specific analytical workflows, but their numerical decisions remain dependent on external engineering tools rather than learned physical representations.

For direct control, DRBench~\cite{wang2026drbench} compares LLM agents with model predictive control and reinforcement learning for coordinated building demand response. Under matched simulated conditions, the evaluated reinforcement learning controllers outperform online LLM agents in operating cost and peak reduction, while LLM inference is substantially slower. These findings distinguish the usefulness of FMs for supervisory reasoning from their suitability for time-critical control.

Recent FM applications increasingly integrate engineering tools for operational decision support rather than relying solely on conversational assistance. However, the reviewed studies do not establish a pretrained FM capable of autonomous transmission-level restoration or closed-loop voltage and frequency control. Future grid-native FMs must integrate topology, operating constraints, and dynamic system representations, with validation against optimization and specialized controllers. Operational evaluation should prioritize feasibility, constraint violations, response latency, transfer across networks, and verified fallback mechanisms.

\begin{figure}[!t]
\centering
\includegraphics[width=1\columnwidth]{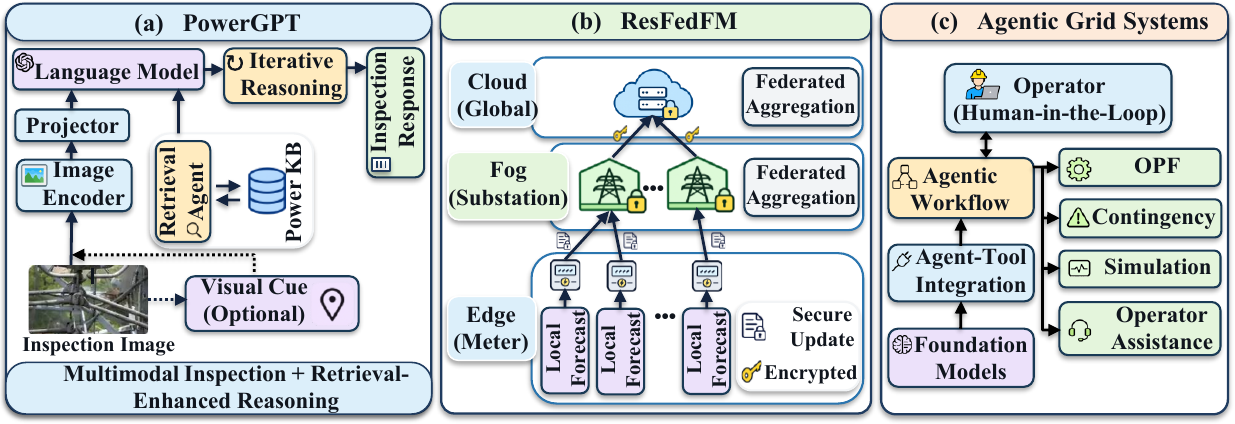}
\vspace{-6mm}
\caption{FM-enabled grid systems:
(a) PowerGPT for multimodal inspection and retrieval \cite{zhong2026powergpt};
(b) ResFedFM for secure federated load forecasting \cite{hasan2025resfedfm};
(c) agentic grid systems integrating FMs with engineering tools \cite{zhang2025poweragent}.}
\vspace{-2mm}
\label{fig:fm_enabled}
\end{figure}

\subsection{FM-Enabled Grid Systems}
\label{sec:enabled}

Beyond grid-specific numerical modeling, FMs are increasingly integrated into inspection, distributed forecasting, and engineering workflows. These systems adapt general language and multimodal models through domain data, federated learning, and tool integration, extending their capabilities without necessarily encoding electrical physics.

\textbf{Multimodal inspection:}
PowerGPT~\cite{zhong2026powergpt} adapts the LLaVA architecture to power equipment inspection using a Vicuna-7B language backbone, visual token projection, and adaptive coordinate prompts selected by ResNet-18. Retrieval and iterative refinement agents further support domain knowledge and spatial localization, as illustrated in Fig.~\ref{fig:fm_enabled}(a). Trained on approximately 200,000 inspection images and 800,000 instruction--answer pairs, PowerGPT outperforms LLaVA and InternVL2.5 across five tasks in PowerBENCH, covering 70 safety scenarios. Its contribution is the transfer of general vision-language representations to specialized inspection tasks.

\textbf{Federated FMs:}
ResFedFM~\cite{hasan2025resfedfm} combines LSTM sequence modeling with Transformer-based language representations for distributed load forecasting. Its edge, fog, and cloud architecture aggregates smart-meter and substation forecasts using Advanced Encryption Standard encryption and hash-based message authentication codes with a hierarchical key mechanism. Fig. ~\ref{fig:fm_enabled}(b) illustrates this distributed framework. The model reports improved forecasting performance against seven baselines while reducing the need to centralize raw measurements. Extending this direction, Hosseinalipour et al.~\cite{hosseinalipour2025fedfm} propose a framework for multimodal, multitask federated FMs across utilities, emphasizing distributed adaptation, heterogeneous modalities, and communication efficiency. However, federated training and encrypted communication alone do not guarantee privacy against leakage or malicious participants.

\textbf{Agentic grid systems:}
PowerAgent~\cite{zhang2025poweragent} introduces a layered framework connecting general FMs to power-system applications through the MCP and agentic workflows. As shown in Fig.~\ref{fig:fm_enabled}(c), the FM handles task interpretation and orchestration while specialized engineering tools provide numerical solutions. GridMind~\cite{jin2025gridmind} applies this concept to AC-OPF and contingency analysis using coordinated LLM agents, structured memory, and solver validation. X-GridAgent~\cite{wen2025xgridagent} extends the architecture with hierarchical planning, coordination, and execution, supported by schema-adaptive retrieval and prompt refinement. PowerMCP~\cite{powermcp2025} further enables interoperability with established power-system simulation software through standardized tool interfaces.

Recent developments also include generative agents for electricity customer behavior~\cite{chen2025behavioral}. Evaluation is progressing toward executable benchmarks: the Power Systems Agent Benchmark covers 41 task families across eight engineering domains~\cite{trashchenkov2026psab}, while PowerAgentBench-SS examines steady-state analytical workflows~\cite{mylonas2026poweragentbench}. Nevertheless, complex interconnection studies remain challenging~\cite{tsybina2026agenticgaps}, and successful tool execution does not independently demonstrate physical correctness. Unlike grid-native FMs, FMESs derive their physical consistency primarily from external tools rather than learned grid representations. Their reliable deployment therefore requires validated tool execution, robust context management, uncertainty assessment, and human oversight.

\section{Comparative Analysis}\label{sec:compare}

This paper reveals substantial differences in how FMs are adapted to power systems, the capabilities they acquire, and the evidence supporting their transferability. This section synthesizes these findings across architectures, applications, evaluation protocols, computational requirements, and operational reliability. Since the surveyed studies use different datasets, tasks, and baselines, their reported results are interpreted within their experimental settings rather than ranked directly.

\subsection{Comparative Analysis of FM Architectures and Adaptation Strategies}

The five FM categories differ primarily in where power-system knowledge enters the model. General language and multimodal FMs rely on prompting, numerical serialization, retrieval, and external tools, providing flexible task interfaces without learning electrical representations. General TSFMs transfer autoregressive decoding, masked reconstruction, and temporal attention to numerical measurements, enabling forecasting and representation learning but generally omitting electrical connectivity. Energy-domain FMs introduce specialized pretraining data, covariates, tokenization, and learning objectives, while grid-native FMs additionally represent network components and their physical relationships. FMESs complement these approaches through multimodal integration, federated learning, and solver-connected workflows.

The surveyed architectures demonstrate that domain specialization occurs at different stages of the FM pipeline. WindFM~\cite{windfm2025} introduces learned discrete tokens for wind measurements, whereas PowerPM~\cite{powerpm2024} combines masked temporal modeling with hierarchical graph representations. PriceFM~\cite{yu2025pricefm} constrains regional information exchange through a transmission-guided attention mask, while GridSFM~\cite{yang2026gridsfm} employs heterogeneous graph representations and topological diffusion. Physical information is incorporated through specialized objectives or modules in LiPM and NYISO GridFM~\cite{li2025lipm,sayghe2026gridfm}. These modifications add domain knowledge, but structural awareness and physics-informed training do not independently guarantee feasible predictions.

An alternative direction retains pretrained representations through parameter-efficient adaptation. Gated LoRA specializes Chronos-2 using market conditions~\cite{fan2026gatedlora}, DeepWind adapts sparse temporal representations with limited parameter updates~\cite{deepwind2026}, and pretrained HydraGNN representations support partial fine-tuning~\cite{lupopasini2026hydragnn}. Power-system specialization can therefore be achieved without full backbone retraining. However, the relative contributions of pretraining data, architecture, and adaptation remain difficult to isolate because controlled comparisons across these factors are limited.

\subsection{Comparative Performance Across Power-System Applications}

Table~\ref{tab:problems} summarizes the main applications and reported results. The strongest concentration of dedicated FM development is found in electricity forecasting and steady-state grid analysis, although their benefits arise from different forms of transfer.

In wind forecasting, WindFM, Tyan-WP, and DeepWind demonstrate the value of specialized tokenization, site metadata, and sparse expert architectures for transfer across locations and operating regimes~\cite{windfm2025,tyanwp2026,deepwind2026}. Electricity-consumption models emphasize reusable representations across tasks, as demonstrated by PowerPM, whereas market FMs introduce regional connectivity or market-aware adapters to improve forecasting across regions~\cite{powerpm2024,yu2025pricefm,fan2026gatedlora}. These results support energy-domain pretraining when local data are limited, but do not establish consistent superiority over well-trained local models.

Grid-native FMs address a different transfer problem: learning representations that remain applicable when electrical networks change. GridSFM demonstrates cross-topology OPF warm starting, while GENCO shares representations across PF, OPF, and state estimation~\cite{yang2026gridsfm,puech2026genco}. LUMINA and HydraGNN further investigate architectural and training choices for network-based prediction~\cite{jin2026lumina,lupopasini2026hydragnn}. Despite encouraging accuracy and computational results, most evaluations use simulation, and outputs require feasibility checks.

Dynamic FMs such as Uni-TSA, LLaTSA, and LASS-ODE-Power extend pretrained temporal representations to disturbance trajectories~\cite{shen2025unitsa,shen2026llatsa,li2026lass}. Their reported transfer across faults or systems demonstrates potential for reusable dynamic prediction, although explicit electrical topology, stability certification, and validation with recorded operating disturbances remain limited. Protection and agentic models have narrower evidence, mainly for event classification, engineering analysis, and operator assistance rather than autonomous protection or control.

These comparisons suggest that FM advantages are most evident when reusable representations reduce adaptation requirements across datasets, tasks, or networks. Nevertheless, forecasting accuracy, numerical solver performance, classification quality, and operational value measure different capabilities and are not interchangeable evidence.

\subsection{Transferability and Strength of Evaluation Evidence}
\label{sec:transfer_evidence}

A defining characteristic of FMs is their ability to transfer learned representations across tasks, datasets, or operating environments with limited adaptation. Consequently, high accuracy on a single system does not necessarily demonstrate reusable pretraining, and results from different papers cannot be directly ranked. 

To assess the reported FM results, this survey introduces an evidence grading framework that evaluates whether pretrained models demonstrate meaningful transfer beyond their original training settings. The assessment considers three aspects: generalization to unseen sites, markets, networks, or operating conditions; comparison against independent published baselines, including specialized non-FM methods where applicable; and validation using real measurements or simulated data. These aspects determine the assigned evidence level, ranked from A (strongest) to D (weakest). Level~A requires field or shadow-mode validation with measurable operational outcomes. Level~B requires both held-out transfer and appropriate baseline comparisons and is further ranked as B-R, B-1, and B-S, representing multiple independent real test units, one real test unit, and simulation-only evaluation, respectively. Level~C indicates that transfer evaluation or suitable baseline comparisons are missing or insufficiently documented, while level~D applies to conceptual frameworks without demonstrated transfer. Simulation-based evaluation is accepted for tasks such as PF, OPF, and dynamic simulation, but is distinguished from real-data validation. These levels characterize the strength of published evidence rather than model accuracy or operational readiness; code and model availability are recorded separately to assess reproducibility.

\begin{figure}[!t]
\centering
\includegraphics[width=0.7\columnwidth]{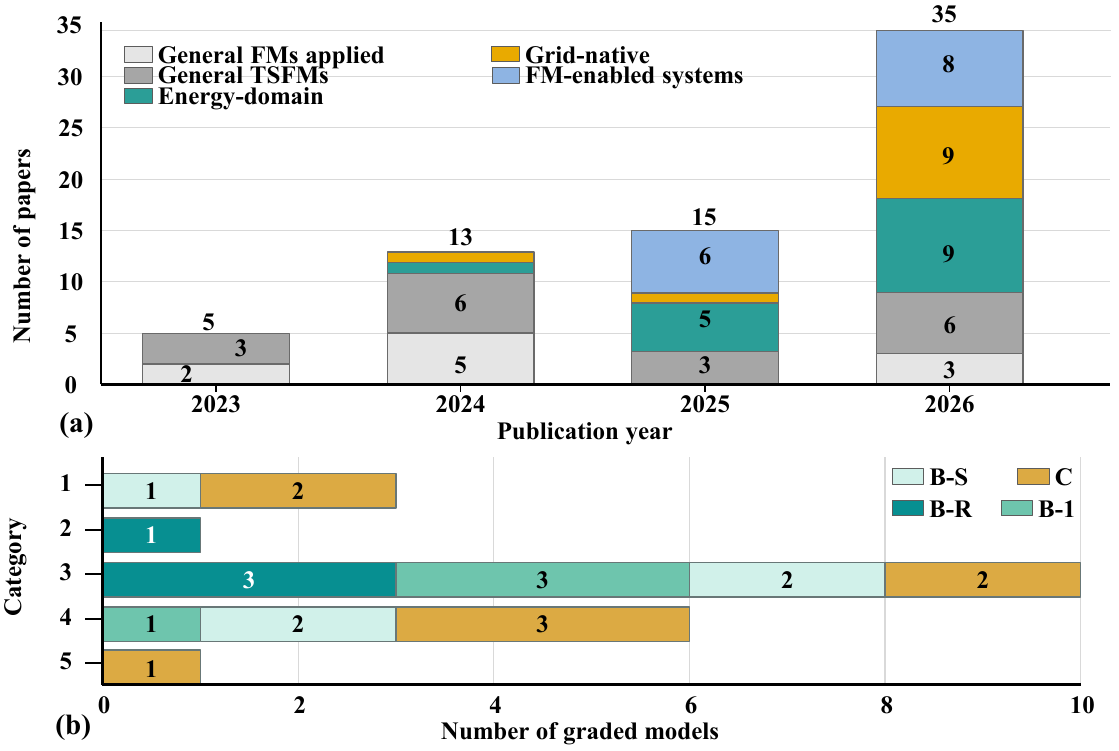}
\vspace{-3mm}
\caption{Overview of the surveyed literature:
(a) distribution of reviewed studies by publication year and FM category;
(b) evidence levels of the 21 graded models.}
\vspace{-2mm}
\label{fig:corpus}
\end{figure}

These criteria are applied to 21 representative models in Table~\ref{tab:scorecard}, which summarizes their transfer settings, comparison baselines, real-data validation, and assigned evidence levels. The assessment distinguishes transfer to unseen sites, markets, or network topologies from evaluation on new samples of the same system. The assigned levels reflect the strength of the reported evidence, with incomplete or ambiguous evaluations receiving the lower applicable grade. Fig. ~\ref{fig:corpus} complements the model-level assessment by showing the distribution of reviewed studies across publication years and FM categories, together with the evidence levels assigned to the 21 graded models.
\begin{table*}[!t]
\centering
\scriptsize
\setlength{\tabcolsep}{3pt}
\renewcommand{\arraystretch}{1.08}
\caption{Comparative assessment of transferability and evaluation evidence for 21 representative FM approaches in power systems}
\vspace{-2mm}
\label{tab:scorecard}
\begin{tabularx}{\textwidth}{
|P{2.9cm}|P{0.4cm}|Y|Y|P{1.25cm}|P{0.45cm}|}
\hline
\textbf{Model} &
\textbf{Cat.} &
\textbf{Held-out transfer evaluation} &
\textbf{Comparison baselines} &
\textbf{Real test units} &
\textbf{Lvl.}\\
\hline

WindFM~\cite{windfm2025} & 3 &
Unseen wind sites; Inner Mongolia dataset &
Chronos, Moirai, TimesFM, MOMENT, PatchTST &
1 dataset & B-1\\\hline

DeepWind~\cite{deepwind2026} & 3 &
Eight WindBench datasets without pretraining overlap &
Competing FMs and supervised forecasting models &
4 SCADA datasets & B-R\\\hline

Tyan-WP~\cite{tyanwp2026} & 3 &
Unseen simulated sites and Kelmarsh wind farm &
Supervised forecasting models and TSFMs &
1 farm & B-1\\\hline

PowerPM~\cite{powerpm2024} & 3 &
Transfer from private data to four public independent system operator datasets &
PatchTST, DLinear, TimesNet, GPT4TS, Time-LLM &
4 datasets & B-R\\\hline

PriceFM~\cite{yu2025pricefm} & 3 &
Leave-one-region-out electricity-price forecasting &
Statistical, Transformer, and TSFM forecasting baselines &
38 regions & B-R\\\hline

Gated LoRA~\cite{fan2026gatedlora} & 2 &
Leave-one-market-out electricity-price forecasting &
XGBoost, LightGBM, Autoformer, iTransformer, Chronos variants &
4 markets & B-R\\\hline

OutageDiT~\cite{zhu2026outagedit} & 3 &
Held-out Michigan and later temporal evaluation &
DeepAR, TFT, CSDI, fine-tuned Chronos &
1 region & B-1\\\hline

Uni-TSA~\cite{shen2025unitsa} & 3 &
Unseen faults; transfer to Iceland 189-bus system &
DNR, LSTM, encoder-only Transformer &
0 (sim.) & B-S\\\hline

LLaTSA~\cite{shen2026llatsa} & 3 &
Held-out power systems and disturbance scenarios &
LSTM, Chronos, Timer, Uni-TSA &
0 (sim.) & B-S\\\hline

LASS-ODE-Power~\cite{li2026lass} & 3 &
Zero-shot prediction on held-out systems &
TimesFM, Chronos, TimerXL; FM baselines only &
0 (sim.) & C\\\hline

LiPM~\cite{li2025lipm} & 3 &
Multiple downstream battery tasks; independent held-out dataset unclear &
PatchTST, GPT4TS, iTransformer, and other models &
Real data & C\\\hline

GridSFM~\cite{yang2026gridsfm} & 4 &
Unseen simulated grid topologies &
AC-OPF solver and direct-current (DC) OPF cost reference &
0 (sim.) & B-S\\\hline

GENCO~\cite{puech2026genco} & 4 &
PF/OPF benchmarks and Hydro-Qu\'ebec SCADA evaluation &
Newton--Raphson, IPOPT, weighted least squares &
1 network & B-1\\\hline

Mycelium~\cite{wei2026mycelium} & 4 &
Unseen simulated distribution networks &
DSS2 and task-specific graph models &
0 (sim.) & B-S\\\hline

LUMINA~\cite{li2026luminafm,jin2026lumina} & 4 &
Unseen electrical-network topologies &
Internal GNN variants; no independent solver baseline &
0 (sim.) & C\\\hline

HydraGNN~\cite{lupopasini2026hydragnn} & 4 &
Test cases from training-system families; larger-system transfer unconfirmed &
Internal architecture comparisons; no direct AC-OPF baseline &
0 (sim.) & C\\\hline

Droop-aware GridFM~\cite{sanjani2026droopfm} & 4 &
Held-out operating scenarios on one system &
PSCAD and PyPower comparisons &
0 (sim.) & C\\\hline

Tabular-FM~\cite{arowolo2026tfmdsa} & 1 &
Unseen contingencies on IEEE 68-bus system &
XGBoost, MLP, published multi-label model &
0 (sim.) & B-S\\\hline

Relay-LLM~\cite{saber2026llmrelay} & 1 &
One relay application; no held-out relay device &
Conventional ML and deep learning detectors &
0 (sim.) & C\\\hline

ZS-LAD~\cite{gougheri2026zslad} & 1 &
Unseen attack events on IEEE 13-bus feeder &
Benchmark anomaly-detection methods &
0 (sim.) & C\\\hline

PowerGPT~\cite{zhong2026powergpt} & 5 &
PowerBENCH evaluation; no held-out inspection site &
LLaVA, InternVL2.5 &
Real images & C\\\hline

\end{tabularx}
\end{table*}

The assessment shows that 13 of the 21 models reach level~B, including eight with real-data validation, while none reaches level~A. Energy-domain FMs provide the strongest concentration of real-data transfer evidence, particularly in wind forecasting, electricity analytics, and market prediction. WindFM, DeepWind, Tyan-WP, PowerPM, PriceFM, and Gated LoRA demonstrate transfer across sites, regions, or markets, although their datasets and evaluation protocols differ.

In contrast, grid-native FMs are mainly evaluated on simulated grids. GridSFM and Mycelium achieve level~B-S through transfer to unseen topologies, while GENCO reaches level~B-1 by using measurements from a real transmission network~\cite{puech2026genco}. Uni-TSA and LLaTSA transfer across simulated grids or disturbances, while LASS-ODE-Power stays at level~C without an independent task-specific non-FM baseline.

These findings indicate that transferability is increasingly demonstrated for energy forecasting and steady-state grid analysis, but evidence of operational reliability remains limited. The grading reflects published evaluation procedures rather than relative model performance, and differences in datasets, baseline methods, and transfer difficulty prevent direct cross-paper rankings. Further progress toward grid-native intelligence requires independent cross-system testing, appropriate engineering baselines, and operational validation that connects predictive performance with physical feasibility and decision-level outcomes.

\subsection{Computational Efficiency, Scalability, and Reproducibility}
\label{sec:efficiency}


FM efficiency depends on parameter count, active computation, pretraining requirements, adaptation cost, and inference latency. The reviewed studies demonstrate that larger backbones are not inherently preferable for specialized grid applications. WindFM uses approximately 8.1M parameters, GridSFM provides a 15M-parameter variant, and the best-performing HydraGNN configurations in the reported comparisons contain fewer than 2M parameters~\cite{windfm2025,yang2026gridsfm,lupopasini2026hydragnn}. These results demonstrate the competitiveness of compact domain-specific representations, though dataset and task differences preclude size comparisons.

Sparse MoE architectures offer a complementary scaling strategy by activating only selected experts, as illustrated by DeepWind and other temporal FMs. Parameter-efficient methods reduce adaptation cost through frozen backbones and lightweight trainable components. Gated LoRA, for example, updates approximately 1\% of Chronos-2 parameters for market transfer~\cite{fan2026gatedlora}. However, reduced active computation does not necessarily imply lower total model memory or deployment complexity.

For grid-native FMs, computational advantages must be evaluated against conventional numerical solvers. GridSFM reports a geometric-mean OPF warm-start speedup of 1.66$\times$ across 54 networks, while GENCO reports substantially larger speedups for selected PF and OPF settings~\cite{yang2026gridsfm,puech2026genco}. Such results depend on network size, hardware, batching, and the cost of subsequent feasibility correction. Therefore, end-to-end computation, including preprocessing, verification, and fallback, is more informative than neural forward-pass latency alone.

Reproducibility also depends on access to pretrained weights, training data, and evaluation procedures. Table~\ref{tab:open} summarizes publicly reported resources, including general TSFMs, WindFM, DeepWind, GridSFM, GENCO, and related benchmarks. OpenGridFM and standardized tool interfaces further support shared development~\cite{lfenergy2026opengridfm,powermcp2025}. 

\begin{table}[!t]
\centering
\scriptsize
\setlength{\tabcolsep}{3pt}
\renewcommand{\arraystretch}{1.08}
\caption{Openly Released Models, Data, and Tools for Power-System FMs}
\vspace{-2mm}
\label{tab:open}
\begin{tabularx}{\columnwidth}{|P{4.3cm}|Y|}
\hline
\textbf{Resource} & \textbf{Reported availability}\\
\hline

Chronos~\cite{ansari2024chronos},
Chronos-2~\cite{ansari2025chronos2},
TimesFM~\cite{das2024timesfm},
MOMENT~\cite{goswami2024moment},
Moirai~\cite{woo2024moirai},
TTM~\cite{ekambaram2024ttm},
Lag-Llama~\cite{rasul2024lagllama}&
Pretrained models and code; associated datasets such as LOTSA\\
\hline

WindFM, DeepWind~\cite{windfm2025,deepwind2026} &
Model weights and code\\
\hline

LiPM~\cite{li2025lipm} &
Source code\\
\hline

BuildingsBench~\cite{emami2023buildingsbench} &
Simulated building loads and evaluation benchmark\\
\hline

OpenSynth / Faraday~\cite{chai2024faraday} &
Synthetic smart-meter profiles\\
\hline

GridSFM~\cite{yang2026gridsfm,bhan2026gridsfm} &
Code, checkpoints, and data\\
\hline

GENCO and GridFM data tools~\cite{puech2026genco,puech2025gridfmdatakit} &
Model framework, network representations, and PF/OPF data generation\\
\hline

LUMINA-Bench, PF$\Delta$~\cite{jin2026lumina,rivera2025pfdelta} &
Evaluation benchmarks and solved power-flow instances\\
\hline

HydraGNN~\cite{lupopasini2026hydragnn} &
Pretrained checkpoints and data\\
\hline

Open-data OPF pipeline~\cite{britto2026opendata} &
Power-system models reconstructed from public data\\
\hline

PowerMCP, OpenGridFM~\cite{powermcp2025,lfenergy2026opengridfm} &
Engineering tool interfaces and collaborative development framework\\
\hline

\end{tabularx}
\end{table}

\subsection{Reliability and Operational Evaluation Requirements}
\label{sec:evaluation}

The transition from transferable prediction to operational grid intelligence requires more than benchmark accuracy. GFMs must satisfy physical constraints, remain robust under distribution shifts, and provide reliable uncertainty estimates. These requirements matter because the reviewed applications span forecasting, optimization, dynamic security, protection, and operator assistance, each with distinct failure costs.

For network analysis, prediction accuracy must be accompanied by power-balance residuals, equipment-limit violations, feasible solution rates, and optimality gaps. Physics-informed losses encourage consistency but do not guarantee constraint satisfaction. Solver verification, uncertainty calibration, and corrective optimization therefore remain necessary for operationally relevant decisions~\cite{alcantara2026trust}. Transfer evaluation should specify the held-out axis and adaptation budget, with separate tests for unseen sites, topologies, operating regimes, and extreme events. Data leakage can arise from overlapping windows, duplicated simulations, or the use of future information unavailable at prediction time~\cite{pan2026epf}. The PF$\Delta$ benchmark further illustrates that generalization across contingency patterns and network sizes remains difficult, particularly near infeasible operating points~\cite{rivera2025pfdelta}.

Probabilistic predictions require calibration under relevant operating conditions. Quantile loss and continuous ranked probability score assess forecast distributions, while coverage and sharpness evaluate prediction intervals. However, statistical accuracy alone does not establish operational benefit; improved electricity-price forecasts, for example, do not necessarily increase battery-arbitrage profit~\cite{lipiecki2026epf}. For stability and protection, evaluation must emphasize missed unstable events, false trips, detection delay, and behavior near critical operating boundaries. Agentic systems additionally require grounded tool outputs, reliable execution, recovery from tool failures, and explicit authorization boundaries. Table~\ref{tab:evaluation} lists minimum evidence for FM claims.

\begin{table}[!t]
\centering
\scriptsize
\setlength{\tabcolsep}{2pt}
\caption{Minimum Evaluation Evidence for Power-System FM Claims}
\vspace{-2mm}
\label{tab:evaluation}
\begin{tabularx}{\columnwidth}{|P{1.7cm}|P{3.8cm}|Y|}
\hline
\textbf{Claim} & \textbf{Required evidence} & \textbf{Insufficient evidence}\\
\hline
Transferability & Held-out sites, tasks, or topologies; adaptation budget & Random splits from one system\\
\hline
Physical consistency & Residuals, constraint violations, feasible fraction & Physics loss alone\\
\hline
Uncertainty & Calibration, coverage, tail performance under shift & Sample trajectories alone\\
\hline
Efficiency & End-to-end latency, hardware, verification cost & Forward-pass time only\\
\hline
Operational value & Feasible outcomes, cost, risk, workload & Average prediction error\\
\hline
Stability & Unseen disturbances; missed-unstable rate; stability margins & Random-case classification accuracy\\
\hline
Protection & Dependability, security, detection delay, device transfer & Balanced-set accuracy\\
\hline
Restoration & Feasible action sequences, solver comparison, verification & Plausible generated plans\\
\hline
Control & Closed-loop constraints, response time, safe fallback & Open-loop prediction\\
\hline
Agent reliability & Tool correctness, failure recovery, authorization & Successful demonstrations\\
\hline
\end{tabularx}
\end{table}

The surveyed literature provides stronger evidence for FM reuse in forecasting, energy-specific modeling, and steady-state grid analysis than in dynamic security, protection, restoration, and autonomous control. The decisive distinction is between transferring learned representations and demonstrating reliable operation under physical constraints. 

\section{Research Gaps and Future Directions}
\label{sec:gaps}
\label{sec:future}

The comparative assessment in Section~\ref{sec:compare} reveals
substantial differences in application coverage, transferability,
physical consistency, and operational readiness across power-system
FMs. This section identifies the research gaps and outlines
the developments needed to advance toward reliable grid-native
intelligence.

\subsection{Application Coverage and Research Gaps}
\label{subsec:gaps}

\begin{figure}[!t]
\centering
\resizebox{\columnwidth}{!}{%
\begin{tikzpicture}[x=1.55cm,y=0.42cm]
\def\rows{{"Load and demand","Renewables and weather","Electricity markets","Power flow, OPF, and SE","Distribution and DERs","Dynamics and stability","Protection and power quality","Energy storage","Outages and restoration","Asset inspection","Cyber--physical security","Operator assistance","Real-time control","Planning and climate risk","AI data centers (large loads)"}}
\def\cols{{"General LLM/VLM","General TSFM","Energy-domain FM","Grid-native FM","FM-enabled system"}}
\def\vals{{{1,3,3,0,0},{1,2,3,0,0},{1,2,2,0,0},{1,0,0,2,1},{0,1,0,1,0},{1,0,1,0,0},{1,0,1,0,0},{0,1,1,0,0},{0,0,1,0,0},{1,0,0,0,2},{1,0,0,0,1},{2,0,0,0,2},{0,0,0,0,0},{0,0,0,0,0},{0,0,0,0,0}}}
\foreach \r in {0,...,14}{
  \pgfmathsetmacro{\rn}{\rows[\r]}
  \node[anchor=east,font=\scriptsize] at (-0.05,-\r) {\rn};
  \foreach \c in {0,...,4}{
    \pgfmathtruncatemacro{\v}{\vals[\r][\c]}
    \ifcase\v \def\fc{white}\or \def\fc{teal!22}\or \def\fc{teal!55}\or \def\fc{teal!90}\fi
    \filldraw[fill=\fc,draw=black!30] (\c,-\r-0.45) rectangle (\c+0.95,-\r+0.45);
  }
}
\foreach \c in {0,...,4}{\pgfmathsetmacro{\cn}{\cols[\c]}\node[font=\scriptsize,rotate=25,anchor=south west] at (\c+0.1,0.55) {\cn};}
\foreach \v/\t/\fc [count=\k from 0] in {0/open/white,1/early/teal!22,2/emerging/teal!55,3/established/teal!90}{
  \filldraw[fill=\fc,draw=black!30] (5.4,-3-\k*1.2) rectangle (5.8,-2.3-\k*1.2);
  \node[anchor=west,font=\scriptsize] at (5.85,-2.65-\k*1.2) {\t};}
\end{tikzpicture}}
\vspace{-6mm}
\caption{Coverage of power-system functions across FM categories:
open (no dedicated study), early (one or two proofs of concept),
emerging (several recent studies), and established (multiple models
with cross-site or cross-system evaluation). SE denotes state estimation, and VLM denotes vision-language model.}
\vspace{-2mm}
\label{fig:coverage}
\end{figure}
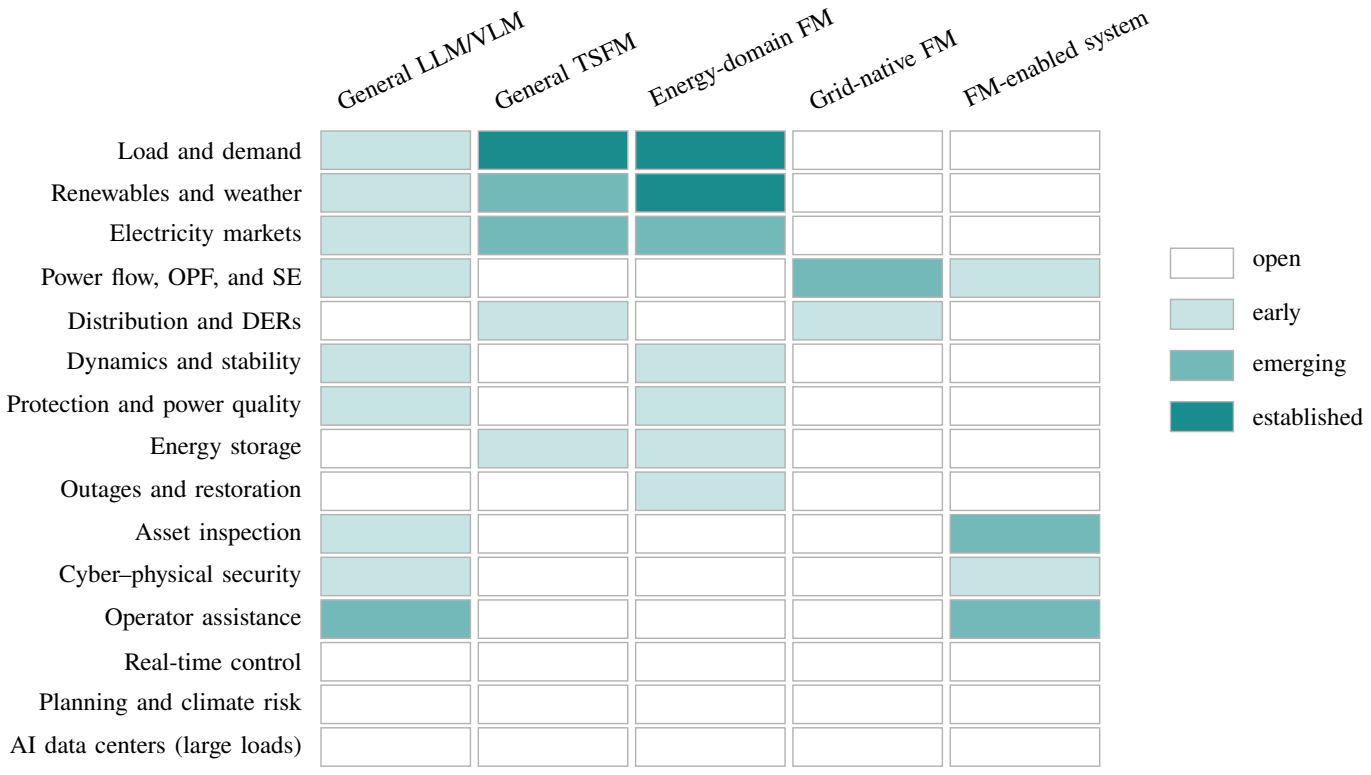

Fig.~\ref{fig:coverage} summarizes the coverage of power-system
functions across the five FM categories. While the evaluation levels
in Section~\ref{sec:transfer_evidence} assess the evidence supporting
individual models, coverage reflects the extent of research within
each application area. Studies focus on forecasting,
electricity markets, steady-state network analysis, visual inspection,
and language-based assistance. Fast dynamics, sparse observations, and safety-critical decisions are understudied.

\textbf{Real-time control and inverter-dominated dynamics:}
Existing dynamic FMs primarily predict system trajectories rather
than determine control actions. Voltage and frequency regulation,
inverter coordination, and remedial control require transferable
representations of network dynamics, disturbances, and heterogeneous
controller parameters. A dynamic FM could learn the mapping

\begin{equation}
f_{\rm dyn}:
(\mathcal{G},X_0,u(t),d(t),\Theta_{\rm dyn})
\rightarrow X(t)
\end{equation}

\noindent
where $X_0$ denotes the initial system state, $u(t)$ the control
inputs, $d(t)$ the disturbances, and $\Theta_{\rm dyn}$ the
component and controller parameters. Black-box inverter models and electromagnetic transient (EMT) simulation assistants are complementary
\cite{chung2026ibr}. Cross-controller
generalization, accuracy near stability boundaries, and closed-loop
performance remain understudied.

\textbf{Protection, cascading failures, and restoration:}
Waveform FMs could learn transferable representations of faults,
switching events, inrush currents, and inverter-limited fault
responses. Nevertheless, protection requires cycle-level decisions
with strict selectivity and reliability requirements.
Similarly, cascading-failure analysis, restoration, and black-start
coordination require sequential reasoning, physical simulation,
and constraint-aware action selection. FM-enabled agents integrated
with trusted engineering tools offer a potential direction,
particularly for advisory applications.

\textbf{Distribution systems, DERs, and storage:}
Unbalanced operation, sparse sensing, incomplete topology records,
and frequent reconfiguration motivate FMs that generalize across
distribution feeders. Important research gaps include unbalanced
state estimation, topology and phase identification, hosting-capacity
assessment, DER coordination, and joint modeling of battery
degradation and operational constraints. Cross-utility validation
under partial observability remains limited.

\textbf{Cyber--physical security and asset intelligence:}
Existing studies generally process electrical measurements,
communication traffic, event logs, maintenance records, and
inspection images independently. Joint representations of these
modalities could support anomaly detection, fault localization,
and root-cause analysis. Deployment requires robustness to
 adaptive adversaries, data poisoning, and prompt
injection \cite{ruan2024llmthreats,greshake2023injection}.

\textbf{AI data centers, planning, and climate resilience:}
AI data centers introduce large, rapidly varying loads with
power-electronic dynamics and computational flexibility
\cite{chen2025datacenter}. Joint modeling of computational workloads,
electrical demand, converter dynamics, and scheduling constraints
could support grid integration and flexibility assessment. Long-term planning, resource adequacy,
and climate resilience similarly require integrated representations
of weather hazards, demand evolution, equipment exposure, network
expansion, and restoration. Coupling grid-native FMs with weather
and other energy-domain FMs is understudied.

\subsection{Future Research Directions}
\label{subsec:future}

\textbf{Multimodal and multi-rate grid-native FMs:}
Temporal, graph-based, and multimodal FMs have largely developed
independently. A central research direction is to jointly represent
heterogeneous power-system data across modalities and temporal
resolutions:

\begin{equation}
\begin{aligned}
\mathcal{X}_{\rm grid}=\{&
X_{\rm SCADA},X_{\rm PMU},X_{\rm AMI},
\mathcal{G},X_{\rm weather},\\
&X_{\rm market},X_{\rm image},X_{\rm cyber},
X_{\rm text}\}
\end{aligned}
\end{equation}

\noindent
Four criteria can be considered for assessing progress toward grid-native
intelligence: (i) explicit incorporation of electrical topology
and physical constraints; (ii) joint pretraining across multiple
modalities or substantially different temporal resolutions;
(iii) independent verification of physical feasibility; and
(iv) evaluation on unseen systems using operational metrics.
Although GridSFM and GENCO demonstrate progress in topology-aware
transfer and physical evaluation, none of the reviewed models
has demonstrated all four criteria together.

\begin{figure}[!t]
\centering
\resizebox{\columnwidth}{!}{%
\begin{tikzpicture}[node distance=0.22cm, box/.append style={text width=2.3cm,minimum height=0.7cm,font=\scriptsize}]
\node[gbox] (m1) {Waveforms, PMU (kHz--Hz)};
\node[gbox,below=of m1] (m2) {SCADA, AMI (s--min)};
\node[gbox,below=of m2] (m3) {Topology, parameters};
\node[gbox,below=of m3] (m4) {Weather fields};
\node[gbox,below=of m4] (m5) {Images, text, logs};
\node[box,right=0.45cm of m1] (e1) {Waveform encoder};
\node[box,right=0.45cm of m2] (e2) {Temporal patch encoder};
\node[box,right=0.45cm of m3] (e3) {Graph encoder};
\node[box,right=0.45cm of m4] (e4) {Weather-FM encoder};
\node[box,right=0.45cm of m5] (e5) {Vision / language encoder};
\node[nbox,right=0.45cm of e3,text width=2.4cm,minimum height=4.3cm,font=\scriptsize] (t) {\textbf{Aligned tokens}\\[2pt] time stamp\\ units\\ location / bus\\ quality flag\\ provenance};
\node[box,right=0.45cm of t,text width=2.4cm,minimum height=4.3cm,font=\scriptsize] (b) {\textbf{Shared grid backbone}\\[2pt] graph--temporal Transformer\\ + sparse experts\\[4pt] masked, contrastive, physics-residual pretraining};
\node[abox,right=0.45cm of b,yshift=1.35cm,text width=2.5cm] (h1) {Forecast and scenario heads};
\node[abox,below=of h1,text width=2.5cm] (h2) {State estimation, event detection};
\node[abox,below=of h2,text width=2.5cm] (h3) {PF/OPF, dynamics surrogates};
\node[abox,below=of h3,text width=2.5cm] (h4) {Language interface, agent tools};
\node[nbox,below=0.45cm of b,text width=8.2cm,xshift=1.4cm,font=\scriptsize] (v) {\textbf{Physics layer + trusted solvers + calibrated uncertainty + authorization} $\rightarrow$ decision};
\foreach \i in {1,...,5}{\draw[arr] (m\i)--(e\i);\draw[arr] (e\i.east)--(t.west|-e\i.east);}
\draw[arr] (t)--(b);\foreach \i in {1,...,4}{\draw[arr] (b.east|-h\i.west)--(h\i.west);}
\draw[arr] (b.south)--(b.south|-v.north);
\end{tikzpicture}}
\vspace{-6mm}
\caption{Proposed architecture for a multimodal, multi-rate,
grid-native FM.}
\vspace{-2mm}
\label{fig:unified}
\end{figure}
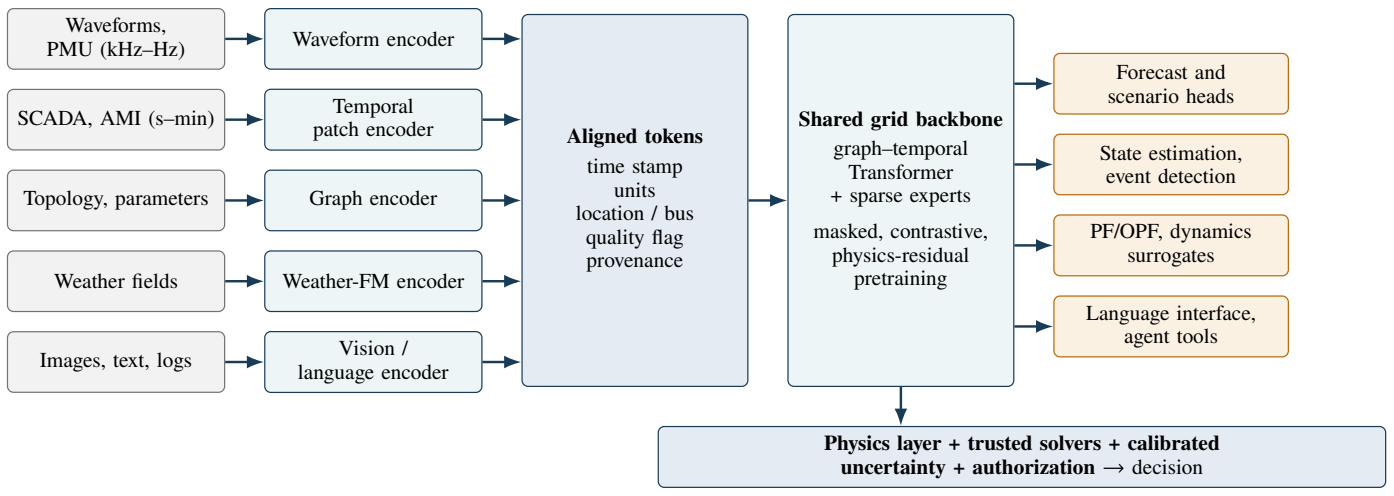

Fig.~\ref{fig:unified} illustrates a potential architecture in which
modality-specific encoders generate aligned representations enriched
with timestamps, units, locations, and data-quality information.
A shared backbone captures cross-modal dependencies, task-specific
heads generate predictions, and physics layers or trusted solvers
verify outputs before operational use. Sparse experts may further
accommodate heterogeneous data structures and task requirements.

Controlled comparisons of tokenization, embedding, and fusion
mechanisms are needed to identify suitable representations for
different grid functions. Unified architectures should also be
evaluated against coordinated specialist models to establish
their advantages under topology changes, missing measurements,
sensor drift, and varied conditions.

\textbf{Physical consistency and decision-focused learning:}
Residual penalties encourage physical
consistency but do not guarantee feasibility. Alternative approaches
include constraint-aware objectives, equation-based completion and
correction, feasibility-seeking layers, primal--dual certification,
and learned solver initialization. Table~\ref{tab:physics}
summarizes their mechanisms, guarantees, and limitations.

\begin{table*}[!t]
\centering
\scriptsize
\setlength{\tabcolsep}{3pt}
\renewcommand{\arraystretch}{1.08}
\caption{Approaches to Physical Feasibility and Reliability
in Learning-Based Power-System Models}
\vspace{-2mm}
\label{tab:physics}
\begin{tabularx}{\textwidth}{|P{2.4cm}|Y|Y|Y|Y|}
\hline
\textbf{Approach} &
\textbf{Mechanism} &
\textbf{Representative studies} &
\textbf{Guarantee or benefit} &
\textbf{Limitation}\\
\hline

Soft residual penalties &
Penalize power-balance and operating-limit violations &
GridFM~\cite{mazzonelli2025gridfm} &
Encourages physical consistency &
No feasibility guarantee
\cite{rivera2025pfdelta}\\
\hline

Constraint-aware objectives &
Incorporate constraint violations or dual variables into training &
LUMINA-Bench~\cite{jin2026lumina} &
Improved constraint satisfaction &
No general feasibility guarantee\\
\hline

Completion and correction &
Complete variables using physical equations and correct violations &
GENCO~\cite{puech2026genco} &
Method-dependent feasibility and convergence properties &
Additional computation; potentially approximate physics\\
\hline

Repair and certification &
Repair predictions or certify solutions using dual bounds &
\cite{chen2024e2elr,klamkin2025selfcertifying} &
Feasibility or certification under stated assumptions &
Formulation-specific guarantees\\
\hline

Learned warm starts &
Initialize conventional solvers with learned predictions &
GridSFM~\cite{yang2026gridsfm} &
Retains solver-based feasibility verification &
Requires solver execution\\
\hline

Conformal calibration &
Calibrate uncertainty or screening thresholds &
\cite{alcantara2026trust,angelopoulos2023conformal} &
Statistical coverage under stated assumptions &
Does not guarantee physical feasibility\\
\hline

\end{tabularx}
\end{table*}

Future studies should distinguish empirical residual reduction,
numerical correction, and mathematical feasibility guarantees.
Training objectives should also reflect operational consequences,
since prediction errors during contingencies, generation ramps,
or binding constraints can have substantially different impacts.
Decision-focused learning should therefore be evaluated against
conventional pipelines combining calibrated predictions with
established optimization and simulation tools.

\textbf{Open data, benchmarks, and collaborative learning:}
OpenGridFM, gridfm-datakit, and open-data OPF pipelines support
shared model and dataset development
\cite{lfenergy2026opengridfm,puech2025gridfmdatakit,britto2026opendata},
while BuildingsBench, WindBench, LUMINA-Bench, and PF$\Delta$
provide foundations for standardized evaluation
\cite{emami2023buildingsbench,deepwind2026,jin2026lumina,
rivera2025pfdelta}. Future benchmarks should document data
provenance, topology versions, component parameters, solver
configurations, and data quality.
Evaluation should prevent pretraining contamination and distinguish
temporal generalization from cross-system transfer. Federated
learning, controlled evaluation environments, and documented
synthetic datasets could facilitate multi-utility collaboration
while addressing privacy and data autonomy
\cite{hosseinalipour2025fedfm}.

\textbf{Trustworthy deployment and human--AI collaboration:}
Operational deployment requires calibrated uncertainty, the ability to withhold uncertain predictions, interpretable outputs, cybersecurity, and reliable fallback
mechanisms. Deployment should progress from offline evaluation
to shadow-mode testing, human-supervised advisory applications,
limited automation, and validated closed-loop operation.
Tool-enabled agents represent a practical near term direction
for engineering studies, procedure retrieval, and simulation
workflows \cite{zhang2025poweragent,trashchenkov2026psab,
mylonas2026poweragentbench}. Their integration with pretrained
grid surrogates, reinforcement learning, and digital twins
could further support coordinated decisions across multiple
time scales \cite{vergara2026foundationtwins}. Increasing autonomy,
however, requires stronger physical verification, human oversight,
and regulatory acceptance.

\textbf{Lifecycle energy, cost, and maintainability:}
Given the increasing electricity demand of AI infrastructure, FM evaluation should account for
lifecycle energy consumption:

\begin{equation}
E_{\rm life}=E_{\rm pre}+\sum_k E_{{\rm adapt},k}
+\sum_t E_{{\rm infer},t}+E_{\rm data}+E_{\rm maintain}
\end{equation}

\noindent
where the terms represent pretraining, adaptation, inference,
data processing, and maintenance, respectively. Although
pretraining costs can be distributed across applications,
frequent inference and adaptation may offset these benefits
\cite{luccioni2024powerhungry}. Lifecycle energy, computational
cost, latency, and operational benefits should therefore be
compared against conventional alternatives. Compact specialist
models and parameter-efficient adaptation may remain preferable
for applications with strict hardware or latency constraints.

\textbf{Research roadmap:}
Table~\ref{tab:roadmap} organizes the proposed research directions
by technical dependency rather than fixed timelines. Diverse
pretraining data, controlled transfer evaluation, and independent
physical verification are prerequisites for multimodal integration
and operational deployment. Progress should be assessed using
the evaluation criteria in Table~\ref{tab:evaluation}, with
replicated evidence across unseen systems or sites.

\begin{table*}[!t]
\centering
\scriptsize
\setlength{\tabcolsep}{3pt}
\renewcommand{\arraystretch}{1.08}
\caption{Research Roadmap for FMs in Power Systems}
\vspace{-2mm}
\label{tab:roadmap}
\begin{tabularx}{\textwidth}{|P{2.2cm}|Y|Y|Y|}
\hline
\textbf{Research theme} &
\textbf{Near-term foundations} &
\textbf{Intermediate developments} &
\textbf{Long-term objectives}\\
\hline

Data and evaluation &
Transfer-aware benchmarks, contamination checks, and open datasets &
Multi-utility benchmarks and dynamic and waveform datasets &
Governed multimodal grid data infrastructure\\
\hline

Representations and architectures &
Domain-specific representations, temporal and graph FMs, and PEFT &
Multi-rate graph--temporal FMs and transferable dynamic models &
Unified multimodal GFMs validated against specialists\\
\hline

Physics and decision-making &
Solver warm starts, feasibility checks, and uncertainty calibration &
Constraint-aware and decision-focused learning &
Certified FM components for safety-critical decisions and control\\
\hline

Operational integration &
Shadow-mode forecasting and retrieval-based assistants &
Tool-enabled agents, restoration support, and closed-loop simulation &
Verified agentic intelligence and supervised automation\\
\hline

Trust and sustainability &
Uncertainty, security, privacy, and lifecycle reporting &
Human-factors studies and adversarial testing &
Standardized verification and lifecycle governance\\
\hline

\end{tabularx}
\end{table*}

Grid-native intelligence should complement established engineering methods. Its value depends on
whether reusable, transferable, and physically grounded
representations can improve multiple grid functions while
maintaining operational reliability and computational efficiency.
Demonstrating these advantages over coordinated specialist
models remains a central research challenge.

\section{Conclusion}\label{sec:conclusion}

This paper reviewed the evolution of FMs from cross-domain learning
to grid-native intelligence, connecting their fundamental
architectures, input representations, training objectives, and
adaptation strategies with power-system applications. A five-category
taxonomy was introduced to distinguish general language and multimodal
FMs, general TSFMs, energy-domain FMs, GFMs, and FMESs,
highlighting their architectural developments, capabilities, and
limitations.

The comparative assessment of representative models reveals
that the strongest transferability evidence is concentrated in
forecasting and steady-state network analysis. Although
domain-specific representations, topology-aware architectures,
and physics-informed learning provide promising results,
cross-task generalization, physical feasibility, and operational
validation remain limited. Significant research gaps persist in
real-time control, inverter-dominated dynamics, protection,
restoration, integrated cyber physical reasoning, and long-term
planning.

Future research should prioritize multimodal and multi-rate
learning, cross-system generalization, physical consistency,
standardized benchmarks, uncertainty quantification, and
trustworthy deployment. Beyond model scaling, the development of grid-native intelligence requires learning reusable representations of the temporal, spatial, topological, and physical characteristics of power systems. The practical value of these models requires measurable gains in
 operational reliability,
computational efficiency, and decision-making relative to
established engineering methods.

\section*{Acknowledgment}

The authors acknowledge the use of ChatGPT (OpenAI) to
assist with grammatical corrections, language refinement,
and improvements in the clarity and readability of the
manuscript. 

\begingroup\scriptsize
\nocite{IEEEexample:BSTcontrol}
\balance
\bibliographystyle{IEEEtran}
\bibliography{ref}
\endgroup
\end{document}